\documentclass[10pt]{article}
\usepackage[preprint]{tmlr}
\usepackage{amsmath,amsfonts,bm}

\newcommand{\tbt}[4]{\begin{bmatrix}#1 & #2 \\ #3 & #4\end{bmatrix}}

\def\eqref#1{equation~\ref{#1}}

\def\Lemref#1{Lemma \ref{#1}}

\def\1{\bm{1}}

\def\rmW{{\mathbf{W}}}

\DeclareMathAlphabet{\mathsfit}{\encodingdefault}{\sfdefault}{m}{sl}
\SetMathAlphabet{\mathsfit}{bold}{\encodingdefault}{\sfdefault}{bx}{n}

\newcommand{\R}{\mathbb{R}}

\newcommand{\softmax}{\mathrm{softmax}}

\def\xquery{{x^{\text{query}}}}
\def\TF{{\mathsf{TF}}} 
\def\Attn{{\mathsf{Attn}}}
\def\bilin{{\mathsf{bilin}}}

\def\inj{{\mathsf{inj}}}

\usepackage{hyperref}
\usepackage{url}

\usepackage{amsmath}
\usepackage{amssymb}
\usepackage{amsthm}
\usepackage{bm}
\usepackage{graphicx}
\usepackage{xcolor}
\usepackage{longtable}
\usepackage{booktabs}
\usepackage{placeins}
\usepackage{float}
\usepackage{subcaption}
\usepackage{listings}

\makeatletter
\renewcommand{\eqref}[1]{\textup{\tagform@{\ref{#1}}}}
\makeatother

\newcommand{\tGP}{t_{\mathrm{GP}}}

\theoremstyle{definition}
\newtheorem{theorem}{Theorem}
\newtheorem{lemma}[theorem]{Lemma}
\newtheorem{proposition}[theorem]{Proposition}
\newtheorem{corollary}[theorem]{Corollary}
\newtheorem{definition}[theorem]{Definition}
\newtheorem{remark}[theorem]{Remark}
\newtheorem{example}{Example}

\title{In-Context Learning as Geometry-Aware Gradient Descent}

\author{\name Kartik Tandon\textsuperscript{$\dagger$} \email ktandon@sas.upenn.edu \\
      \addr University of Pennsylvania
      \AND
      \name Tanishq Bhatia\textsuperscript{$\dagger$} \email bhatia.ta@northeastern.edu \\
      \addr Northeastern University
      \AND
      \name Juan Cervino\thanks{This work was conducted while the author was at MIT. }
      \email cervijua@amazon.com \\
      \addr Amazon
      \AND
      \name Navid Azizan\email azizan@mit.edu \\
      \addr Massachusetts Institute of Technology}

\begin{document}

\maketitle
{\renewcommand{\thefootnote}{$\dagger$}\footnotetext{Equal contribution.}}

\begin{abstract}
  Large language models (LLMs) exhibit a remarkable ability to perform novel tasks without parameter updates and using only a few examples, a phenomenon known as in-context learning (ICL).  
  This emergent capability is largely attributed to the transformer layers, each of which can be shown to implement a step of gradient descent in the forward pass. 
  However, much of the existing analysis relies on strong assumptions that typically do not hold in practice, such as the linearity of either the regression task or the data-generation process. 
  In this paper, we take a more general approach and show that transformer layers are capable of solving regression tasks on unknown data geometries in-context. We consider transformer blocks consisting of softmax attention and a bilinear feed-forward layer, and demonstrate that there exist simple parameter configurations allowing them to approximate forward-pass gradient descent intrinsic to the data geometry. We achieve these results by introducing the novel perspective of softmax as an approximation to the heat kernel on a manifold. Finally, we perform controlled experiments with three synthetic manifolds to establish that not only does in-context regression behave like intrinsic gradient descent, but it does so via our theory's prescribed weight configurations. Altogether, these results extend our theoretical understanding of ICL, and bridge the gap to more realistic nonlinear settings. 
\end{abstract}

\section{Introduction}
\label{sec:intro}
Largely built upon the transformer architecture \cite{vaswani2017attention}, large language models (LLMs) have shown impressive empirical results across diverse domains. A particularly impressive feature of LLMs is their ability to adapt to tasks \textit{in-context}---that is, to learn from contextual demonstrations and without further retraining, fine-tuning, or pretraining \cite{brown2020language, min2022rethinking, xie2022explanation}.
In-context learning can be formalized as a regression problem
in which a model is presented with input--label pairs
$\{(x^{(i)},f(x^{(i)}))\}_{i=1}^n$ and is tasked with
predicting $f(\xquery)$ over an unseen input query
$\xquery$, while keeping its parameters fixed.
The ability of transformers to learn diverse function classes
in-context, including linear functions, decision trees, and
ReLU networks, was established empirically by
\citet{garg2022can}. Subsequent work has suggested that this
ability stems from the capacity of transformer layers to
implement optimization algorithms in their forward pass
\cite{akyureklearning}, with gradient descent emerging as
a prominent explanation
\cite{dai2023why,vonoswald2023transformerslearnincontextgradient}.

This perspective has motivated a growing body of theoretical
work characterizing in-context learning through the lens of
optimization
\cite{min2022metaicl,bai2023transformers,ahn2024linear,
mahankali2024one,mahdavi2024revisiting}.
Interestingly, even in relatively simple settings,
transformers have been observed to outperform vanilla
gradient descent
\cite{vonoswald2023transformerslearnincontextgradient},
exhibiting convergence behavior characteristic of
higher-order, curvature-aware optimization methods
\cite{fu2024transformers}.
Nevertheless, many existing theoretical characterizations
rely on two simplifying assumptions: the linearity of the
underlying regression task and the linearization of the
self-attention mechanism. These assumptions leave largely
unexplored the role of softmax attention in learning
nonlinear functions supported on complex data geometries.

Understanding this role is particularly relevant because
real-world data distributions often concentrate on
low-dimensional, nonlinear manifolds
\cite{FeffermanMitterNarayanan2016,
WhiteleyGrayRubinDelanchy2022}.
Moreover, recent work suggests that language models
internally represent tasks through structured latent
geometries
\cite{geiger2026world,wurgaft2026manifold}.
For instance, cyclic tasks such as modular arithmetic
and calendar-based reasoning naturally admit representations
on the circle $\mathbb{S}^1$
\cite{engels2025not,feucht2026arithmetic},
while combinations of cyclic variables give rise to
product manifolds such as the torus
$\mathbb{T}=\mathbb{S}^1\times\mathbb{S}^1$.
These observations motivate the need for a geometric perspective on in-context learning, in which the underlying learning
algorithm accounts for the intrinsic structure of the data.
\begin{figure}[!t]
  \centering
  \includegraphics[width=\linewidth]{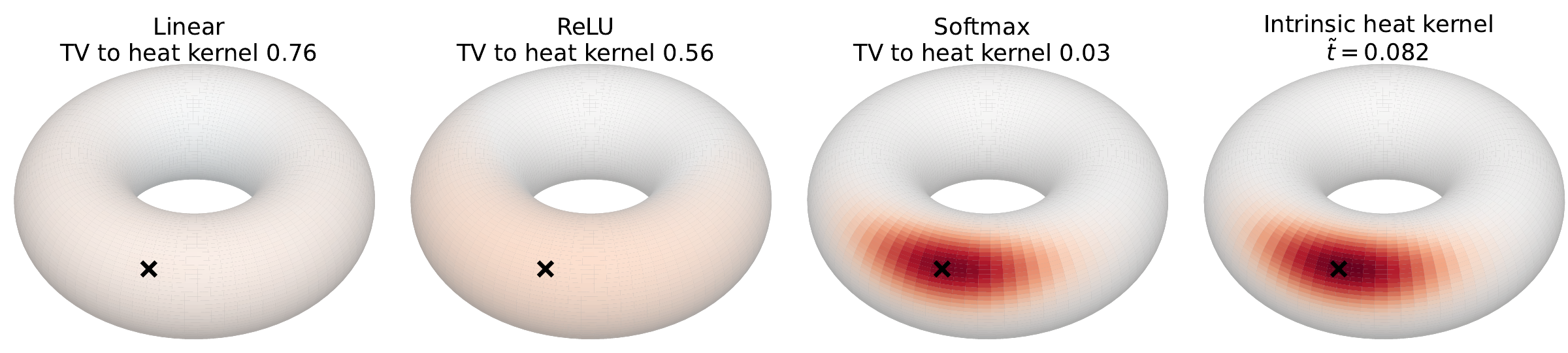}
  \\[2pt]
  {\small (a)}
  \\[6pt]
  \includegraphics[width=\linewidth]{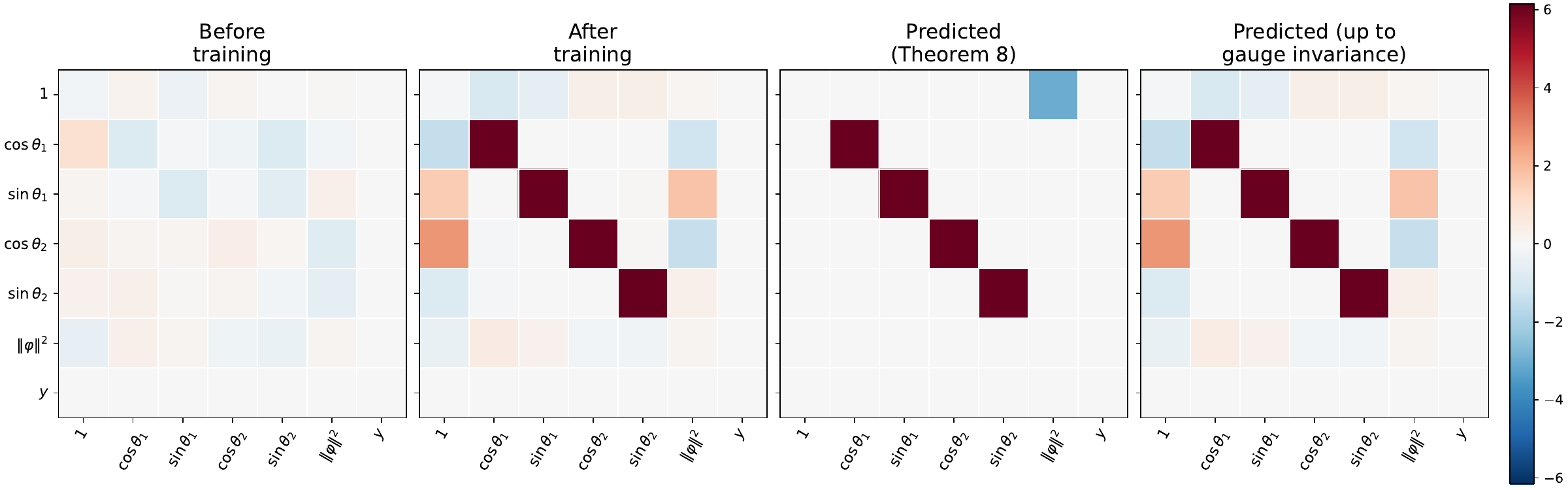}
  \\[2pt]
  {\small (b)}
  \caption{In-context regression on the torus $\mathbb{T}=\mathbb{S}^1\times\mathbb{S}^1$. (a) Attention from a query point (marked $\times$) to keys over the torus in trained single-layer transformers with linear, ReLU and softmax attention, and the intrinsic heat kernel $K^{\mathbb{T}}_{\tilde{t}}(q,\cdot)$ at the time $\tilde{t}$ fitted to the trained softmax $W_Q^\top W_K$ up to gauge invariance (panel (b)). 
  We see that only softmax attention learns to approximate the behavior of the heat kernel on the torus, as measured by total variation distance (TV).
 (b) The query--key product $W_Q^\top W_K$ of the softmax transformer before and after training, the matrix $M_{\tilde{t}}$ predicted by Theorem~\ref{thm:euclidean-heat-transformer}, and the same prediction up to gauge invariance, that is, moved to the attention-equivalent matrix nearest to the trained one (Appendix~\ref{subsec:template-convergence-details}).
 Up to such invariance, the relative Frobenius distance between the trained and predicted matrices is $1.3\%$.}
  \label{fig:intro}
\end{figure}

In this paper, we develop such a perspective by considering
in-context regression tasks $f:\mathcal{M}\to\mathbb{R}$
supported on closed Riemannian manifolds embedded in
Euclidean space. We consider transformer architectures
that incorporate softmax attention and a bilinear
feed-forward layer. Our key insight is that softmax
attention can approximate the intrinsic heat kernel of
the data manifold, thereby enabling transformer layers
to emulate gradient descent in a function space whose
geometry is determined by the underlying manifold.

Building on this connection, we establish that softmax
transformers with simple, prompt-independent parameter
configurations implement normalized kernel descent.
We then characterize the approximation error between
this descent mechanism and its intrinsic counterpart
in terms of the geometry of the manifold, the diffusion
time, the context length, and the transformer depth.
Furthermore, we establish convergence guarantees for
in-context predictions whose rates depend on the
intrinsic, rather than ambient, dimension of the data.

Finally, through controlled experiments on the torus,
the sphere, and the special orthogonal group
$\mathrm{SO}(3)$, we provide empirical evidence that
the parameter configurations predicted by our theory
emerge through training. We further demonstrate that
trained softmax transformers achieve predictive
performance comparable to intrinsic heat-kernel descent,
despite having no explicit access to the underlying
manifold geometry (Figure~\ref{fig:intro}).
Altogether, our results provide a geometric
characterization of in-context learning as gradient
descent, extending existing theoretical frameworks
to nonlinear data geometries and softmax attention.

\subsection{Related Works}
Initial works suggest that in-context learning may be seen as an implementation of a gradient descent algorithm in the forward pass, where each attention block implements a single gradient step against the in-context loss function via updating token weights appropriately \cite{vonoswald2023transformerslearnincontextgradient}. 
Building on this foundation, \citeauthor{cheng2024transformersimplementfunctionalgradient} extended the theory to nonlinear settings using reproducing kernel Hilbert space (RKHS) theory. They show that when the nonlinear activation corresponds to a kernel function, each transformer layer implements a gradient step in the corresponding RKHS, and show this to be Bayes-optimal in the infinite-depth limit when the task arises as a Gaussian process in the corresponding RKHS. However, this framework does not directly apply to the commonly used softmax activation, which is not strictly a kernel.
To address this gap, \citeauthor{dragutinović2025softmaxgeqlineartransformers} proposed viewing softmax as an approximation to the RBF kernel. Their analysis, however, is restricted to linear classification tasks with context-adaptive learning rates, leaving the success of softmax attention in nonlinear settings theoretically unaccounted for.
Additional related work is discussed in Appendix~\ref{sec:additional_related_work}.

\section{In-Context Learning via Intrinsic Gradient Descent}
The key insight of \citet{cheng2024transformersimplementfunctionalgradient}
is that when the attention activation $h$ corresponds to the
reproducing kernel $\mathcal{K}$ of a reproducing kernel Hilbert
space (RKHS) $\mathcal{H}$, each attention layer can implement
a step of gradient descent in $\mathcal{H}$ under simple
parameter configurations.
Given a context $\{(x^{(i)},y^{(i)})\}_{i=1}^n$, we define the
\textit{in-context loss} as the empirical mean squared error
\begin{equation}
    L(f)=\frac{1}{n}\sum_{i=1}^n
    (f(x^{(i)})-y^{(i)})^2.
\end{equation}
By the reproducing property of $\mathcal{H}$, the associated
descent direction takes the form
\begin{equation}\label{kernel_gradient_direction}
    g(\cdot):=-\frac{1}{2}\nabla_{\mathcal{H}}L(f)
    =\frac{1}{n}\sum_{i=1}^n
    \big(y^{(i)}-f(x^{(i)})\big)
    \mathcal{K}(\cdot,x^{(i)}).
\end{equation}

Consider a transformer layer $\TF^\ell_\mathcal{K}$ whose
attention activation computes the kernel matrix associated
with $\mathcal{K}$, i.e.,
$[h(\rmW_Q Z,\rmW_K Z)]_{ij}
=\mathcal{K}(\rmW_Q Z^{(i)},\rmW_K Z^{(j)})$.
Under suitable parameter configurations, the residual stream
encodes successive iterates of functional gradient descent,
with each attention layer implementing
\begin{equation}
    f_{\ell+1}(\cdot)=f_\ell(\cdot)
    +\frac{r_\ell}{n}\sum_{i=1}^n
    \big(y^{(i)}-f_\ell(x^{(i)})\big)
    \mathcal{K}(\cdot,x^{(i)}),
\end{equation}
where $r_\ell$ is the effective learning rate, determined
by the value matrix of the $\ell$-th layer.

When $\mathcal{K}$ is the Euclidean inner product, this
framework recovers the gradient descent interpretation of
linear attention developed by
\citet{vonoswald2023transformerslearnincontextgradient}.
More generally, the choice of kernel determines the geometry
of the function space in which gradient descent takes place
and, consequently, the inductive bias of the resulting
in-context learning algorithm. Indeed,
\citet{cheng2024transformersimplementfunctionalgradient}
establish a connection between the Bayes-optimal choice of
kernel and the distribution of regression tasks.
Building on this perspective, we investigate whether softmax
attention can induce a kernel descent mechanism whose geometry
reflects the intrinsic structure of the data manifold, without
explicit knowledge of the manifold itself.

\subsection{Architecture and Tokenization}

We first note that purely linear attention blocks cannot learn nonlinear tasks in-context, and this was established rigorously in \citeauthor{sun2025roletransformerfeedforwardlayers}. In practice, however, transformer blocks incorporate feed-forward layers such as MLPs or GLU variants \cite{shazeer2020glu} that increase the model's expressivity. The work of \citeauthor{sun2025roletransformerfeedforwardlayers} further demonstrates that the simplest GLU variant, incorporating only a single bilinearity, is sufficient to learn quadratic tasks in-context.  Our architectural setup adheres to the one introduced in \citeauthor{sun2025roletransformerfeedforwardlayers}, with the further addition of the softmax-activation-based attention that is typically used in practice instead of the simplified, linearized variant considered in their analysis. We review their setup here for completeness.
 
\begin{definition} (Tokenization Scheme) \label{defn:prompt}
The prompt consists of pairs $\{(x^{(i)}, y^{(i)})\}^n_{i=1}$ with a final query token $\xquery$, and these tokens are collectively stored as 
\begin{equation}
\label{eqn:prompt-form}
    Z =
    \begin{bmatrix}
        1 & 1 & \cdots & 1 & 1 \\
        x^{(1)} & x^{(2)} & \cdots & x^{(n)} & x^{(n+1)} := \bm{\xquery} \\
        \mathbf{0} & \mathbf{0} & \cdots & \mathbf{0} & \mathbf{0} \\
        y^{(1)} & y^{(2)} & \cdots & y^{(n)} & 0
    \end{bmatrix},
\end{equation}
where $Z \in \R^{(\bar{d} +1) \times (n+1)}$ such that the $\mathbf{0}$ represents the zero vector of size $\bar{d} - d - 1$ and $\bar{d} = \binom{d+2}{2}$. 
\end{definition}

The rows of $1$'s and $0$'s behave as a sort of `scratchpad' for the model, allowing it to `think through' and execute more complex functions \cite{sun2025roletransformerfeedforwardlayers}. In some sense, it serves as a theoretical proxy for the abundant parameter configurations available to large models for the in-context setting. Their setup further incorporates a simple bilinear feed-forward layer as part of their transformer block, motivated by the GLU variants introduced by \citeauthor{10.1145/1273496.1273577} and popularized in the transformer setting by \citeauthor{shazeer2020glu}. 

\begin{definition}\label{def:bilinear}
    For weights $\mathbf{W}_0, \mathbf{W}_1 \in \mathbb{R}^{\bar{d} \times \bar{d}}$ with $\bar{d} =\binom{d+2}{2}$,  the \textit{bilinear layer} with linear projection matrix $\rmW_P \in \mathbb{R}^{(\bar{d}+1) \times (\bar{d}+1)}$ is defined as:
    \begin{align*}
        \label{eqn:bilinear}
        &\mathsf{bilin}(Z) = Z + \rmW_P\left(\left(\tbt{\mathbf{W}_0}{\mathbf{0}}{\mathbf{0}}{0} Z\right) \odot \left(\tbt{\mathbf{W}_1}{\mathbf{0}}{\mathbf{0}}{0} Z\right) \right),\nonumber
    \end{align*}
     where $\odot$ denotes the Hadamard product. 
\end{definition}

Our main use of the above tokenization scheme and bilinear layer is to extract information about norms from our tokens, without having to hinge our extension to the manifold-theoretic setting upon additional architectural assumptions, such as a particular choice of positional encoding, as in \cite{shen2025understandingincontextlearningstructured}, to do so. More precisely, we have the following construction.

\begin{proposition} \label{prop:bilinear-outputs-normed}
    There exist weight matrices $\mathbf{W}_0$, $\mathbf{W}_1$, and $\rmW_P$ such that, together with the tokenization scheme introduced above, the bilinear layer renders
    \begin{equation} \label{norm_tokenization}
    \mathsf{bilin}(Z) =  \begin{bmatrix}
        1 & 1 & \cdots & 1 & 1 \\
        x^{(1)} & x^{(2)} & \cdots & x^{(n)} & x^{(n+1)} := \bm{x_{\textsf{query}}} \\
        ||x^{(1)}||^2  & ||x^{(2)}||^2  & \cdots & ||x^{(n)}||^2  & ||x^{(n+1)}||^2 \\ 
        \mathbf{0} & \mathbf{0} & \cdots & \mathbf{0} & \mathbf{0} \\
        y^{(1)} & y^{(2)} & \cdots & y^{(n)} & 0
    \end{bmatrix}.
    \end{equation}

\end{proposition}

 As suggested by Proposition \ref{prop:bilinear-outputs-normed}, the results to follow are not reliant upon the particular tokenization scheme of Definition \ref{defn:prompt} and the bilinear layer in Definition \ref{def:bilinear} in a meaningful way. Rather, we simply require any combination of feedforward layer and tokenization scheme---or alternatively, choice of positional encoding---expressive enough to allow the attention mechanism access to the Euclidean norms of the $x^{(i)}$.

\begin{definition}
    (Attention Mechanism) The self-attention mechanism, for given key, query, and value 
     matrices, $\rmW_K,\rmW_Q, \rmW_V \in \R^{(\bar{d} + 1) \times (\bar{d} + 1)}$, respectively,  nonlinear activation function $h: \R^{(\bar{d} + 1) \times (n+1)} \times \R^{(\bar{d} + 1) \times (n+1)} \to \R^{(n+1) \times (n+1)}$, and prompt $Z \in \R^{(\bar{d} +1) \times (n+1)}$ is defined as
    $$
    \Attn_h(Z;\rmW_V,\rmW_Q,\rmW_K) := Z +  \rmW_VZh(\rmW_QZ, \rmW_KZ).
    $$
\end{definition}

 \begin{example}
     The `linear attention' mechanism initially investigated in the in-context setting by works such as \citeauthor{vonoswald2023transformerslearnincontextgradient} is recovered in the special case that we let $h(\rmW_QZ,\rmW_KZ) := Z^T\rmW_Q^T\rmW_KZ$.
 \end{example}

In this paper, we primarily investigate the most commonly used nonlinear activation, the masked softmax.
 
\begin{definition}
 (Softmax Activation)
    The
    $\softmax: \R^{(n+1) \times (n+1)} \to \R^{(n+1) \times (n+1)}$ is defined as
    \begin{equation}
        \softmax(A)_{ij} = \begin{cases}
            \frac{e^{A_{ij}}}{\sum^n_{k=1} e^{A_{kj}}} & \text{for }  i \neq n+1 \\
            0 & \text{for }  i = n+1
        \end{cases}
    \end{equation}
    By the \textit{softmax activation}, we will denote the resulting nonlinear activation given by 
        \begin{equation}
            h(\rmW_QZ, \rmW_KZ) = \softmax(Z^T\rmW_Q^T\rmW_KZ).
        \end{equation}  
\end{definition}

We can then assemble the above components to build our transformer architecture. 

\begin{definition}\label{def:transformer-architecture}(Transformer Layers) Given a prompt $Z$ and choice of activation $h$, we define our transformer layers as
\begin{align*}
\TF^0_h(Z) := \Attn_h(\bilin(Z;\rmW_P, \rmW_0, \rmW_1); \rmW^0_V, \rmW^0_Q,\rmW^0_K).
\end{align*}
and recursively define an $\ell$-layer transformer $\TF^\ell_h(Z)$, for $\ell \geq 1$, as
\begin{align*} 
\TF_h^\ell(Z) := \Attn_{h}(\TF_h^{\ell-1};\rmW^\ell_V,\rmW^\ell_Q,\rmW^\ell_K)
\end{align*}
for some collection of weights $\{\rmW^n_K\}_{n=0}^{\ell}$, $\{\rmW^n_Q\}_{n=0}^{\ell}$, and $\{\rmW^n_V\}_{n=0}^{\ell}$. 

\end{definition}
If suppressed in the notation, we let $h$ be the softmax activation introduced above.

\subsection{Heat Kernel Perspective}

 A key ingredient of the analysis to follow is that function spaces on manifolds also possess an RKHS structure, where the reproducing kernel is given by the heat kernel $\mathbb{K}^{\mathcal{M}}_t:= e^{-t\Delta_\mathcal{M}} $, and $\Delta_\mathcal{M}$ is the Laplace-Beltrami operator on $\mathcal{M}$. The name derives from the fact that, given an initial heat distribution for $t=0$, convolution with $\mathbb{K}^{\mathcal{M}}_t$ computes the distribution of heat at time $t$. By the relationship between Brownian motion and thermal equilibria famously established by \cite{Einstein1905Brownian}, the heat kernel can equivalently be understood as encoding the transition probabilities of a continuous random walk on $\mathcal{M}$. In this sense, $\mathbb{K}^{\mathcal{M}}_t$ may be seen as a sort of continuous analog of softmax if our tokens were drawn $\textit{iid}$ from a known $\mathcal{M}$. 
 Our first result is a step towards formalizing this intuition, establishing that when $\mathcal{M} = \mathbb{R}^d$, softmax transformers with fixed weights perform in-context descent with a normalized version of the \emph{chordal kernel}
\begin{equation} \label{eqn:chordal-kernel}
    \mathbb{K}^E_{t}(x,y) := (4\pi t)^{-\frac{m}{2}}\, e^{-\frac{\|x-y\|^2}{4t}},
\end{equation}
where $m$ is the intrinsic dimension of the space that contains the tokens. In this section, the tokens are arbitrary points of $\mathbb{R}^d$, so $m = d$ and $\mathbb{K}^E_t$ is the Euclidean heat kernel. From the end of this section onwards, the tokens lie on a closed $m$-dimensional manifold $\mathcal{M} \subset \mathbb{R}^d$, and $\mathbb{K}^E_t$ is the Gaussian in the chordal (ambient) distance with the \emph{intrinsic} prefactor. The prefactor plays no role in the transformer, because it cancels in the softmax weights (Theorem~\ref{thm:euclidean-heat-transformer}); the architecture never needs to know $m$.

\begin{remark}
Readers may notice the similarity between the Euclidean heat kernel and the more commonly studied Gaussian RBF. Indeed, simply rescaling the above kernel provides an isomorphism between the RKHS corresponding to each. However, we emphasize the heat kernel perspective since it generalizes naturally to manifolds, unlike the Gaussian RBF. 
\end{remark}

\begin{theorem}(Normalized Euclidean Heat-Kernel Descent) \label{thm:euclidean-heat-transformer}
    Let $\rmW_P, \rmW_0, \rmW_1$ be as in Proposition~\ref{prop:bilinear-outputs-normed}, fix $t > 0$ and learning rates $r_\ell > 0$, and define $\rmW^t_Q, \rmW^t_K, \rmW^\ell_V \in \mathbb{R}^{(\bar{d}+1) \times (\bar{d}+1)}$ entrywise (with 1-based indices and all unspecified entries equal to zero) by
    \begin{equation} \label{eqn:qkv-weights}
    \begin{aligned}
        &(\rmW^t_Q)_{1:d,\, 2:d+1} = -\tfrac{1}{4t} I_d, &\qquad &(\rmW^t_Q)_{d+1,\, d+2} = -\tfrac{1}{4t}, \\
        &(\rmW^t_K)_{1:d,\, 2:d+1} = -2 I_d, &\qquad &(\rmW^t_K)_{d+1,\, 1} = 1, \qquad \rmW^\ell_V = -r_\ell\, e_{\bar{d}+1} e_{\bar{d}+1}^\top,
    \end{aligned}
    \end{equation}
    and use $\rmW^t_Q, \rmW^t_K, \rmW^\ell_V$ in layer $\ell$. These weights depend only on $t$ and $r_\ell$, not on the prompt. Then, for every prompt $Z$ and every $\ell \ge 0$,
    \begin{equation} \label{eqn:thm8-readout}
        [\TF^\ell(Z)]_{\bar{d}+1,\, n+1} = -f_{\ell+1}(\xquery),
    \end{equation}
    where $f_0 \equiv 0$ and
    \begin{equation} \label{eqn:normalized-heat-descent}
        f_{\ell+1}(z) = f_\ell(z) + r_\ell \sum_{i=1}^n \big(y^{(i)} - f_\ell(x^{(i)})\big)\, \frac{\mathbb{K}^E_t(z, x^{(i)})}{\sum_{j=1}^n \mathbb{K}^E_t(z, x^{(j)})}.
    \end{equation}
    Equivalently, $f_{\ell+1} = f_\ell + \frac{r_\ell}{q_{t,n}}\, g^E_\ell$, where $g^E_\ell := \frac{1}{n}\sum_{i=1}^n (y^{(i)} - f_\ell(x^{(i)}))\, \mathbb{K}^E_t(\cdot, x^{(i)})$ is the Euclidean heat-kernel descent direction and $q_{t,n}(z) := \frac{1}{n}\sum_{j=1}^n \mathbb{K}^E_t(z, x^{(j)}) > 0$ is the empirical kernel density.
\end{theorem}

Theorem~\ref{thm:euclidean-heat-transformer} thus extends in-context kernel descent to softmax attention. Given access to the token norms, softmax attention realizes normalized heat-kernel descent (equivalently, up to a constant factor, normalized Gaussian RBF descent) for arbitrary token locations. Previous works \cite{cheng2024transformersimplementfunctionalgradient, dragutinović2025softmaxgeqlineartransformers} obtain related results for the RBF case when all tokens strictly lie on the unit sphere, where $e^{x^\top x'/(2t)}$ is proportional to a Gaussian; access to the norms via Proposition~\ref{prop:bilinear-outputs-normed} allows us to lift this restriction.

\begin{corollary} \label{cor:euclidean-heat-bayesian}
    Let the context points $x^{(1)}, \dots, x^{(n)}$ be distinct, let $s(z) := \sum_{i=1}^n e^{-\|z - x^{(i)}\|^2/(4t)}$, and suppose that the labels, including the label $y^{(n+1)}$ of the query, satisfy $(y^{(1)}, \dots, y^{(n+1)}) \mid \mathcal{X} \sim \mathcal{N}(0, \Sigma)$ with $\Sigma_{ab} := e^{-\|z_a - z_b\|^2/(4t)}/(s(z_a)\, s(z_b))$, where $(z_1, \dots, z_{n+1}) := (x^{(1)}, \dots, x^{(n)}, \xquery)$. Then, for every constant learning rate $r_\ell = r \in (0, 2)$, the prediction $f_{\ell+1}(\xquery)$ of Theorem~\ref{thm:euclidean-heat-transformer} converges as $\ell \to \infty$ to the Bayes optimal predictor $\mathbb{E}[y^{(n+1)} \mid y^{(1)}, \dots, y^{(n)}, \mathcal{X}]$ with respect to the in-context loss.
\end{corollary}

Corollary~\ref{cor:euclidean-heat-bayesian} is the softmax analogue of Proposition~2 of \citeauthor{cheng2024transformersimplementfunctionalgradient}: the kernel for which softmax attention is Bayes optimal is the density-normalized kernel $k(x,x')/(s(x)s(x'))$, and we note that the admissible step sizes $r \in (0,2)$ do not depend on the prompt.

Henceforth, let $(\mathcal{M},\mathfrak{g})$ denote a closed Riemannian manifold of intrinsic dimension $m$. Since softmax transformers are capable of normalized heat-kernel descent in the Euclidean  by~\ref{thm:euclidean-heat-transformer}, we can approach the general manifold regression case via suitable local approximations of the manifold heat kernel by the Euclidean kernel. As such, we first review the notions of locality necessary for the analysis to follow.

\begin{definition} A \textit{geodesic coordinate system} or \textit{geodesic ball} around a point $p \in \mathcal{M}$ refers to an open ball $\mathcal{U} \subseteq \mathcal{M}$ centered at $p$ such that the exponential map $exp_p:T\mathcal{M}_p \to \mathcal{U}$ is a diffeomorphism. 
\end{definition}

By Gauss' lemma \cite{doCarmo1992RiemannianGeometry, Petersen2016RiemannianGeometry}, we may intuitively understand geodesic balls as those wherein (radial) isometries, and thus geodesics, coincide with those in Euclidean space.  

\begin{definition} The \textit{injectivity radius} $\inj(\mathcal{M})$ of a manifold is the maximal number $r \in \mathbb{R}_+$ such that 
$ exp: B_{r}(p) \to \mathcal{M}$ is a diffeomorphism onto its image $\forall p \in \mathcal{M}$. 
\end{definition}

The injectivity radius measures the maximal globally consistent size of a geodesic coordinate chart. Note that since our manifolds are assumed compact --- as noncompactness cannot be ascertained when considering a finite-length context sampled from the underlying manifold --- the injectivity radius will be nonzero. 

\begin{definition} The \textit{reach} $\tau_{\mathcal{M}}$ of a manifold embedded in Euclidean space, $\mathcal{M} \subseteq \mathbb{R}^N$, is $$\inf_{z \in \operatorname{Med}(\mathcal{M})} d(z,\mathcal{M})$$ where $\operatorname{Med}(\mathcal{M})$ is the medial axis, $\left\{z \in \mathbb{R}^D \mid \exists p \neq q \in \mathcal{M},\|p-z\|=\|q-z\|=d(z, \mathcal{M})\right\}.$ \end{definition}

Intuitively, the reach $\tau_{\mathcal{M}}=r$ is the largest number such that a ball of radius $r$ can freely roll on the surface of $\mathcal{M}$. As such, it is a function of both the curvature and width of `bottleneck regions' of $\mathcal{M}$.

Our goal is to extend the theory of in-context learning as kernel gradient descent to the setting of functions supported on nonlinear data manifolds. The relevant RKHS spaces will be the diffusion spaces $\mathcal{H}^t(\mathcal{M}) \subseteq \mathcal{L}^2(\mathcal{M})$ of \citeauthor{devito2019reproducingkernelhilbertspaces}. We note that this technicality is necessary since the more familiar $\mathcal{L}^2$ function spaces typically fail to possess an RKHS structure, even in the Euclidean setting. A common remedy is to instead work with Sobolev subspaces of $\mathcal{L}^2$, and $\mathcal{H}^t(\mathcal{M})$ may be understood as the natural extension to the manifold setting, and a more formal treatment of this function space may be found in Appendix ~\ref{sec:diffusion-spaces}. 
\begin{lemma}[Intrinsic Heat-Kernel Descent]
\label{lem: platonic transformers}
Let $\mathbb{K}^{\mathcal{M}}_t$ denote the heat kernel on
$\mathcal{M}$ at diffusion time $t>0$, and let $\Pi$ be the
projection onto the spatial coordinates of a token, i.e.,
$\Pi Z^{(i)}=x^{(i)}$.

Consider the transformer $\TF_{\mathcal{M}}$ of
Definition~\ref{def:transformer-architecture}, with attention
activation given by the masked intrinsic heat kernel
\begin{equation}\label{eqn:platonic-activation}
    h^{\mathcal{M}}(Z)_{ij} :=
    \begin{cases}
        \mathbb{K}^{\mathcal{M}}_t(\Pi Z^{(i)},\Pi Z^{(j)}),
        & i\leq n,\\
        0, & i=n+1.
    \end{cases}
\end{equation}
That is, the query and key maps are fixed to the projection
$\Pi$, and the query token is masked as a key.

Then, for any regression task $f\in\mathcal{H}^t(\mathcal{M})$,
context $\{(x^{(i)},y^{(i)}=f(x^{(i)}))\}_{i=1}^n$,
query $\xquery\in\mathcal{M}$, and sequence of learning rates
$r_\ell>0$, there exist value matrices $\rmW_V^\ell$ such that
\begin{equation}
    [\TF^\ell_{\mathcal{M}}(Z)]_{\bar{d}+1,n+1}
    = -f_{\ell+1}(\xquery),
    \qquad \ell\geq 0,
\end{equation}
where $f_0\equiv 0$ and
\begin{equation}\label{eqn:platonic-descent}
    f_{\ell+1}(\cdot)=f_\ell(\cdot)
    +\frac{r_\ell}{n}\sum_{i=1}^n
    \big(y^{(i)}-f_\ell(x^{(i)})\big)
    \mathbb{K}^{\mathcal{M}}_t(\cdot,x^{(i)}).
\end{equation}
Hence, each attention layer implements one step of
gradient descent in the diffusion space
$\mathcal{H}^t(\mathcal{M})$.
\end{lemma}

When the data manifold $\mathcal{M}$ and its associated heat 
kernel are known \textit{a priori}, the transformer 
$\TF_\mathcal{M}$ provides an exact realization of gradient 
descent in the intrinsic diffusion space 
$\mathcal{H}^t(\mathcal{M})$. However, this architecture serves 
only as a platonic model: in practice, the underlying manifold 
is generally unknown, and even when it is known, evaluating 
its heat kernel $\mathbb{K}^{\mathcal{M}}_t$ may be 
computationally prohibitive. We instead establish a series of results towards showing that the implementable softmax transformer can approximate an intrinsic gradient descent without requiring any prior knowledge of $\mathcal{M}$. 

\subsection{Local Approximation Results}
\label{sec:approximation-results}

We now characterize the extent to which the kernel descent
implemented by a softmax transformer approximates gradient
descent in the intrinsic diffusion space
$\mathcal{H}^t(\mathcal{M})$.
Throughout, let $\mathcal{M}\subseteq\mathbb{R}^d$ be a closed,
smoothly embedded $m$-dimensional manifold equipped with the
induced Riemannian metric, with reach $\tau_\mathcal{M}>0$
and injectivity radius $\inj(\mathcal{M})>0$.
Let $\mathcal{X}_n=\{x^{(i)}\}_{i=1}^n$ denote a collection
of $n$ distinct context points sampled from $\mathcal{M}$.
For a current predictor $f\in\mathcal{H}^t(\mathcal{M})$,
the intrinsic descent direction associated with the
in-context loss is given by
\begin{equation}\label{eqn: true-descent-direction}
    g_\mathcal{M}(\cdot)
    := \frac{1}{n}\sum_{i=1}^n
    \big(y^{(i)}-f(x^{(i)})\big)
    \mathbb{K}^\mathcal{M}_t(\cdot,x^{(i)}),
\end{equation}
where $\mathbb{K}^\mathcal{M}_t$ is the heat kernel with
respect to the Riemannian volume measure.
In contrast, the softmax transformer operates on ambient
representations of the context points and, by
Theorem~\ref{thm:euclidean-heat-transformer}, implements
a normalized version of the extrinsic descent direction
\begin{equation}\label{eqn:empirical-direction}
    g_{\mathcal{X}_n}(\cdot)
    := \frac{1}{n}\sum_{i=1}^n
    \big(y^{(i)}-f(x^{(i)})\big)
    \mathbb{K}^E_t(\cdot,x^{(i)}),
\end{equation}
where $\mathbb{K}^E_t$ is the chordal kernel defined in
\eqref{eqn:chordal-kernel}.

Our objective is to bound the discrepancy between these
two descent directions. The key observation underlying
our analysis is that, although the intrinsic and chordal
kernels generally differ globally, they exhibit similar
local behavior as the diffusion time $t$ decreases.
Since the intrinsic heat kernel satisfies
$\mathbb{K}^\mathcal{M}_t(x,x)\sim(4\pi t)^{-m/2}$
as $t\to0$, a vanishing absolute approximation error
cannot generally be expected, motivating instead a
\emph{relative} comparison
\citep{BerlineGetzlerVergne1992,Davies_1989,Grigor'yan2009HeatKernel}.
This also motivates the intrinsic normalization of the
chordal kernel in \eqref{eqn:chordal-kernel}: using the
ambient dimension $d$ instead of $m$ would introduce
a diverging factor of $(4\pi t)^{-(d-m)/2}$ in their
relative scaling.

The following lemma formalizes this local approximation
and characterizes the decay of both kernels away from
a shrinking neighborhood of the query point.
\begin{lemma}(Local Extrinsic Approximation of the Heat Kernel) \label{lem:geodesic-heat-kernel}
    Fix $A > 0$. There exist constants $C > 0$ and $t_0 \in (0, e^{-1}]$, depending only on $\mathcal{M}$ and $A$, such that for all $t \in (0, t_0]$ and all $x, y \in \mathcal{M}$ with $\|x - y\| \le A\sqrt{t\log(1/t)}$,
    \begin{equation} \label{euclidean-kernel-approx}
        \left| \frac{\mathbb{K}^\mathcal{M}_t(x,y)}{\mathbb{K}^E_t(x,y)} - 1 \right| \le C\left( t + \|x-y\|^2 + \frac{\|x-y\|^4}{t} \right).
    \end{equation}
    In particular, with $C_A := C(1 + A^2 + A^4)$,
    \begin{align}
        \left| \frac{\mathbb{K}^\mathcal{M}_t(x,y)}{\mathbb{K}^E_t(x,y)} - 1 \right| &\le C_A\, t & &\text{if } \|x-y\| \le A\sqrt{t}, \label{eqn:heat-rel-sqrt-t}\\
        \left| \frac{\mathbb{K}^\mathcal{M}_t(x,y)}{\mathbb{K}^E_t(x,y)} - 1 \right| &\le C_A\, t \log^2(1/t) & &\text{if } \|x-y\| \le A\sqrt{t \log(1/t)}. \label{eqn:heat-rel-log}
    \end{align}
    Moreover, in the complementary far region $\|x-y\| > A\sqrt{t\log(1/t)}$, both kernels are polynomially small in $t$:
    \begin{equation} \label{eqn:heat-far-field}
        \mathbb{K}^E_t(x,y) \le (4\pi)^{-\frac{m}{2}}\, t^{\frac{A^2}{4} - \frac{m}{2}}, \qquad \mathbb{K}^\mathcal{M}_t(x,y) \le C'\, t^{\frac{A^2}{5} - \frac{m}{2}},
    \end{equation}
    for a constant $C'$ depending only on $\mathcal{M}$.
\end{lemma}

\begin{remark} \label{rem:heat-kernel-relative}
    The estimate is stated in relative form because the heat kernel is of size $t^{-m/2}$ near the diagonal. Multiplying \eqref{eqn:heat-rel-sqrt-t} by $\sup_y \mathbb{K}^E_t(x,y) = (4\pi t)^{-m/2}$ yields only an absolute sup-norm bound of order $t^{1-m/2}$, and this order cannot be improved in general (Corollary~\ref{cor:heat-kernel-absolute}). The relative form is also the one suited to softmax attention: the attention weights computed in the proof of Theorem~\ref{thm:euclidean-heat-transformer} (see \eqref{eqn:softmax-normalized-gaussian}) are \emph{normalized} Gaussians, in which the prefactor of $\mathbb{K}^E_t$ cancels; in particular, the transformer needs to know neither $m$ nor $\mathcal{M}$. A relative error on the kernel therefore passes directly to the attention weights on the near region $\|x - y\| \le A\sqrt{t\log(1/t)}$, while the far-field bound \eqref{eqn:heat-far-field} controls the remaining weights, provided the normalizer is bounded below.
\end{remark}

We first use the far-field part of Lemma~\ref{lem:geodesic-heat-kernel} to localize the descent directions to a shrinking neighborhood of the query. Throughout, write $e_i := y^{(i)} - f(x^{(i)})$ for the residuals and $\bar{e} := \max_i |e_i|$, so that $g_{\mathcal{X}_n} = \frac{1}{n}\sum_i e_i\, \mathbb{K}^E_t(\cdot, x^{(i)})$.

\begin{lemma}(Reduction to a Shrinking Neighborhood) \label{lem:reduction-to-ball}
    Fix $A > 0$, let $t_0$ and $C'$ be as in Lemma~\ref{lem:geodesic-heat-kernel}, and let $t \in (0, t_0]$. For a query $x \in \mathcal{M}$, set $R_t := A\sqrt{t\log(1/t)}$, and define the near index set and its size,
    \begin{equation*}
        \mathcal{N}_t(x) := \big\{ i : \|x - x^{(i)}\| \le R_t \big\}, \qquad \rho_t(x) := |\mathcal{N}_t(x)|,
    \end{equation*}
    together with the local descent directions
    \begin{equation*}
        g^{\mathrm{loc}}_\mathcal{M}(x) := \frac{1}{n}\sum_{i \in \mathcal{N}_t(x)} e_i\, \mathbb{K}^\mathcal{M}_t(x, x^{(i)}), \qquad
        g^{\mathrm{loc}}_E(x) := \frac{1}{n}\sum_{i \in \mathcal{N}_t(x)} e_i\, \mathbb{K}^E_t(x, x^{(i)}).
    \end{equation*}
    Then, for every $x \in \mathcal{M}$,
    \begin{align}
        \big| g_\mathcal{M}(x) - g^{\mathrm{loc}}_\mathcal{M}(x) \big| &\le \Big(1 - \frac{\rho_t(x)}{n}\Big)\, \bar{e}\, C'\, t^{\frac{A^2}{5} - \frac{m}{2}}, \label{eqn:far-tokens-manifold}\\
        \big| g_{\mathcal{X}_n}(x) - g^{\mathrm{loc}}_E(x) \big| &\le \Big(1 - \frac{\rho_t(x)}{n}\Big)\, \bar{e}\, (4\pi)^{-\frac{m}{2}}\, t^{\frac{A^2}{4} - \frac{m}{2}}. \label{eqn:far-tokens-euclidean}
    \end{align}
    In particular, if $A^2 \ge \frac{5}{2}(m+2)$, then both differences are at most $\big(1 - \frac{\rho_t(x)}{n}\big)\, \bar{e}\, \max\{C', (4\pi)^{-m/2}\}\, t$, uniformly in $x \in \mathcal{M}$.
\end{lemma}

Although the heat kernel on an arbitrary manifold is not globally Gaussian as in the Euclidean case, it always satisfies a Gaussian off-diagonal upper bound, which drives the far-field estimate \eqref{eqn:heat-far-field} and hence Lemma~\ref{lem:reduction-to-ball}. On the near tokens, we instead use the relative estimate of Lemma~\ref{lem:geodesic-heat-kernel} term by term.

\begin{lemma}(Near-Token Comparison) \label{lem: euclidean_approximation}
    Fix $A > 0$, let $t_0$ and $C_A$ be as in Lemma~\ref{lem:geodesic-heat-kernel}, and let $t \in (0, t_0]$. With $\mathcal{N}_t(x)$, $g^{\mathrm{loc}}_\mathcal{M}$ and $g^{\mathrm{loc}}_E$ as in Lemma~\ref{lem:reduction-to-ball}, recall the empirical kernel density of Theorem~\ref{thm:euclidean-heat-transformer},
    \begin{equation} \label{eqn:empirical-density}
        q_{t,n}(x) := \frac{1}{n}\sum_{i=1}^n \mathbb{K}^E_t(x, x^{(i)}).
    \end{equation}
    Then, for every $x \in \mathcal{M}$,
    \begin{equation} \label{eqn:near-tokens}
        \big| g^{\mathrm{loc}}_\mathcal{M}(x) - g^{\mathrm{loc}}_E(x) \big| \le C_A\, t \log^2(1/t)\; \bar{e}\; q_{t,n}(x).
    \end{equation}
\end{lemma}

The density $q_{t,n}(x)$ is the softmax normalizer $\sum_{j} e^{-\|x - x^{(j)}\|^2/(4t)}$ divided by $n(4\pi t)^{m/2}$, and it is the only place where the configuration of the context enters the comparison. Combining Lemmas~\ref{lem:reduction-to-ball} and~\ref{lem: euclidean_approximation} yields a pointwise comparison of the full descent directions.

\begin{proposition}(Approximation of the Intrinsic Descent Direction) \label{prop:global-approximation-via-euclidean}
    Fix $A$ with $A^2 \ge \frac{5}{2}(m+2)$, let $t_0$, $C_A$ and $C'$ be as in Lemma~\ref{lem:geodesic-heat-kernel}, and set $C'' := \max\{C', (4\pi)^{-m/2}\}$.
    \begin{itemize}
        \item[(i)] \textit{Deterministic bound.} For every context $\mathcal{X}_n \subset \mathcal{M}$, every $t \in (0, t_0]$ and every $x \in \mathcal{M}$,
        \begin{equation} \label{eqn:global-deterministic}
            \big| g_\mathcal{M}(x) - g_{\mathcal{X}_n}(x) \big| \le \bar{e}\,\Big( C_A\, t\log^2(1/t)\; q_{t,n}(x) + 2C''\, t \Big).
        \end{equation}
        \item[(ii)] \textit{Random context.} Suppose that $x^{(1)}, \dots, x^{(n)}$ are drawn i.i.d.\ from the normalized volume measure $\mu$. There exists $t_1 \in (0, t_0]$, depending only on $\mathcal{M}$ and $A$, such that the following holds for all $t \in (0, t_1]$, all $\beta \in (0,1)$ and every fixed $x \in \mathcal{M}$: if
        \begin{equation} \label{eqn:effective-sample-size}
            n\,(4\pi t)^{m/2} \ge \tfrac{16}{3}\, \mathrm{vol}(\mathcal{M}) \log(1/\beta),
        \end{equation}
        then with probability at least $1 - \beta$ we have $q_{t,n}(x) \le 3/\mathrm{vol}(\mathcal{M})$, and consequently
        \begin{equation} \label{eqn:global-probabilistic}
            \big| g_\mathcal{M}(x) - g_{\mathcal{X}_n}(x) \big| \le \bar{e}\,\Big( \frac{3C_A}{\mathrm{vol}(\mathcal{M})}\, t\log^2(1/t) + 2C''\, t \Big).
        \end{equation}
    \end{itemize}
\end{proposition}

Part (i) holds for every context, but on its own it can be weak. Since $\mathbb{K}^E_t \le (4\pi t)^{-m/2}$, the density $q_{t,n}(x)$ can be as large as $(4\pi t)^{-m/2}$ when the tokens cluster near $x$, and \eqref{eqn:global-deterministic} then only recovers the order $t^{1-m/2}\log^2(1/t)$ of Corollary~\ref{cor:heat-kernel-absolute}. Part (ii) shows that this does not happen for typical contexts: once the effective number of neighbours $n t^{m/2}$ is large, the empirical density is of order one, and the intrinsic and extrinsic descent directions agree up to $O(t\log^2(1/t))$.

\subsection{Global Approximation Results}

We now describe what the softmax transformer computes and compare it with intrinsic heat-kernel descent. With the query and key matrices constructed in the proof of Theorem~\ref{thm:euclidean-heat-transformer}, the attention weights are the normalized Gaussians \eqref{eqn:softmax-normalized-gaussian}. For a context $\mathcal{X}_n$ and a point $z \in \mathcal{M}$, write
\begin{equation} \label{eqn:normalized-weights}
    P^E_t(z, x^{(i)}) := \frac{\mathbb{K}^E_t(z, x^{(i)})}{\sum_{j=1}^n \mathbb{K}^E_t(z, x^{(j)})} = \frac{e^{-\|z - x^{(i)}\|^2/(4t)}}{\sum_{j=1}^n e^{-\|z - x^{(j)}\|^2/(4t)}}, \qquad
    P^\mathcal{M}_t(z, x^{(i)}) := \frac{\mathbb{K}^\mathcal{M}_t(z, x^{(i)})}{\sum_{j=1}^n \mathbb{K}^\mathcal{M}_t(z, x^{(j)})}.
\end{equation}
For each $z$, both are probability vectors over the context tokens. We keep the value matrices $\rmW^\ell_V$ of \citeauthor{cheng2024transformersimplementfunctionalgradient} with fixed learning rates $r_\ell > 0$ that do not depend on the prompt. By their dynamics (equation (3.6) in \citealt{cheng2024transformersimplementfunctionalgradient}), each layer updates the label entry of every token with the weights $P^E_t$. Consequently, the prediction of an $L$-layer softmax transformer at the query, read off as in Theorem~\ref{thm:euclidean-heat-transformer}, is $f^E_L(\xquery)$, where $f^E_0 \equiv 0$ and
\begin{equation} \label{eqn:softmax-iteration}
    f^E_{\ell+1}(z) = f^E_\ell(z) + r_\ell \sum_{i=1}^n \big(y^{(i)} - f^E_\ell(x^{(i)})\big)\, P^E_t(z, x^{(i)}).
\end{equation}
Each layer therefore moves along the \emph{normalized} heat-kernel direction $g_{\mathcal{X}_n}(z)/q_{t,n}(z)$, a context-adaptive rescaling of the descent direction \eqref{eqn:empirical-direction} by the empirical density \eqref{eqn:empirical-density}. As the intrinsic reference, we take the \emph{normalized platonic transformer} $\TF^{\mathrm{norm}}_\mathcal{M}$, whose activation is $h_{ij} = P^\mathcal{M}_t(x^{(j)}, x^{(i)})$. The same argument shows that its prediction at the query is $f^\mathcal{M}_L(\xquery)$, where $f^\mathcal{M}_\ell$ is defined by \eqref{eqn:softmax-iteration} with $P^\mathcal{M}_t$ in place of $P^E_t$. Under uniform sampling the intrinsic density $q^\mathcal{M}_{t,n}(z) := \frac{1}{n}\sum_i \mathbb{K}^\mathcal{M}_t(z, x^{(i)})$ concentrates around $1/\mathrm{vol}(\mathcal{M})$, so $\TF^{\mathrm{norm}}_\mathcal{M}$ agrees with the platonic transformer of Lemma~\ref{lem: platonic transformers} up to the rescaling $r_\ell \mapsto r_\ell\, \mathrm{vol}(\mathcal{M})$ of the learning rates; Theorem~\ref{thm:population-softmax-descent} makes this quantitative for a single layer.

Our first result shows that the softmax transformer tracks the normalized platonic transformer uniformly over queries and across layers.

\begin{theorem}(Manifold Descent via Softmax) \label{thm:Manifold-descent-via-softmax}
    Fix $A$ with $A^2 \ge \frac{5}{2}(m+2)$, let $C_A$ and $C''$ be as in Lemma~\ref{lem:geodesic-heat-kernel} and Proposition~\ref{prop:global-approximation-via-euclidean}, and let $C_\mathcal{M} \ge 1$ be a constant such that, for every $\delta \in (0,1]$, $\mathcal{M}$ is covered by at most $C_\mathcal{M}\, \delta^{-m}$ ambient balls of radius $\delta$ centred at points of $\mathcal{M}$. There exists $t_2 > 0$, depending only on $\mathcal{M}$ and $A$, such that the following holds for all $t \in (0, t_2]$ and $\beta \in (0,1)$. Let $x^{(1)}, \dots, x^{(n)}$ be drawn i.i.d.\ from $\mu$, and suppose that
    \begin{equation} \label{eqn:uniform-sample-size}
        n\,(4\pi t)^{m/2} \ge \tfrac{56}{3}\, \mathrm{vol}(\mathcal{M}) \Big[ \log(1/\beta) + \log\big(C_\mathcal{M}\, \delta_t^{-m}\big) \Big], \qquad \delta_t := \frac{(4\pi t)^{m/2} \sqrt{2et}}{8\, \mathrm{vol}(\mathcal{M})}.
    \end{equation}
    Then, with probability at least $1 - \beta$, the following holds simultaneously for all labels $y^{(1)}, \dots, y^{(n)}$, all depths $L \ge 1$, all learning rates $r_0, \dots, r_{L-1} > 0$ and all queries $x \in \mathcal{M}$:
    \begin{equation} \label{eqn:manifold-descent-bound}
        \big| f^E_L(x) - f^\mathcal{M}_L(x) \big| \le \varepsilon_t\, \bar{e}_L \Big( \prod_{\ell=0}^{L-1} (1 + r_\ell) - 1 \Big), \qquad \varepsilon_t := 2C_A\, t\log^2(1/t) + 32\, \mathrm{vol}(\mathcal{M})\, C''\, t,
    \end{equation}
    where $\bar{e}_L := \max_{\ell < L} \max_i |y^{(i)} - f^\mathcal{M}_\ell(x^{(i)})|$ is the largest residual of the normalized platonic transformer over the first $L$ layers. In particular, a single layer with learning rate $r$ satisfies $|f^E_1(x) - f^\mathcal{M}_1(x)| \le r\, \varepsilon_t \max_i |y^{(i)}|$.
\end{theorem}

The per-layer error $\varepsilon_t = O(t\log^2(1/t))$ is inherited from the relative estimate of Lemma~\ref{lem:geodesic-heat-kernel}; it is the normalization performed by softmax that turns this relative estimate into an absolute one, by cancelling the factor $t^{-m/2}$ that makes the unnormalized comparison of Corollary~\ref{cor:heat-kernel-absolute} vacuous. The sample-size condition \eqref{eqn:uniform-sample-size} asks that the effective number of neighbours $n t^{m/2}$ exceed a logarithmic factor; it guarantees that the softmax normalizer is bounded below at every query. The error compounds over depth through the factor $\prod_\ell (1 + r_\ell) - 1$; for instance, learning rates $r_\ell = r/L$ give a bound of $(e^r - 1)\, \varepsilon_t\, \bar{e}_L$, independently of the depth. Theorem~\ref{thm:Manifold-descent-via-softmax} thus transfers any guarantee for intrinsic, normalized heat-kernel descent to the softmax transformer, without having any knowledge of $\mathcal{M}$: only uses ambient distances between tokens.

Because the data lie on a manifold, we can also compare the in-context descent direction with its population counterpart.

\begin{definition} (ICL Population Loss) \label{def:population-loss}
    Given a ground truth function $f^* \in \mathcal{H}^t(\mathcal{M})$ and an in-context predictor $f \in \mathcal{H}^t(\mathcal{M})$, the population loss is
    \begin{equation}
        L_\mathcal{M}(f) := \int_\mathcal{M} \big(f^*(x) - f(x)\big)^2\, d\mu(x),
    \end{equation}
    where $\mu$ is the normalized Riemannian volume measure. Define the integral operators on $\mathcal{H}^t(\mathcal{M})$
    \begin{equation} \label{eqn:integral-operators}
        T_\mu h := \int_\mathcal{M} h(y)\, \mathbb{K}^\mathcal{M}_t(\cdot, y)\, d\mu(y), \qquad T_n h := \frac{1}{n}\sum_{i=1}^n h(x^{(i)})\, \mathbb{K}^\mathcal{M}_t(\cdot, x^{(i)}).
    \end{equation}
    The population and in-context descent directions are $g^*_\mathcal{M} := T_\mu(f^* - f)$ and $g_\mathcal{M} := T_n(f^* - f)$.
\end{definition}

The reproducing kernel of $\mathcal{H}^t(\mathcal{M})$ is $\mathbb{K}^\mathcal{M}_t$ (Appendix~\ref{sec:diffusion-spaces}), so $h(y) = \langle h, \mathbb{K}^\mathcal{M}_t(\cdot, y) \rangle_{\mathcal{H}^t}$. Hence $\frac{d}{ds} L_\mathcal{M}(f + sh)|_{s=0} = -2\langle h, g^*_\mathcal{M} \rangle_{\mathcal{H}^t}$, so $g^*_\mathcal{M}$ is, up to the factor $2$, the negative $\mathcal{H}^t$-gradient of $L_\mathcal{M}$. In the same way, $g_\mathcal{M}$ is the negative gradient of the in-context loss $\frac{1}{n}\sum_i (f(x^{(i)}) - y^{(i)})^2$ with noiseless labels $y^{(i)} = f^*(x^{(i)})$, and it agrees with \eqref{eqn: true-descent-direction}. We first ask how well even the platonic transformer, which has access only to the finite sample $\mathcal{X}_n$, emulates the population direction.

\begin{theorem} (ICL Error in Population) \label{thm:icl_population}
    Let $x^{(1)}, \dots, x^{(n)}$ be drawn i.i.d.\ from $\mu$, let $t > 0$, and set $\kappa_t := \sup_{x \in \mathcal{M}} \mathbb{K}^\mathcal{M}_t(x,x)$. With probability at least $1 - \beta$,
    \begin{equation} \label{eqn:operator-concentration}
        \|T_n - T_\mu\|_{HS} \le 2\sqrt{2}\, \kappa_t \sqrt{\frac{\log(2/\beta)}{n}},
    \end{equation}
    where $HS$ denotes the Hilbert--Schmidt norm on $\mathcal{H}^t(\mathcal{M})$. On this event, for every $f^*, f \in \mathcal{H}^t(\mathcal{M})$, including predictors $f$ that depend on the sample,
    \begin{equation} \label{eqn:population-direction-bound}
        \|g^*_\mathcal{M} - g_\mathcal{M}\|_{\mathcal{H}^t} \le 2\sqrt{2}\, \kappa_t\, \|f^* - f\|_{\mathcal{H}^t} \sqrt{\frac{\log(2/\beta)}{n}}, \qquad \sup_{x \in \mathcal{M}} |g^*_\mathcal{M}(x) - g_\mathcal{M}(x)| \le \sqrt{\kappa_t}\, \|g^*_\mathcal{M} - g_\mathcal{M}\|_{\mathcal{H}^t}.
    \end{equation}
\end{theorem}

\begin{corollary} \label{cor: population-error-convergence}
    For fixed $t > 0$ and fixed $f^*, f \in \mathcal{H}^t(\mathcal{M})$, $\sup_{x \in \mathcal{M}} |g_\mathcal{M}(x) - g^*_\mathcal{M}(x)| \to 0$ in probability as the context length $n \to \infty$, at rate $O_{\mathbb{P}}(n^{-1/2})$.
\end{corollary}

Theorem~\ref{thm:icl_population} is a robustness guarantee for the platonic architecture: it approaches the population gradient flow as the context grows, at the parametric rate. The operator bound \eqref{eqn:operator-concentration} does not depend on the task; the task enters only through $\|f^* - f\|_{\mathcal{H}^t}$. Since $\kappa_t = (4\pi t)^{-m/2}(1 + O(t))$ by Lemma~\ref{lem:geodesic-heat-kernel}, the bound degrades as $t \to 0$, which is the variance side of the bandwidth trade-off discussed next.
Finally, we combine these ingredients for the softmax transformer itself. With $f \equiv 0$, the normalized population step is $\mathrm{vol}(\mathcal{M})\, g^*_\mathcal{M}(x) = \int_\mathcal{M} f^*(y)\, \mathbb{K}^\mathcal{M}_t(x,y)\, d\mathrm{vol}(y) = (e^{-t\Delta_\mathcal{M}} f^*)(x)$, the ground truth smoothed by the heat semigroup.

\begin{theorem} ($\TF$ Convergence Rate) \label{thm:population-softmax-descent}
    Let $f^* : \mathcal{M} \to \mathbb{R}$ be continuous with $F := \|f^*\|_{\mathcal{L}^\infty(\mathcal{M})}$, let $x^{(1)}, \dots, x^{(n)}$ be drawn i.i.d.\ from $\mu$ with labels $y^{(i)} = f^*(x^{(i)})$, and consider a single softmax layer with $r_0 = 1$ and $f^E_0 \equiv 0$, whose prediction at the query is $f^E_1(\xquery)$. Fix $A$ and $t_2$ as in Theorem~\ref{thm:Manifold-descent-via-softmax}, let $t \in (0, t_2]$ and $\beta \in (0,1)$, and fix a query $\xquery \in \mathcal{M}$. If $n(4\pi t)^{m/2} \ge \frac{56}{3}\, \mathrm{vol}(\mathcal{M}) \log(3/\beta)$, then with probability at least $1 - \beta$,
    \begin{equation} \label{eqn:tf-population-bound}
        \big| f^E_1(\xquery) - (e^{-t\Delta_\mathcal{M}} f^*)(\xquery) \big| \le F\, \big( \varepsilon_t + 2\, \mathrm{vol}(\mathcal{M})\, \mathrm{Dev}_{t,n} \big), \qquad \mathrm{Dev}_{t,n} := \sqrt{\frac{2\kappa_t \log(6/\beta)}{n\, \mathrm{vol}(\mathcal{M})}} + \frac{4\kappa_t \log(6/\beta)}{3n},
    \end{equation}
    with $\varepsilon_t$ as in Theorem~\ref{thm:Manifold-descent-via-softmax} and $\kappa_t \le 2(4\pi t)^{-m/2}$. If moreover $f^* \in C^2(\mathcal{M})$, then on the same event
    \begin{equation} \label{eqn:tf-prediction-bound}
        \big| f^E_1(\xquery) - f^*(\xquery) \big| \le F\, \big( \varepsilon_t + 2\, \mathrm{vol}(\mathcal{M})\, \mathrm{Dev}_{t,n} \big) + t\, \|\Delta_\mathcal{M} f^*\|_{\mathcal{L}^\infty(\mathcal{M})}.
    \end{equation}
\end{theorem}

\begin{figure}[!ht]
  \centering
  \includegraphics[scale=0.96]{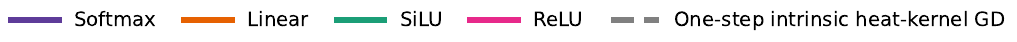}\\[0.4em]
  \begin{subfigure}[t]{0.32\textwidth}
    \centering
    \includegraphics[width=\linewidth]{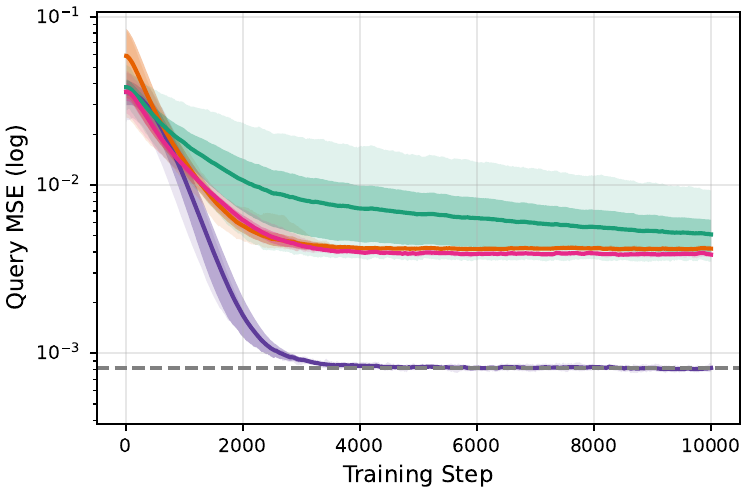}
    \caption{Torus $\mathbb{T}^2$, $\tGP=2$. Dead runs: 1 SiLU, 4 ReLU.}
    \label{fig:torus-loss}
  \end{subfigure}
  \begin{subfigure}[t]{0.32\textwidth}
    \centering
    \includegraphics[width=\linewidth]{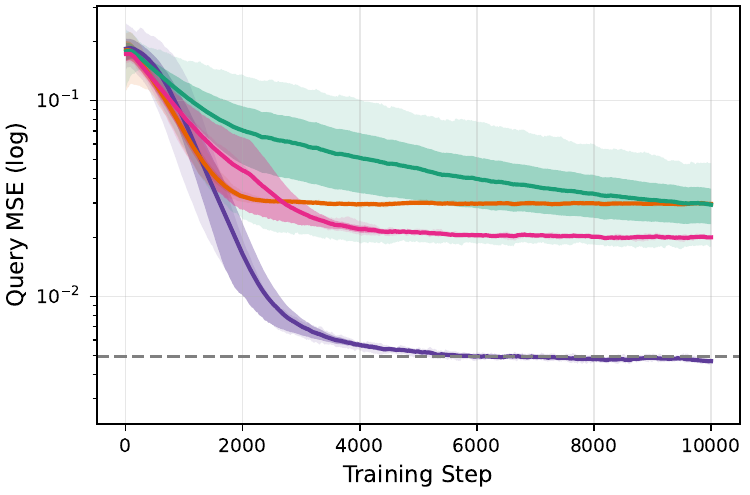}
    \caption{Sphere $\mathbb{S}^2$, $\tGP=0.5$. Dead runs: 6 ReLU.}
    \label{fig:sphere-loss}
  \end{subfigure}
  \begin{subfigure}[t]{0.32\textwidth}
    \centering
    \includegraphics[width=\linewidth]{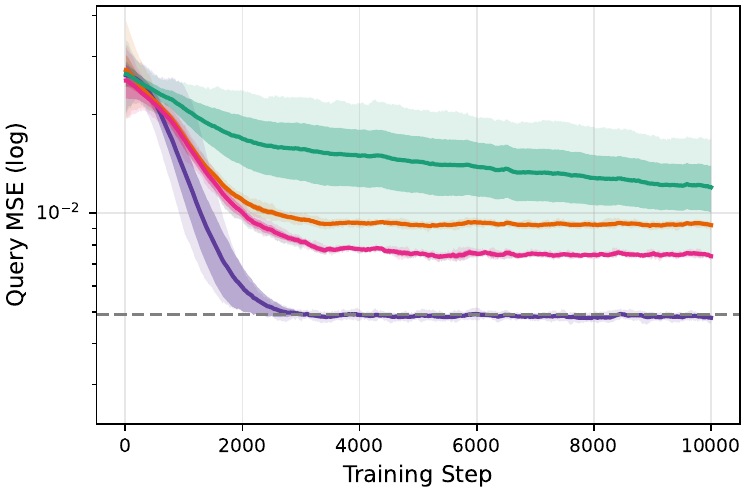}
    \caption{$\mathrm{SO}(3)$, $\tGP=1$. Dead runs: 10 ReLU.}
    \label{fig:so3-loss}
  \end{subfigure}
  \caption{Training loss (query MSE) of single-layer transformers with softmax, linear, SiLU and ReLU attention on the three manifolds ($K=64$), over 20 independently initialized runs per attention type: mean, 95\% confidence interval of the mean (dark band) and 10--90\% range of the runs (light band). Dashed: one step of normalized intrinsic heat-kernel gradient descent from $f_0 = 0$, with kernel time and step size tuned on separate prompts (Appendix~\ref{subsec:baselines}). On every manifold, the softmax transformer reaches the error of one step of intrinsic heat-kernel gradient descent.}
  \label{fig:loss}
\end{figure}

\begin{figure}[!hb]
  \centering
  \includegraphics[scale=0.96]{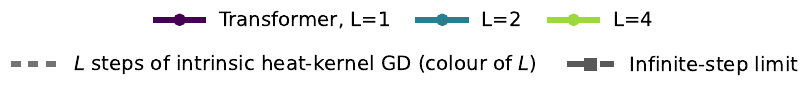}\\[0.4em]
  \begin{subfigure}[t]{0.32\textwidth}
    \centering
    \includegraphics[width=\linewidth]{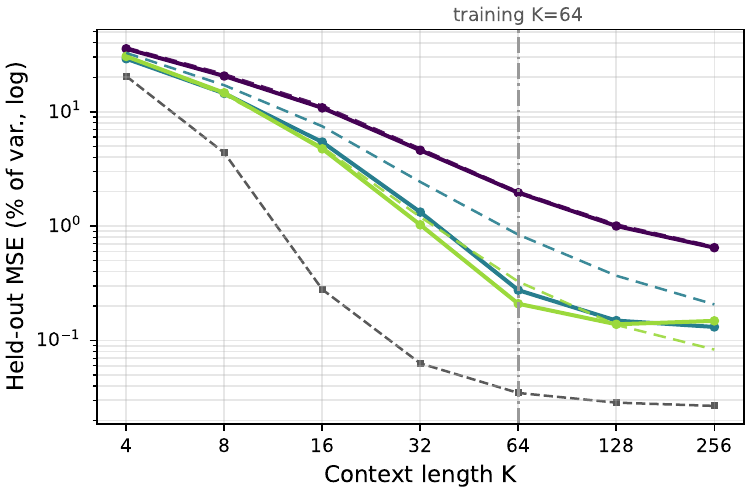}
    \caption{Torus $\mathbb{T}^2$, $\tGP=2$.}
    \label{fig:error-vs-context-torus}
  \end{subfigure}
  \begin{subfigure}[t]{0.32\textwidth}
    \centering
    \includegraphics[width=\linewidth]{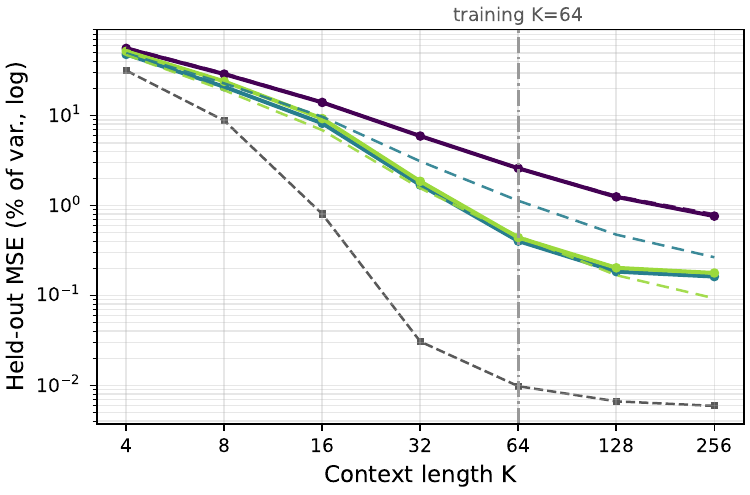}
    \caption{Sphere $\mathbb{S}^2$, $\tGP=0.5$.}
    \label{fig:error-vs-context-sphere}
  \end{subfigure}
  \begin{subfigure}[t]{0.32\textwidth}
    \centering
    \includegraphics[width=\linewidth]{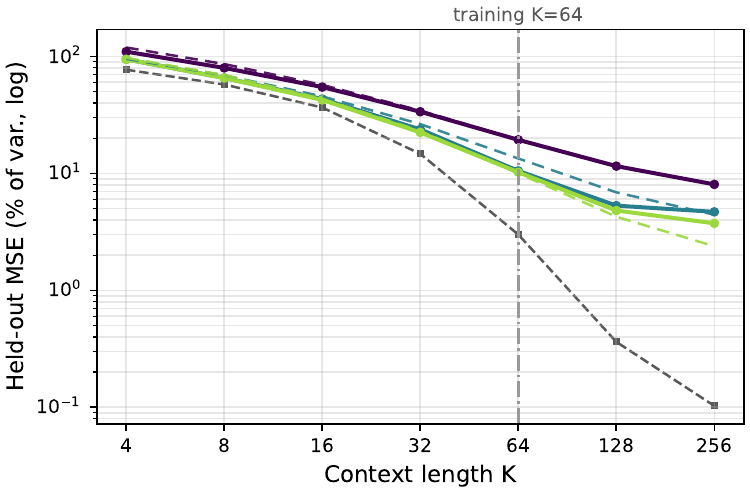}
    \caption{$\mathrm{SO}(3)$, $\tGP=1$.}
    \label{fig:error-vs-context-so3}
  \end{subfigure}
  \caption{Held-out error versus context length for softmax transformers with $L \in \{1, 2, 4\}$ layers on the three manifolds, each trained with $K=64$ context points (vertical line) for $50\mathrm{k}$ steps (solid). Dashed, in the colour of the same $L$: $L$ steps of normalized intrinsic heat-kernel gradient descent from $f_0=0$ for a fixed time and learning rate derived empirically. Grey dashed with squares: the infinite-step limit, i.e.\ the limit as the number of steps grows of (unnormalized) gradient descent with the intrinsic heat kernel $\mathbb{K}^\mathcal{M}_{\tGP}$ at the prior time. The error is the query MSE as a percentage of the prior variance on $4096$ held-out prompts.}
  \label{fig:error-vs-context}
\end{figure}

\begin{figure}[!ht]
  \centering
  \includegraphics[scale=0.96]{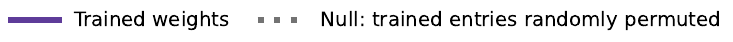}\\[0.4em]
  \begin{subfigure}[t]{0.32\textwidth}
    \centering
    \includegraphics[width=\linewidth]{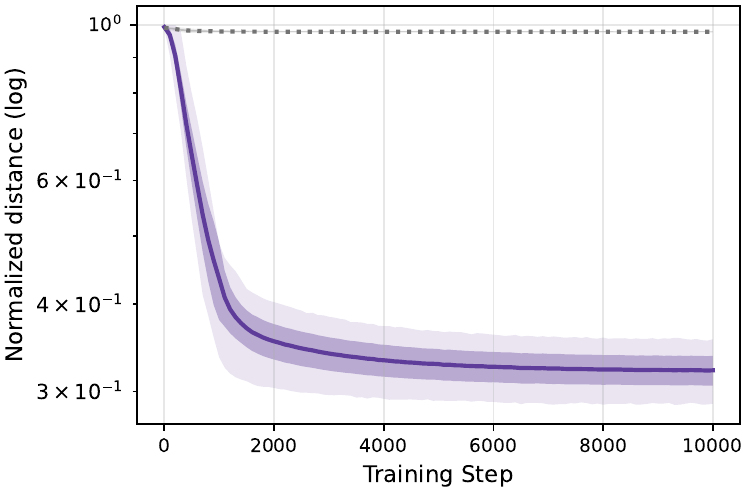}
    \caption{Torus $\mathbb{T}^2$, $\tGP=2$.}
    \label{fig:torus-distance}
  \end{subfigure}
  \begin{subfigure}[t]{0.32\textwidth}
    \centering
    \includegraphics[width=\linewidth]{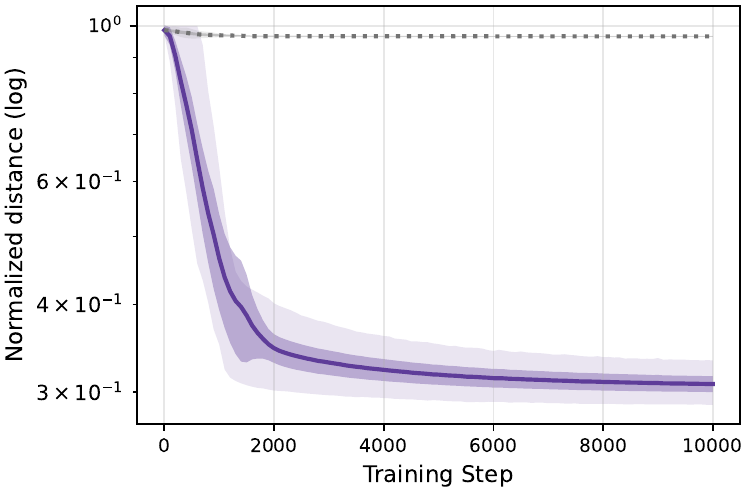}
    \caption{Sphere $\mathbb{S}^2$, $\tGP=0.5$.}
    \label{fig:sphere-distance}
  \end{subfigure}
  \begin{subfigure}[t]{0.32\textwidth}
    \centering
    \includegraphics[width=\linewidth]{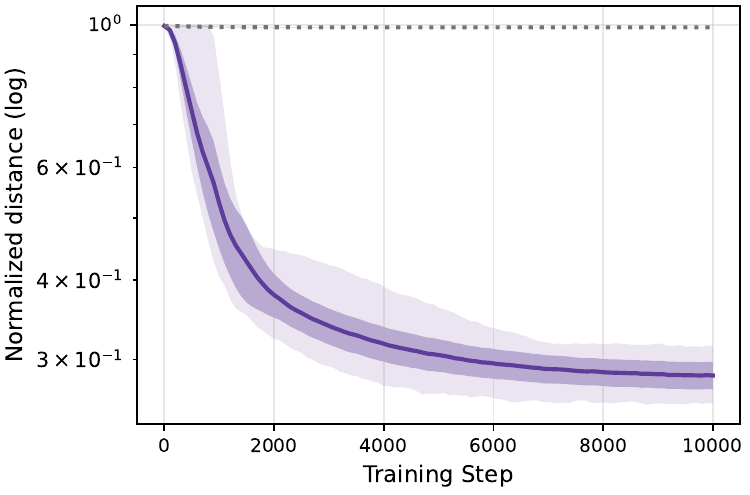}
    \caption{$\mathrm{SO}(3)$, $\tGP=1$.}
    \label{fig:so3-distance}
  \end{subfigure}
  \caption{Normalized Frobenius distance of the trained $W_Q^\top W_K$ of the single-layer softmax transformer to our predicted weights (Theorem~\ref{thm:euclidean-heat-transformer}, at the fitted time $t^*$; solid), over training, for 20 independently initialized runs per manifold: mean, 95\% confidence interval of the mean (dark band) and 10--90\% range of the runs (light band). Dotted: a permutation null, the same distance after the entries of the trained matrix are randomly permuted.}
  \label{fig:distance}
\end{figure}
\begin{figure}[!hb]
  \centering \includegraphics[width=0.85\linewidth]{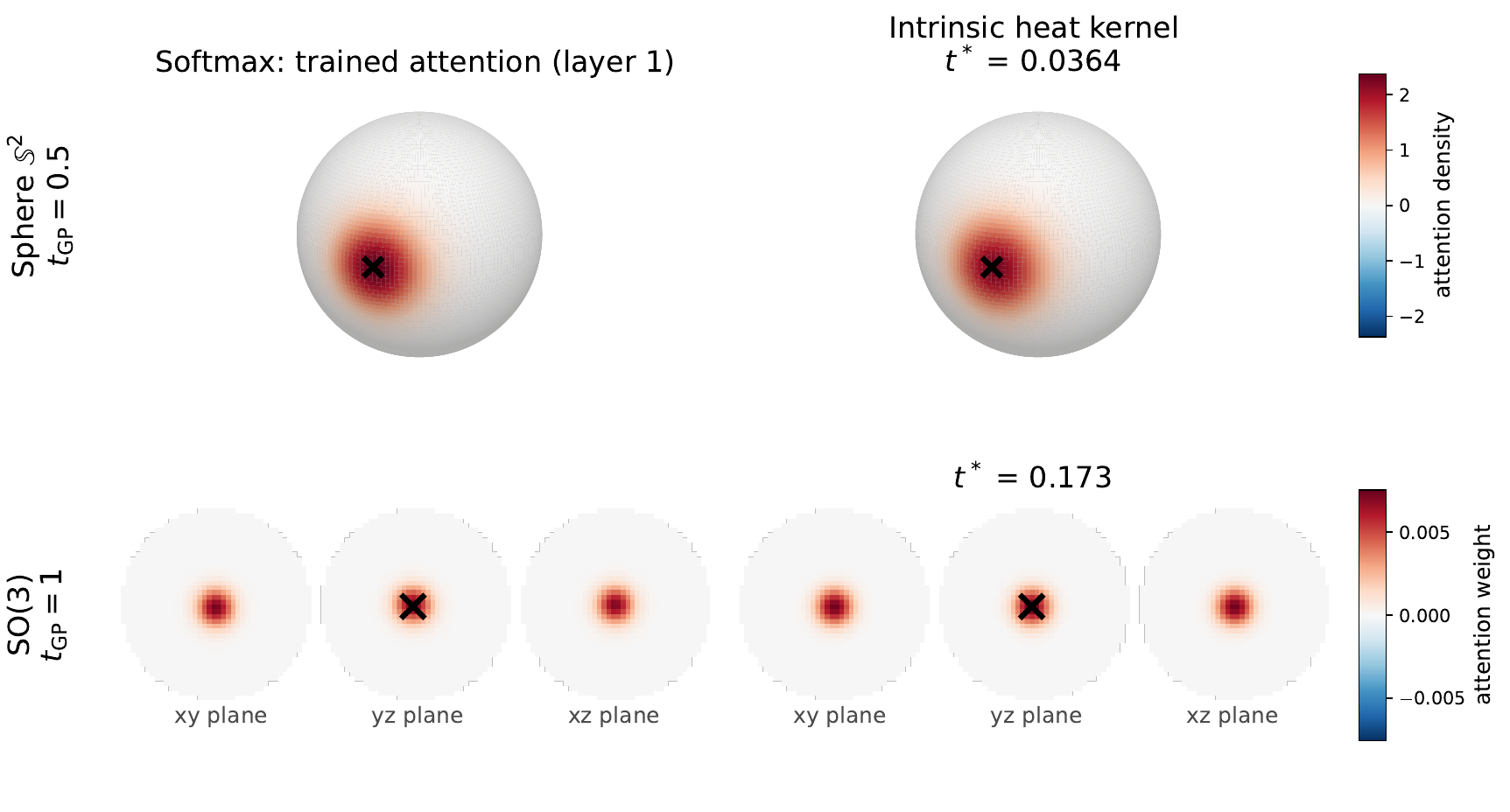}
  \caption{Trained attention versus the intrinsic heat kernel. Each row is a single-layer softmax transformer trained on in-context Gaussian-process regression on one manifold (top: sphere, $\tGP=0.5$; bottom: $\mathrm{SO}(3)$, $\tGP=1$; $K=64$ context points; the torus is shown in Figure~\ref{fig:intro}(a)). Left: the attention of the trained layer from the query point (marked $\times$) to keys over the whole manifold. Right: the intrinsic heat-kernel attention $K^{\mathcal{M}}_{t^*}(q,\cdot)$, normalized over the same keys, at the fitted time $t^*$. $\mathrm{SO}(3)$ is shown as three planar slices of the ball of rotation vectors (centre: identity; boundary: rotation angle $\pi$); the query is the identity.}
  \label{fig:attention-maps}
\end{figure}

Theorem~\ref{thm:population-softmax-descent} shows that a single softmax layer with fixed weights is a consistent in-context estimator of the ground truth at the query, without any knowledge of $\mathcal{M}$. Its error splits into three parts: a geometric bias $\varepsilon_t = O(t\log^2(1/t))$ from replacing intrinsic by ambient distances, a smoothing bias $t\|\Delta_\mathcal{M} f^*\|_\infty$ from the heat semigroup, and a sampling error $\mathrm{vol}(\mathcal{M})\, \mathrm{Dev}_{t,n} = O\big(\sqrt{\mathrm{vol}(\mathcal{M}) \log(1/\beta)/(n t^{m/2})}\big)$, which is governed by the effective number of neighbours $n t^{m/2}$. The time $t$ thus acts as a bandwidth and induces a bias--variance trade-off. Balancing the terms with $t \asymp n^{-2/(m+4)}$ gives an error of order $n^{-2/(m+4)}$ up to logarithmic factors; this rate depends on the intrinsic dimension $m$ and not on the ambient dimension $d$.
The geometry of $\mathcal{M}$ enters through the constants: the reach, injectivity radius and curvature through $t_2$ and $C_A$, and the volume through $\mathrm{vol}(\mathcal{M})$. For deeper transformers, Theorem~\ref{thm:Manifold-descent-via-softmax} transfers guarantees for the normalized platonic transformer to the softmax transformer.

\section{Experimental Verification} \label{sec:experiments}

We test the theory on in-context regression over three manifolds of different dimension and curvature: the flat torus $\mathbb{T}^2 \subset \mathbb{R}^4$, the sphere $\mathbb{S}^2 \subset \mathbb{R}^3$ and the rotation group $\mathrm{SO}(3) \subset \mathbb{R}^9$ (Appendix~\ref{sec:manifolds}). We ask two questions. First, does a trained softmax transformer perform in-context regression as well as intrinsic heat-kernel gradient descent, and is this specific to the softmax? Second, does it do so through the mechanism of Section~\ref{sec:approximation-results}, that is, with the weights of Theorem~\ref{thm:euclidean-heat-transformer} and attention that approximates the heat kernel?

\noindent \textbf{Setup.} Each prompt has $K = 64$ context points and a query, drawn uniformly from the Riemannian volume. The labels at the context points and the query are a joint sample of a Gaussian process with covariance $\mathbb{K}^\mathcal{M}_{\tGP}$, the intrinsic heat kernel at the prior time $\tGP$, without label noise. Each token is $z = (1, \varphi(x), \|\varphi(x)\|^2, y)$, where $\varphi$ is the embedding. As is standard in theoretical analyses of in-context learning \citep{vonoswald2023transformerslearnincontextgradient, cheng2024transformersimplementfunctionalgradient}, each token stacks an input with its label, and the query carries $y = 0$. The constant and norm coordinates are the features that the bilinear layer of Proposition~\ref{prop:bilinear-outputs-normed} produces; we supply them directly, so the models consist of attention layers only. The prediction is the label coordinate of the output query token. Models are trained on fresh prompts at every step, so the training loss is an unbiased estimate of the error on unseen prompts. We report the query mean squared error as a percentage of the prior variance. As a reference we use $L$ steps of normalized intrinsic heat-kernel gradient descent from $f_0 = 0$, the iteration that Theorem~\ref{thm:Manifold-descent-via-softmax} compares the softmax transformer with, with one kernel time and step size shared by all steps and tuned on separate prompts. Further details are in Appendix~\ref{subsec:template-convergence-details}.

\noindent \textbf{In-context learning as intrinsic gradient descent.} Not all transformers match intrinsic gradient descent: among single-layer transformers that differ only in their attention activation, only the softmax transformer does. Figure~\ref{fig:loss} shows the training loss of single-layer transformers with softmax attention and with three pointwise activations (linear, SiLU and ReLU; Appendix~\ref{sec:attention-activations}), over $20$ independently initialized runs each. On every manifold, the softmax transformer reaches the error of one step of normalized intrinsic heat-kernel gradient descent, as Theorem~\ref{thm:Manifold-descent-via-softmax} predicts for one layer. The same architecture with any of the other activations falls far short of this error: linear, SiLU and ReLU attention end between about $4$ and $6.5$ times higher than the softmax on the torus and the sphere, and between $1.5$ and $2.5$ times higher on $\mathrm{SO}(3)$.

Deeper softmax transformers match or exceed several steps of intrinsic gradient descent. Figure~\ref{fig:error-vs-context} shows the held-out error of softmax transformers with $L \in \{1, 2, 4\}$ layers, each trained with $K = 64$ context points for $50{,}000$ steps and evaluated with $K$ between $4$ and $256$, against $L$ steps of normalized intrinsic gradient descent. At $K = 64$, a single layer again matches one step of descent on all three manifolds. With two layers, the transformer is well below two steps of descent: $0.28\%$ versus $0.84\%$ on the torus, $0.40\%$ versus $1.13\%$ on the sphere and $10.5\%$ versus $13.4\%$ on $\mathrm{SO}(3)$. With four layers, it is below or level with four steps: $0.21\%$ versus $0.33\%$, $0.44\%$ versus $0.46\%$ and $10.2\%$ versus $10.0\%$. The descent baseline shares one kernel time and step size across all steps, whereas Theorem~\ref{thm:Manifold-descent-via-softmax} allows a different step size in every layer, and the layers of a transformer can also use different kernel times. This additional freedom is a likely explanation for the advantage of the deeper transformers. Although trained only at $K = 64$, all models keep improving up to $K = 256$, as do the descent baselines whose kernel time and step size were fixed at $K = 64$. This is consistent with the theory: since the softmax normalizes the attention weights over the keys, the effective step size does not depend on the number of context points (Corollary~\ref{cor:euclidean-heat-bayesian}). All models remain above the Gaussian-process posterior mean, the Bayes-optimal predictor under the prior ($0.035\%$ on the torus and $3.0\%$ on $\mathrm{SO}(3)$ at $K = 64$). This is expected, since finitely many steps of normalized descent do not compute the posterior mean. Each depth is a single training run, and the training loss of the deeper models was still decreasing slowly after $50{,}000$ steps.

\noindent \textbf{Mechanism behind in-context learning.} Matching the error of intrinsic gradient descent does not by itself show that the transformer performs it. We therefore examine the trained weights and the trained attention directly. First, training converges to the weights predicted by Theorem~\ref{thm:euclidean-heat-transformer}, namely the query--key product $W_Q^\top W_K = M_t$, with $1/(2t)$ on the diagonal of the embedding block and $-1/(4t)$ in the entry that multiplies $\|\varphi\|^2$. Many matrices give exactly the same attention, however. We therefore compare the trained matrix with $M_t$ up to such attention-equivalent matrices, fitting the time $\tilde{t}$ in closed form (Appendix~\ref{subsec:template-convergence-details}). After $10{,}000$ steps, the relative distance $\tilde{d}$ is $1.6\%$ on the torus, $0.8\%$ on the sphere and $5.5\%$ on $\mathrm{SO}(3)$ (mean over $20$ runs), against $97\%$, $95\%$ and $99\%$ when the entries of the trained matrix are randomly permuted (Figures~\ref{fig:distance} and~\ref{fig:distance-equiv}). The distance stays low when the embedding is translated, which changes the trained matrix substantially but not its attention-relevant part (on $\mathrm{SO}(3)$ after longer training; Appendix~\ref{sec:offset}).
Second, the trained attention approximates the intrinsic heat kernel. Figures~\ref{fig:intro}(a) and~\ref{fig:attention-maps} compare the attention of a trained layer from a fixed query to keys over the whole manifold with the intrinsic heat kernel $\mathbb{K}^\mathcal{M}_{\tilde{t}}(\xquery, \cdot)$, normalized over the same keys, at the fitted time. On every manifold, the trained softmax attention concentrates around the query in the same way as the heat kernel. On the torus, its total-variation distance to the heat kernel is $0.03$, against $0.76$ for linear and $0.56$ for ReLU attention; on the sphere and $\mathrm{SO}(3)$ it is $0.02$ and $0.07$. The attention of the pointwise activations does not concentrate around the query (Figures~\ref{fig:attention-maps-linear}--\ref{fig:attention-maps-relu}). Together with the convergence of the weights, this indicates that the trained softmax transformer performs in-context regression through normalized heat-kernel descent.
\section{Conclusions}
In this paper we study the ability of transformer layers to learn arbitrary geometries in context. We first show that softmax transformers with fixed weights implement normalized Euclidean heat-kernel descent, i.e.\ heat-kernel descent with a context-adaptive learning rate, without requiring the tokens to lie on the sphere. We then progress to the more realistic setting on nonlinear manifold-supported data distributions. Here, our approach relies on a novel interpretation of the query-key-softmax operation of the attention mechanism as approximating the heat kernel intrinsic to the geometry of the data manifold, with the value matrix controlling the step size. We show that the softmax transformer tracks with normalized intrinsic heat-kernel descent uniformly over queries and layers, and that a single softmax layer is a consistent in-context estimator at a rate governed by the intrinsic dimension.
We complement our theoretical findings with controlled
experiments on three distinct manifolds---the torus, the
sphere, and $\mathrm{SO}(3)$---providing empirical evidence
that softmax transformers not only emulate intrinsic
heat-kernel descent but also recover the parameter
configurations predicted by our theory. We hope these
results pave the way for a deeper understanding of the
capabilities and limitations of in-context learning
through the lens of geometry. 

\section*{Acknowledgments}
Juan Cerviño is currently employed by Amazon.
This work was conducted while he was at the Massachusetts
Institute of Technology (MIT). The views expressed in this
paper are those of the authors and do not necessarily
reflect the views of Amazon.
\bibliography{refs}
\bibliographystyle{tmlr}

\newpage
\appendix

\section{Additional Related Work}
\label{sec:additional_related_work}

\paragraph{Optimality of ICL via GD}
At a high level, this line of work has shown that training transformers on autoregressive objectives can be seen as implementing gradient descent. In other words, each successive application of the transformer layer is able to produce a better approximation to a first-order stationary point by implementing the well-known method of gradient descent. Some works have shown that there exist particular parameterizations that enable the transformer architecture to learn in-context as \textit{mesa}-optimizers \cite{vonoswald2023transformerslearnincontextgradient}. Some other works extend this view and show that an attention layer implements a single iteration of preconditioned gradient descent toward the global objective \cite{ahn2023transformers}. Other works have built on these two and shown the conditions under which the trained one-layer model will implement a single step of GD on the least-squares linear regression objective \cite{mahankali2024one}. Other works have focused on higher-order methods functions in relationship to ICL \cite{fu2023transformers}.

\paragraph{Bayesian View and Kernel-Based ICL}
An alternative way of looking at the in-context learning problem is by thinking of the prompt as conditioning the output of an LLM. This approach allows looking at the problem from a Bayesian view.  Some works are able to show the conditions under which ICL is able to infer the correct ``latent concept" and thus correctly condition the output of the LLM \cite{xie2022explanation,panwarcontext}. Some works have pushed these ideas further by coming up with ICL architectures \cite{muller2023pfns4bo}. Other works have presented the mechanisms under which ICL is possible \cite{falck2024context,zhang2025and,arora2025bayesian}. Another related line of work has provided explanations on the ICL phenomenon based on kernel machines by viewing in-context samples as kernel regression \cite{han2025understanding,aksenov2024linear,han2023explaining}.

\paragraph{ICL on Manifolds and Heat Flow}
To the best of our knowledge, the only other works that theoretically analyze in-context learning on manifolds are \citeauthor{shen2025understandingincontextlearningstructured} and \citeauthor{seo2026nonparametric}.
The setup of \citeauthor{shen2025understandingincontextlearningstructured} differs from ours in several key respects. First, they consider transformers with ReLU activation-based attention and then softmax attention only in the final layer. Second, their construction relies on specific positional encoding schemes in both the tokenization and weight matrix design that require to reexpress the whole transformer architecture. Lastly, we do not employ the Hölder function assumption on the functions that our model can learn. Meanwhile, \citeauthor{seo2026nonparametric} considers softmax attention with ReLU feed-forward networks but focuses on showing that the transformer block can theoretically approximate an oracle tangent-space local polynomial estimator, rather than proposing a practical mechanism. Further, they require hard-coding some geometric properties of the manifold in their weights and require additional components in their experiments, such as workspace self-attention and a GELU FFN. The general perspective of the forward pass as approximating heat flow has been made precise in the setting of convolutional networks \cite{tandon2026consistent}, and there are emerging attempts to extend a similar dynamical systems intuition to the transformer setting \cite{rigollet2025meanfield, bruno2025multiscale}, and even self-supervised learning more generally \cite{tandon2026localejepa}. 

\section{Diffusion Spaces}
\label{sec:diffusion-spaces}

\paragraph{Diffusion Spaces}
We follow the definition from \cite{devito2019reproducingkernelhilbertspaces}[Equation 4.6]. For all $t > 0$, set
\begin{equation}
\mathcal{H}^t = e^{-\frac{t}{2}\Delta}L^2(M),
\end{equation}
which becomes a Hilbert space with respect to the scalar product
\begin{equation}
\langle f, h \rangle_{\mathcal{H}^t} = \left\langle e^{\frac{t}{2}\Delta}f, e^{\frac{t}{2}\Delta}g \right\rangle_{L^2}. 
\end{equation}

\begin{definition}
    Given a function $f$ defined over the manifold, the associated norm over the diffusion space is
\begin{align}
    ||f||_{\mathcal{H}^t(\mathcal{M})} = \sqrt{\langle f, f \rangle_{\mathcal{H}^t} }.
\end{align}
\end{definition}

\paragraph{Sup Norm over Manifolds} Another commonly used norm in the paper is the \textit{supremum norm} over the manifold. Given a function $f$, we define its supremum norm over the manifold $\|f\|_{\mathcal{L}^\infty(\mathcal{\mathcal{M}})}$ as

\begin{definition} For a bounded function $f : \mathcal{M}\to \mathbb{R}$ (or $\mathbb{C}$) and an open subset $U$ of a Riemannian manifold $M$, the sup norm is
\begin{align}
    \|f\|_{\mathcal{L}^\infty(\mathcal{U})} = \sup_{x \in U} |f(x)|.
\end{align}
\end{definition}

\section{Proofs of Results}
\subsection{Approximation Results}

\label{sec:appendix-proofs}
\subsubsection{Architecture and Tokenization}
\begin{proposition}
Proof of Proposition \ref{prop:bilinear-outputs-normed}
\end{proposition}
\begin{proof}
    We follow the proof of Theorem 2 in \cite{sun2025roletransformerfeedforwardlayers}. Rows $d+2, \dots, \bar{d}$ of $Z$ (the zero block of Definition~\ref{defn:prompt}) are indexed by the pairs $\{(j,k) : 1 \le j \le k \le d\}$; there are $d(d+1)/2 = \bar{d} - d - 1$ such pairs. Recall that row $1$ of $Z$ is constant and row $j+1$ contains the coordinate $x_j$, for $1 \le j \le d$. Let
    \[\mathbf{W}_0 = \tbt{\mathbf{0}_{(d+1)\times(d+1)}}{\mathbf{0}}{\widetilde{\mathbf{W}}_0}{\mathbf{0}} \in \mathbb{R}^{\bar{d} \times \bar{d}},\]
    where $\widetilde{\mathbf{W}}_0 \in \mathbb{R}^{(\bar{d}-d-1) \times (d+1)}$ has rows indexed by the pairs, and define $\mathbf{W}_1$ in the same way. Set
    \[ \widetilde{\mathbf{W}}_0[(j,k), j+1] = \widetilde{\mathbf{W}}_1[(j,k), j+1] = 1 \text{ if } j = k, \qquad \text{all other entries } 0. \]
    Then $\big(\tbt{\mathbf{W}_0}{\mathbf{0}}{\mathbf{0}}{0} Z\big) \odot \big(\tbt{\mathbf{W}_1}{\mathbf{0}}{\mathbf{0}}{0} Z\big)$ has entry $(x^{(a)}_j)^2$ in row $(j,j)$ and column $a$, and all its other entries vanish; in particular, the label row is not used. Let $\rmW_P \in \mathbb{R}^{(\bar{d}+1) \times (\bar{d}+1)}$ have columns $d+2, \dots, \bar{d}$ indexed by the pairs, with
    \[ \rmW_P[i, (j,k)] = \begin{cases}
        1, & \text{if } j = k \text{ and } i = d+2, \\
        0, & \text{otherwise},
    \end{cases}\]
    and all other columns zero. Then the increment $\mathsf{bilin}(Z) - Z = \rmW_P(\cdots)$ has entry $\sum_{j=1}^d (x^{(a)}_j)^2 = \|x^{(a)}\|^2$ in row $d+2$ and column $a$, for every token $a \le n+1$, and zeros elsewhere. Since row $d+2$ of $Z$ is zero, $\mathsf{bilin}(Z)$ is as claimed in \eqref{norm_tokenization}.
\end{proof}
\begin{theorem}
    Proof of Theorem \ref{thm:euclidean-heat-transformer}
\end{theorem}
\begin{proof}
    Write $z_a$ for column $a$ of the current prompt, $a = 1, \dots, n+1$, and $x^{(n+1)} := \xquery$.

    \textit{Step 1 (features).} By Proposition~\ref{prop:bilinear-outputs-normed}, after the bilinear layer, rows $1$, $2{:}d+1$ and $d+2$ of every column contain $1$, $x^{(a)}$ and $\|x^{(a)}\|^2$, and row $\bar{d}+1$ contains the label ($y^{(a)}$ for $a \le n$ and $0$ for the query). The value matrices $\rmW^\ell_V$ only write into row $\bar{d}+1$ (Step 3), so rows $1, \dots, \bar{d}$ are the same in every layer.

    \textit{Step 2 (attention weights).} By \eqref{eqn:qkv-weights}, the only nonzero entries of $\rmW^t_Q z_a$ and $\rmW^t_K z_b$ are
    \begin{equation*}
        \rmW^t_Q z_a = \Big( -\tfrac{1}{4t} x^{(a)},\; -\tfrac{1}{4t}\|x^{(a)}\|^2,\; 0, \dots, 0 \Big)^\top, \qquad
        \rmW^t_K z_b = \big( -2x^{(b)},\; 1,\; 0, \dots, 0 \big)^\top,
    \end{equation*}
    so that
    \begin{equation*}
        [Z^\top (\rmW^t_Q)^\top \rmW^t_K Z]_{ab} = (\rmW^t_Q z_a)^\top (\rmW^t_K z_b) = -\frac{1}{4t}\big( \|x^{(a)}\|^2 - 2 x^{(a)\top} x^{(b)} \big) = -\frac{1}{4t}\big( \|x^{(a)} - x^{(b)}\|^2 - \|x^{(b)}\|^2 \big).
    \end{equation*}
    The masked softmax of Definition 5 normalizes each column $b$ over the rows $a \le n$ and sets row $n+1$ to zero. The factor $e^{\|x^{(b)}\|^2/(4t)}$ depends only on the column and cancels, and so does the prefactor $(4\pi t)^{-m/2}$. Hence
    \begin{equation} \label{eqn:softmax-normalized-gaussian}
        [h(\rmW^t_Q Z, \rmW^t_K Z)]_{ab} = P(x^{(b)}, x^{(a)}) := \frac{e^{-\|x^{(a)} - x^{(b)}\|^2/(4t)}}{\sum_{k=1}^n e^{-\|x^{(k)} - x^{(b)}\|^2/(4t)}} = \frac{\mathbb{K}^E_t(x^{(b)}, x^{(a)})}{\sum_{k=1}^n \mathbb{K}^E_t(x^{(b)}, x^{(k)})}
    \end{equation}
    for $a \le n$, and $[h]_{n+1, b} = 0$.
    Note that, because softmax normalizes over the first index, $\rmW_Q$ acts on the tokens being attended to and $\rmW_K$ on the attending token; this is the reverse of the usual naming but consistent with Definition 5.

    \textit{Step 3 (value update).} Let $Y_\ell \in \mathbb{R}^{1 \times (n+1)}$ denote row $\bar{d}+1$ of the prompt before the attention of layer $\ell$. Since $\rmW^\ell_V Z$ has $-r_\ell Y_\ell$ as its last row and zeros elsewhere, the attention layer changes only row $\bar{d}+1$:
    \begin{equation*}
        Y^{(b)}_{\ell+1} = Y^{(b)}_\ell - r_\ell \sum_{a=1}^n Y^{(a)}_\ell\, P(x^{(b)}, x^{(a)}), \qquad b = 1, \dots, n+1.
    \end{equation*}

    \textit{Step 4 (induction).} We claim that $Y^{(b)}_\ell = y^{(b)} - f_\ell(x^{(b)})$ for $b \le n$ and $Y^{(n+1)}_\ell = -f_\ell(\xquery)$, where $f_\ell$ is defined by \eqref{eqn:normalized-heat-descent}. For $\ell = 0$ this holds because $f_0 \equiv 0$. If it holds for $\ell$, Step 3 gives, for $b \le n$,
    \begin{equation*}
        Y^{(b)}_{\ell+1} = y^{(b)} - f_\ell(x^{(b)}) - r_\ell \sum_{a=1}^n \big(y^{(a)} - f_\ell(x^{(a)})\big) P(x^{(b)}, x^{(a)}) = y^{(b)} - f_{\ell+1}(x^{(b)}),
    \end{equation*}
    and similarly $Y^{(n+1)}_{\ell+1} = -f_{\ell+1}(\xquery)$. By Definition~\ref{def:transformer-architecture}, $\TF^\ell$ consists of the bilinear layer followed by the $\ell+1$ attention layers $0, \dots, \ell$, so $[\TF^\ell(Z)]_{\bar{d}+1, n+1} = Y^{(n+1)}_{\ell+1} = -f_{\ell+1}(\xquery)$, which is \eqref{eqn:thm8-readout}.

    \textit{Step 5 (equivalent form).} Since $\sum_{k} \mathbb{K}^E_t(z, x^{(k)}) = n\, q_{t,n}(z)$, the update in \eqref{eqn:normalized-heat-descent} equals $\frac{r_\ell}{q_{t,n}(z)} \cdot \frac{1}{n}\sum_i (y^{(i)} - f_\ell(x^{(i)}))\, \mathbb{K}^E_t(z, x^{(i)}) = \frac{r_\ell}{q_{t,n}(z)}\, g^E_\ell(z)$.
\end{proof}

\begin{corollary}
    Proof of Corollary \ref{cor:euclidean-heat-bayesian}
\end{corollary}

\begin{proof}
    Let $k := (e^{-\|\xquery - x^{(i)}\|^2/(4t)})_{i \le n}$, $K := (e^{-\|x^{(i)} - x^{(j)}\|^2/(4t)})_{i,j \le n}$, $D := \mathrm{diag}(s(x^{(1)}), \dots, s(x^{(n)}))$, $P := D^{-1}K$ and $p := k/s(\xquery)$. By the proof of Theorem~\ref{thm:euclidean-heat-transformer} (the prefactor $(4\pi t)^{-m/2}$ cancels), the residuals $e_\ell := (y^{(i)} - f_\ell(x^{(i)}))_{i \le n}$ satisfy $e_{\ell+1} = (I - rP)e_\ell$ with $e_0 = y$, and $f_{\ell+1}(\xquery) = f_\ell(\xquery) + r\, p^\top e_\ell$. Since the points are distinct, the Gaussian Gram matrix $K$ is positive definite. Hence $P$ is similar to $D^{-1/2}KD^{-1/2} \succ 0$, and, being entrywise nonnegative with unit row sums, it has eigenvalues in $(0,1]$. For $r \in (0,2)$, the eigenvalues of $I - rP$ therefore lie in $(-1, 1)$, so $(I - rP)^\ell \to 0$ and
    \begin{equation*}
        f_{\ell+1}(\xquery) = r\, p^\top \sum_{k=0}^{\ell} (I - rP)^k y \;\longrightarrow\; p^\top P^{-1} y = \frac{k^\top K^{-1} D\, y}{s(\xquery)}.
    \end{equation*}
    Under the assumed Gaussian model, $\mathrm{Cov}(y^{(1:n)}) = D^{-1}KD^{-1}$ and $\mathrm{Cov}(y^{(n+1)}, y^{(1:n)}) = k^\top D^{-1}/s(\xquery)$, so the posterior mean, which is the Bayes optimal predictor under squared loss, is
    \begin{equation*}
        \frac{k^\top D^{-1}}{s(\xquery)} \big(D^{-1} K D^{-1}\big)^{-1} y = \frac{k^\top K^{-1} D\, y}{s(\xquery)}.
    \end{equation*}
\end{proof}

\subsubsection{ICL On Arbitrary Geometries}

\begin{lemma}
    Proof of \Lemref{lem: platonic transformers}
\end{lemma}
\begin{proof}
    Let $Z = \mathsf{bilin}(\tilde{Z};\rmW_P, \rmW_0, \rmW_1)$ be as in Proposition~\ref{prop:bilinear-outputs-normed}, and use the value matrices of \cite{cheng2024transformersimplementfunctionalgradient},
    \begin{equation*}
        \rmW^\ell_V := -\frac{r_\ell}{n}\, e_{\bar{d}+1} e_{\bar{d}+1}^\top.
    \end{equation*}
    Since $\rmW^\ell_V$ only writes into row $\bar{d}+1$, rows $1, \dots, \bar{d}$ of every token are the same in every layer. In particular, rows $2, \dots, d+1$ contain the positions $x^{(1)}, \dots, x^{(n)}, \xquery \in \mathcal{M}$ in every layer, so the activation \eqref{eqn:platonic-activation} only evaluates $\mathbb{K}^\mathcal{M}_t$ at points of $\mathcal{M}$ and is well defined throughout.

    Let $Y_\ell \in \mathbb{R}^{1 \times (n+1)}$ denote row $\bar{d}+1$ of the prompt before the attention of layer $\ell$. Since $\rmW^\ell_V Z$ has $-\frac{r_\ell}{n} Y_\ell$ as its last row and zeros elsewhere, the attention layer $Z + \rmW^\ell_V Z h^\mathcal{M}(Z)$ changes only row $\bar{d}+1$:
    \begin{equation*}
        Y^{(b)}_{\ell+1} = Y^{(b)}_\ell - \frac{r_\ell}{n} \sum_{a=1}^n Y^{(a)}_\ell\, \mathbb{K}^\mathcal{M}_t(x^{(a)}, x^{(b)}), \qquad b = 1, \dots, n+1,
    \end{equation*}
    where the sum runs only over $a \le n$ because row $n+1$ of $h^\mathcal{M}(Z)$ vanishes; in particular, the query entry $Y^{(n+1)}_\ell$ never enters the update. We claim that $Y^{(b)}_\ell = y^{(b)} - f_\ell(x^{(b)})$ for $b \le n$ and $Y^{(n+1)}_\ell = -f_\ell(\xquery)$, with $f_\ell$ as in \eqref{eqn:platonic-descent}. For $\ell = 0$ this holds because $f_0 \equiv 0$. If it holds for $\ell$, then, using the symmetry $\mathbb{K}^\mathcal{M}_t(x^{(a)}, x^{(b)}) = \mathbb{K}^\mathcal{M}_t(x^{(b)}, x^{(a)})$, for $b \le n$
    \begin{equation*}
        Y^{(b)}_{\ell+1} = y^{(b)} - f_\ell(x^{(b)}) - \frac{r_\ell}{n} \sum_{a=1}^n \big(y^{(a)} - f_\ell(x^{(a)})\big)\, \mathbb{K}^\mathcal{M}_t(x^{(b)}, x^{(a)}) = y^{(b)} - f_{\ell+1}(x^{(b)}),
    \end{equation*}
    and similarly $Y^{(n+1)}_{\ell+1} = -f_{\ell+1}(\xquery)$. As in the proof of Theorem~\ref{thm:euclidean-heat-transformer}, $\TF^\ell_\mathcal{M}$ consists of the bilinear layer followed by the attention layers $0, \dots, \ell$, so $[\TF^\ell_\mathcal{M}(Z)]_{\bar{d}+1, n+1} = Y^{(n+1)}_{\ell+1} = -f_{\ell+1}(\xquery)$.

    Finally, $\mathbb{K}^\mathcal{M}_t$ is the reproducing kernel of $\mathcal{H}^t(\mathcal{M})$ (Appendix~\ref{sec:diffusion-spaces}), so by \eqref{kernel_gradient_direction} with $\mathcal{K} = \mathbb{K}^\mathcal{M}_t$, the update \eqref{eqn:platonic-descent} is a step of gradient descent on the in-context loss in $\mathcal{H}^t(\mathcal{M})$ with learning rate $r_\ell$, up to the positive constant $c$.
\end{proof}
\begin{lemma}
    Proof of Lemma \ref{lem:geodesic-heat-kernel}
\end{lemma}
\begin{proof}
Write $r := \|x - y\|$, $d := d_\mathcal{M}(x,y)$ and $\delta := d^2 - r^2$. Set $\varepsilon_0 := \inj(\mathcal{M})/2$ and $r_0 := \min\{\tau_\mathcal{M}, \inj(\mathcal{M})/3\}$, and fix once and for all an integer $N \ge \max\{A^2/4 + 1,\ \lfloor m/2 \rfloor + 1\}$. The proof combines three ingredients: the parametrix expansion of the heat kernel, a quadratic bound on its leading amplitude, and a comparison of geodesic and chordal distance.

\textit{Step 1 (parametrix expansion).} By the Minakshisundaram--Pleijel construction of the heat kernel on a compact manifold \citep[Ch.~2]{BerlineGetzlerVergne1992}, there exist smooth functions $u_0, u_1, \dots$ on the compact set $\{(x,y) \in \mathcal{M}\times\mathcal{M} : d_\mathcal{M}(x,y) \le \varepsilon_0\}$ such that, for the integer $N > m/2$ fixed above, there is a constant $C_N$ with
\begin{equation} \label{eqn:parametrix}
    \left| \mathbb{K}^\mathcal{M}_t(x,y) - (4\pi t)^{-\frac{m}{2}} e^{-\frac{d^2}{4t}} \sum_{k=0}^N t^k u_k(x,y) \right| \le C_N\, t^{N - \frac{m}{2}}
\end{equation}
for all $t \in (0,1]$ and all $x,y$ with $d_\mathcal{M}(x,y) \le \varepsilon_0$. The leading coefficient is $u_0(x,y) = \mathcal{J}_x(v)^{-1/2}$, where $y = \exp_x(v)$ and $\mathcal{J}_x(v) = \det(d\exp_x)_v$ is the Jacobian of the exponential map (equivalently, $u_0$ is the square root of the Van Vleck--Morette determinant).

\textit{Step 2 (the leading amplitude is $1 + O(d^2)$).} In normal coordinates centred at $x$, the metric satisfies $\mathfrak{g}_{ij}(v) = \delta_{ij} + O(|v|^2)$, with no linear term \citep{Petersen2016RiemannianGeometry}. Consequently $\mathcal{J}_x(v) = \sqrt{\det \mathfrak{g}(v)} = 1 + O(|v|^2)$; more precisely, $\mathcal{J}_x(v) = 1 - \tfrac{1}{6}\mathrm{Ric}_x(v,v) + O(|v|^3)$. Hence the function $F(x,v) := u_0(x, \exp_x v)$ satisfies $F(x,0) = 1$ and $\partial_v F(x,0) = 0$. Since $F$ is smooth on the compact set $\{(x,v) \in T\mathcal{M} : |v| \le \varepsilon_0\}$, Taylor's theorem gives a constant $C_1$ with
\begin{equation} \label{eqn:u0-quadratic}
    |u_0(x,y) - 1| \le C_1\, d_\mathcal{M}(x,y)^2 \qquad \text{whenever } d_\mathcal{M}(x,y) \le \varepsilon_0.
\end{equation}
Likewise $C_2 := \max_{1 \le k \le N} \sup_{d \le \varepsilon_0} |u_k| < \infty$, so $S_N := \sum_{k=1}^N t^k u_k$ satisfies $|S_N| \le N C_2\, t$ for $t \le 1$. Set $U := \sup_{d \le \varepsilon_0}|u_0| + N C_2$, so that $|u_0 + S_N| \le U$.

\textit{Step 3 (geodesic versus chordal distance).} By Lemma~\ref{lem:metric-distortion}, whenever $r \le r_0$,
\begin{equation*}
    0 \le \delta \le \frac{r^4}{5\tau_\mathcal{M}^2}, \qquad d \le \tfrac{13}{12}\, r.
\end{equation*}
In particular $d \le \tfrac{13}{12}\cdot\tfrac{\inj(\mathcal{M})}{3} < \varepsilon_0$, so \eqref{eqn:parametrix} and \eqref{eqn:u0-quadratic} apply.

\textit{Combining the estimates.} Choose $t_0 \le e^{-1}$ so small that $A\sqrt{t_0 \log(1/t_0)} \le r_0$. Since $t \mapsto t\log(1/t)$ is increasing on $(0, e^{-1}]$, every pair $x,y$ in the statement satisfies $r \le r_0$. Dividing the expansion \eqref{eqn:parametrix} by $\mathbb{K}^E_t(x,y) = (4\pi t)^{-m/2} e^{-r^2/(4t)}$ and using $e^{-d^2/(4t)} = e^{-r^2/(4t)} e^{-\delta/(4t)}$,
\begin{equation*}
    \frac{\mathbb{K}^\mathcal{M}_t(x,y)}{\mathbb{K}^E_t(x,y)} - 1 = \underbrace{\big(e^{-\delta/(4t)} - 1\big)(u_0 + S_N)}_{(a)} + \underbrace{(u_0 - 1)}_{(b)} + \underbrace{S_N}_{(c)} + \underbrace{R}_{(d)},
\end{equation*}
where $R$ is the remainder in \eqref{eqn:parametrix} divided by $\mathbb{K}^E_t(x,y)$, so that $|R| \le C_N (4\pi t)^{m/2}\, t^{N - m/2}\, e^{r^2/(4t)}$. We bound each term.
\begin{itemize}
    \item[(a)] Since $\delta \ge 0$, $|e^{-\delta/(4t)} - 1| \le \delta/(4t) \le r^4/(20\tau_\mathcal{M}^2 t)$, so $|(a)| \le U r^4 / (20\tau_\mathcal{M}^2\, t)$.
    \item[(b)] By \eqref{eqn:u0-quadratic} and Step 3, $|(b)| \le C_1 d^2 \le 2 C_1 r^2$.
    \item[(c)] By Step 2, $|(c)| \le N C_2\, t$.
    \item[(d)] Since $r^2 \le A^2 t \log(1/t)$, we have $e^{r^2/(4t)} \le t^{-A^2/4}$, hence $|(d)| \le C_N (4\pi)^{m/2}\, t^{N - A^2/4} \le C_N (4\pi)^{m/2}\, t$ by the choice of $N$ and $t \le 1$.
\end{itemize}
Summing gives \eqref{euclidean-kernel-approx} with $C := \max\{U/(20\tau_\mathcal{M}^2),\ 2C_1,\ NC_2 + C_N(4\pi)^{m/2}\}$. The special cases \eqref{eqn:heat-rel-sqrt-t} and \eqref{eqn:heat-rel-log} follow by substituting $r^2 \le A^2 t$, respectively $r^2 \le A^2 t\log(1/t)$, and using $\log(1/t) \ge 1$ for $t \le e^{-1}$.

For the far field, $r^2 > A^2 t \log(1/t)$ gives $e^{-r^2/(4t)} < t^{A^2/4}$, which is the first bound in \eqref{eqn:heat-far-field}. For the second, the Gaussian upper bound for the heat kernel of a compact manifold \cite{1981YauHeatKernelUpperEstimate} gives a constant $C'$, depending only on $\mathcal{M}$, with $\mathbb{K}^\mathcal{M}_t(x,y) \le C' t^{-m/2} e^{-d^2/(5t)}$ for all $x,y \in \mathcal{M}$ and $t \in (0,1]$, and $d \ge r$ yields $e^{-d^2/(5t)} \le t^{A^2/5}$.
\end{proof}

\begin{corollary}(Absolute Form of Lemma~\ref{lem:geodesic-heat-kernel}) \label{cor:heat-kernel-absolute}
    Under the assumptions of Lemma~\ref{lem:geodesic-heat-kernel}, for all $t \in (0, t_0]$ and $x \in \mathcal{M}$,
    \begin{equation*}
        \sup_{y \in \mathcal{M},\ \|x-y\| \le A\sqrt{t}} \left| \mathbb{K}^\mathcal{M}_t(x,y) - \mathbb{K}^E_t(x,y) \right| \le (4\pi)^{-\frac{m}{2}}\, C_A\, t^{1 - \frac{m}{2}}.
    \end{equation*}
    The order $t^{1-m/2}$ is sharp: on the diagonal, $\mathbb{K}^\mathcal{M}_t(x,x) = (4\pi t)^{-m/2}\big(1 + \tfrac{1}{6}S(x)\, t + O(t^2)\big)$, where $S$ is the scalar curvature, so that $\big|\mathbb{K}^\mathcal{M}_t(x,x) - \mathbb{K}^E_t(x,x)\big| = \tfrac{1}{6}(4\pi)^{-m/2}|S(x)|\, t^{1-m/2} + O(t^{2-m/2})$.
\end{corollary}
\begin{proof}
    The bound follows by multiplying \eqref{eqn:heat-rel-sqrt-t} by $\mathbb{K}^E_t(x,y) \le (4\pi t)^{-m/2}$. The diagonal expansion is \eqref{eqn:parametrix} at $y = x$, together with $u_0(x,x) = 1$ and $u_1(x,x) = S(x)/6$ \citep{BerlineGetzlerVergne1992}.
\end{proof}

\begin{remark}
    Corollary~\ref{cor:heat-kernel-absolute} shows that an absolute bound of the form $\|\mathbb{K}^\mathcal{M}_t(x,\cdot) - \mathbb{K}^E_t(x,\cdot)\|_{\mathcal{L}^\infty} = O(t)$ cannot hold in general: for $m \ge 2$ and $S(x) \ne 0$, the difference does not even tend to zero as $t \to 0$. Comparing with a Gaussian that carries the ambient prefactor $(4\pi t)^{-d/2}$ is worse still: since $d > m$ for a closed manifold, the two kernels then have different diagonal scaling, and their difference grows like $t^{-d/2}$. Downstream arguments should therefore use the relative estimates of Lemma~\ref{lem:geodesic-heat-kernel}, which are exactly what normalized (softmax) attention requires.
\end{remark}

\begin{lemma}
    Proof of Lemma \ref{lem:reduction-to-ball}
\end{lemma}
\begin{proof}
    Fix $x \in \mathcal{M}$. By the definitions of the local directions,
    \begin{equation*}
        g_\mathcal{M}(x) - g^{\mathrm{loc}}_\mathcal{M}(x) = \frac{1}{n}\sum_{i \notin \mathcal{N}_t(x)} e_i\, \mathbb{K}^\mathcal{M}_t(x, x^{(i)}), \qquad
        g_{\mathcal{X}_n}(x) - g^{\mathrm{loc}}_E(x) = \frac{1}{n}\sum_{i \notin \mathcal{N}_t(x)} e_i\, \mathbb{K}^E_t(x, x^{(i)}).
    \end{equation*}
    Every index $i \notin \mathcal{N}_t(x)$ satisfies $\|x - x^{(i)}\| > R_t = A\sqrt{t\log(1/t)}$, and $x, x^{(i)} \in \mathcal{M}$. The far-field bound \eqref{eqn:heat-far-field} of Lemma~\ref{lem:geodesic-heat-kernel} therefore gives
    \begin{equation*}
        0 \le \mathbb{K}^\mathcal{M}_t(x, x^{(i)}) \le C'\, t^{\frac{A^2}{5} - \frac{m}{2}}, \qquad 0 < \mathbb{K}^E_t(x, x^{(i)}) \le (4\pi)^{-\frac{m}{2}}\, t^{\frac{A^2}{4} - \frac{m}{2}},
    \end{equation*}
    where nonnegativity of $\mathbb{K}^\mathcal{M}_t$ is standard. There are $n - \rho_t(x)$ such indices and $|e_i| \le \bar{e}$ for each, so the triangle inequality yields \eqref{eqn:far-tokens-manifold} and \eqref{eqn:far-tokens-euclidean}. For the final claim, $A^2 \ge \frac{5}{2}(m+2)$ gives $\frac{A^2}{4} - \frac{m}{2} \ge \frac{A^2}{5} - \frac{m}{2} \ge 1$, and $t \le 1$.
\end{proof}

\begin{lemma}
    Proof of Lemma \ref{lem: euclidean_approximation}
\end{lemma}
\begin{proof}
    Fix $x \in \mathcal{M}$. Every $i \in \mathcal{N}_t(x)$ satisfies $\|x - x^{(i)}\| \le A\sqrt{t\log(1/t)}$, so \eqref{eqn:heat-rel-log} gives
    \begin{equation*}
        \big|\mathbb{K}^\mathcal{M}_t(x, x^{(i)}) - \mathbb{K}^E_t(x, x^{(i)})\big| \le C_A\, t\log^2(1/t)\, \mathbb{K}^E_t(x, x^{(i)}).
    \end{equation*}
    Hence, by the triangle inequality and $|e_i| \le \bar{e}$,
    \begin{equation*}
        \big| g^{\mathrm{loc}}_\mathcal{M}(x) - g^{\mathrm{loc}}_E(x) \big| \le \frac{1}{n}\sum_{i \in \mathcal{N}_t(x)} |e_i|\, \big|\mathbb{K}^\mathcal{M}_t(x, x^{(i)}) - \mathbb{K}^E_t(x, x^{(i)})\big| \le C_A\, t\log^2(1/t)\; \bar{e}\; \frac{1}{n}\sum_{i \in \mathcal{N}_t(x)} \mathbb{K}^E_t(x, x^{(i)}).
    \end{equation*}
    Since $\mathbb{K}^E_t > 0$, extending the last sum to all $i$ only increases it, which gives \eqref{eqn:near-tokens}.
\end{proof}

\begin{proposition}
    Proof of Proposition \ref{prop:global-approximation-via-euclidean}.
\end{proposition}
\begin{proof}
    \textit{Part (i).} Fix $x \in \mathcal{M}$ and split
    \begin{equation*}
        g_\mathcal{M}(x) - g_{\mathcal{X}_n}(x) = \big(g_\mathcal{M}(x) - g^{\mathrm{loc}}_\mathcal{M}(x)\big) + \big(g^{\mathrm{loc}}_\mathcal{M}(x) - g^{\mathrm{loc}}_E(x)\big) + \big(g^{\mathrm{loc}}_E(x) - g_{\mathcal{X}_n}(x)\big).
    \end{equation*}
    Since $A^2 \ge \frac{5}{2}(m+2)$, the final claim of Lemma~\ref{lem:reduction-to-ball} bounds the first and third terms by $\bar{e}\, C''\, t$ each, and Lemma~\ref{lem: euclidean_approximation} bounds the middle term by $C_A\, t\log^2(1/t)\, \bar{e}\, q_{t,n}(x)$. This is \eqref{eqn:global-deterministic}.

    \textit{Part (ii), step 1: the mean of the density.} Fix $x \in \mathcal{M}$ and let $I_t(x) := \int_\mathcal{M} \mathbb{K}^E_t(x,y)\, d\mathrm{vol}(y)$, so that $\mathbb{E}\,q_{t,n}(x) = I_t(x)/\mathrm{vol}(\mathcal{M}) =: \mu_t(x)$. Split $\mathcal{M}$ into the near set $\mathcal{N} := \{y \in \mathcal{M} : \|x-y\| \le A\sqrt{t\log(1/t)}\}$ and its complement $\mathcal{F}$. Since $\mathcal{M}$ is compact, the heat kernel is stochastically complete, $\int_\mathcal{M} \mathbb{K}^\mathcal{M}_t(x,y)\, d\mathrm{vol}(y) = 1$ \citep{Grigor'yan2009HeatKernel}. By \eqref{eqn:heat-rel-log} on $\mathcal{N}$,
    \begin{equation*}
        \Big| \int_\mathcal{N} \big(\mathbb{K}^E_t - \mathbb{K}^\mathcal{M}_t\big)(x,y)\, d\mathrm{vol}(y) \Big| \le C_A\, t\log^2(1/t) \int_\mathcal{N} \mathbb{K}^E_t(x,y)\, d\mathrm{vol}(y) \le C_A\, t\log^2(1/t)\, I_t(x),
    \end{equation*}
    and by \eqref{eqn:heat-far-field} together with $A^2 \ge \frac{5}{2}(m+2)$, both $\int_\mathcal{F} \mathbb{K}^E_t(x,y)\, d\mathrm{vol}(y)$ and $\int_\mathcal{F} \mathbb{K}^\mathcal{M}_t(x,y)\, d\mathrm{vol}(y)$ are at most $\mathrm{vol}(\mathcal{M})\, C''\, t$. Therefore
    \begin{equation*}
        |I_t(x) - 1| \le C_A\, t\log^2(1/t)\, I_t(x) + 2\,\mathrm{vol}(\mathcal{M})\, C''\, t.
    \end{equation*}
    Choose $t_1 \in (0, t_0]$ such that $C_A\, t\log^2(1/t) \le 1/8$ and $2\,\mathrm{vol}(\mathcal{M})\, C''\, t \le 1/8$ for all $t \in (0, t_1]$; this is possible because both quantities tend to zero as $t \to 0$. Then $|I_t - 1| \le I_t/8 + 1/8$, which gives $7/9 \le I_t(x) \le 9/7$, and hence
    \begin{equation} \label{eqn:density-mean}
        \frac{1}{2\,\mathrm{vol}(\mathcal{M})} \le \mu_t(x) \le \frac{3}{2\,\mathrm{vol}(\mathcal{M})}.
    \end{equation}

    \textit{Part (ii), step 2: concentration.} The variables $Z_i := \mathbb{K}^E_t(x, x^{(i)})$ are i.i.d., take values in $[0, b]$ with $b := (4\pi t)^{-m/2}$, and have mean $\mu_t(x)$ and variance at most $\mathbb{E}Z_i^2 \le b\,\mu_t(x)$. Bernstein's inequality (\cite{vershynin2018hdp}) with deviation $s = \mu_t(x)$ gives
    \begin{equation*}
        \mathbb{P}\big( q_{t,n}(x) \ge 2\mu_t(x) \big) \le \exp\!\Big( -\frac{n\, \mu_t(x)^2}{2b\,\mu_t(x) + \frac{2}{3} b\, \mu_t(x)} \Big) = \exp\!\Big( -\frac{3 n\, \mu_t(x)}{8 b} \Big) \le \exp\!\Big( -\frac{3 n (4\pi t)^{m/2}}{16\, \mathrm{vol}(\mathcal{M})} \Big),
    \end{equation*}
    where the last step uses the lower bound in \eqref{eqn:density-mean}. Under \eqref{eqn:effective-sample-size} the right-hand side is at most $\beta$. On the complementary event, the upper bound in \eqref{eqn:density-mean} gives $q_{t,n}(x) < 2\mu_t(x) \le 3/\mathrm{vol}(\mathcal{M})$, and substituting this into \eqref{eqn:global-deterministic} yields \eqref{eqn:global-probabilistic}.
\end{proof}

\begin{theorem}
    Proof of Theorem \ref{thm:Manifold-descent-via-softmax}
\end{theorem}
\begin{proof}
    Let $t_1$ be as in Proposition~\ref{prop:global-approximation-via-euclidean}(ii); recall from its proof that $C_A\, t\log^2(1/t) \le 1/8$ and the bounds \eqref{eqn:density-mean} hold for all $t \in (0, t_1]$ and all $x \in \mathcal{M}$. Choose $t_2 \in (0, t_1]$ such that, in addition, $32\, \mathrm{vol}(\mathcal{M})\, C''\, t \le 1$ and $\delta_t \le 1$ for all $t \in (0, t_2]$. Fix $t \in (0, t_2]$.

    \textit{Step 1 (uniform lower bound on the empirical density).} Fix $z \in \mathcal{M}$. The variables $Z_i := \mathbb{K}^E_t(z, x^{(i)})$ are i.i.d., take values in $[0, b]$ with $b := (4\pi t)^{-m/2}$, and have mean $\mu_t(z) \ge 1/(2\,\mathrm{vol}(\mathcal{M}))$ and variance at most $b\,\mu_t(z)$. The lower-tail Bernstein inequality with deviation $\mu_t(z)/2$ gives
    \begin{equation*}
        \mathbb{P}\Big( q_{t,n}(z) \le \tfrac{1}{2}\mu_t(z) \Big) \le \exp\!\Big( -\frac{n\, \mu_t(z)^2/4}{2b\,\mu_t(z) + \frac{1}{3} b\,\mu_t(z)} \Big) = \exp\!\Big( -\frac{3n\, \mu_t(z)}{28\, b} \Big) \le \exp\!\Big( -\frac{3n (4\pi t)^{m/2}}{56\, \mathrm{vol}(\mathcal{M})} \Big).
    \end{equation*}
    Since $\delta_t \le 1$, there are points $z_1, \dots, z_N \in \mathcal{M}$ with $N \le C_\mathcal{M}\, \delta_t^{-m}$ such that the ambient balls of radius $\delta_t$ around them cover $\mathcal{M}$. By a union bound and \eqref{eqn:uniform-sample-size}, the event
    \begin{equation*}
        \mathcal{E} := \big\{ q_{t,n}(z_k) \ge 1/(4\,\mathrm{vol}(\mathcal{M})) \text{ for all } k \le N \big\}
    \end{equation*}
    has probability at least $1 - \beta$. Extended to $z \in \mathbb{R}^d$, the map $z \mapsto \mathbb{K}^E_t(z, y)$ has gradient of norm $\frac{\|z-y\|}{2t}\, \mathbb{K}^E_t(z,y) \le (4\pi t)^{-m/2} \sup_{s \ge 0} \frac{s}{2t} e^{-s^2/(4t)} = (4\pi t)^{-m/2} (2et)^{-1/2} =: L_t$, so $q_{t,n}$ is $L_t$-Lipschitz. For any $x \in \mathcal{M}$, choose $k$ with $\|x - z_k\| \le \delta_t$; on $\mathcal{E}$, since $L_t \delta_t = 1/(8\,\mathrm{vol}(\mathcal{M}))$,
    \begin{equation} \label{eqn:uniform-density-lower}
        q_{t,n}(x) \ge \frac{1}{4\,\mathrm{vol}(\mathcal{M})} - L_t\, \delta_t = \frac{1}{8\,\mathrm{vol}(\mathcal{M})}.
    \end{equation}
    The event $\mathcal{E}$ depends only on the tokens $x^{(i)}$, not on the labels, the learning rates or the depth. We work on $\mathcal{E}$ for the rest of the proof.

    \textit{Step 2 (one normalized step).} Let $e \in \mathbb{R}^n$ be any residual vector with $\bar{e} := \max_i |e_i|$, and let $z \in \mathcal{M}$ satisfy $q_{t,n}(z) \ge 1/(8\,\mathrm{vol}(\mathcal{M}))$. Write $g_{\mathcal{X}_n,e}$ and $g_{\mathcal{M},e}$ for the directions $g_{\mathcal{X}_n}$ and $g_\mathcal{M}$ of Section~\ref{sec:approximation-results} with residuals $e$, and set
    \begin{equation*}
        \widehat{g}^E_e(z) := \sum_{i=1}^n e_i\, P^E_t(z, x^{(i)}) = \frac{g_{\mathcal{X}_n,e}(z)}{q_{t,n}(z)}, \qquad \widehat{g}^\mathcal{M}_e(z) := \sum_{i=1}^n e_i\, P^\mathcal{M}_t(z, x^{(i)}) = \frac{g_{\mathcal{M},e}(z)}{q^\mathcal{M}_{t,n}(z)}.
    \end{equation*}
    Proposition~\ref{prop:global-approximation-via-euclidean}(i), applied to $e$ and to the constant vector $(1, \dots, 1)$ (for which the two directions become $q^\mathcal{M}_{t,n}$ and $q_{t,n}$), gives
    \begin{equation*}
        |g_{\mathcal{M},e}(z) - g_{\mathcal{X}_n,e}(z)| \le \bar{e}\,\big(C_A\, t\log^2(1/t)\, q_{t,n}(z) + 2C''t\big), \qquad |q^\mathcal{M}_{t,n}(z) - q_{t,n}(z)| \le C_A\, t\log^2(1/t)\, q_{t,n}(z) + 2C''t.
    \end{equation*}
    In particular, $q^\mathcal{M}_{t,n}(z) \ge \frac{7}{8}q_{t,n}(z) - 2C''t \ge \frac{7}{64\,\mathrm{vol}(\mathcal{M})} - \frac{1}{16\,\mathrm{vol}(\mathcal{M})} > 0$, so $\widehat{g}^\mathcal{M}_e(z)$ is well defined, and $|\widehat{g}^\mathcal{M}_e(z)| \le \bar{e}$ because $P^\mathcal{M}_t(z, \cdot)$ is a probability vector. From the identity
    \begin{equation*}
        \widehat{g}^E_e - \widehat{g}^\mathcal{M}_e = \frac{g_{\mathcal{X}_n,e} - g_{\mathcal{M},e}}{q_{t,n}} + \widehat{g}^\mathcal{M}_e\, \frac{q^\mathcal{M}_{t,n} - q_{t,n}}{q_{t,n}},
    \end{equation*}
    evaluated at $z$, we obtain
    \begin{equation} \label{eqn:one-step-normalized}
        |\widehat{g}^E_e(z) - \widehat{g}^\mathcal{M}_e(z)| \le 2\bar{e}\Big( C_A\, t\log^2(1/t) + \frac{2C''t}{q_{t,n}(z)} \Big) \le \varepsilon_t\, \bar{e}.
    \end{equation}

    \textit{Step 3 (accumulation over layers).} On $\mathcal{E}$, \eqref{eqn:uniform-density-lower} shows that Step 2 applies at every $z \in \mathcal{M}$. Let $\eta_\ell := f^E_\ell - f^\mathcal{M}_\ell$, $D_\ell := \sup_{z \in \mathcal{M}} |\eta_\ell(z)|$, and $e^\ell_i := y^{(i)} - f^\mathcal{M}_\ell(x^{(i)})$, so that $y^{(i)} - f^E_\ell(x^{(i)}) = e^\ell_i - \eta_\ell(x^{(i)})$. Subtracting the two iterations,
    \begin{equation*}
        \eta_{\ell+1}(z) = \eta_\ell(z) - r_\ell \sum_{i=1}^n \eta_\ell(x^{(i)})\, P^E_t(z, x^{(i)}) + r_\ell \big( \widehat{g}^E_{e^\ell}(z) - \widehat{g}^\mathcal{M}_{e^\ell}(z) \big).
    \end{equation*}
    Since $\sum_i P^E_t(z, x^{(i)}) = 1$ and $x^{(i)} \in \mathcal{M}$, \eqref{eqn:one-step-normalized} gives $D_{\ell+1} \le (1 + r_\ell) D_\ell + r_\ell\, \varepsilon_t\, \bar{e}_L$ for $\ell < L$, with $D_0 = 0$. By induction, $D_\ell \le \varepsilon_t\, \bar{e}_L \big(\prod_{k<\ell}(1+r_k) - 1\big)$: if this holds for $\ell$, then
    \begin{equation*}
        D_{\ell+1} \le (1 + r_\ell)\, \varepsilon_t\, \bar{e}_L \Big(\prod_{k<\ell}(1+r_k) - 1\Big) + r_\ell\, \varepsilon_t\, \bar{e}_L = \varepsilon_t\, \bar{e}_L \Big(\prod_{k \le \ell}(1+r_k) - 1\Big).
    \end{equation*}
    Taking $\ell = L$ gives \eqref{eqn:manifold-descent-bound}. For a single layer, $\bar{e}_1 = \max_i |y^{(i)}|$.
\end{proof}

\begin{theorem}
    Proof of Theorem \ref{thm:icl_population}
\end{theorem}
\begin{proof}
    By the reproducing property $h(y) = \langle h, \mathbb{K}^\mathcal{M}_t(\cdot, y) \rangle_{\mathcal{H}^t}$, the operators \eqref{eqn:integral-operators} are
    \begin{equation*}
        T_\mu h = \int_\mathcal{M} \langle h, \mathbb{K}^\mathcal{M}_t(\cdot,y) \rangle_{\mathcal{H}^t}\, \mathbb{K}^\mathcal{M}_t(\cdot,y)\, d\mu(y), \qquad T_n h = \frac{1}{n}\sum_{i=1}^n \langle h, \mathbb{K}^\mathcal{M}_t(\cdot,x^{(i)}) \rangle_{\mathcal{H}^t}\, \mathbb{K}^\mathcal{M}_t(\cdot,x^{(i)}),
    \end{equation*}
    which are the integral operators studied by \citet{JMLR:v11:rosasco10a} for the kernel $\mathbb{K}^\mathcal{M}_t$ and the measure $\mu$. Since $\mathbb{K}^\mathcal{M}_t(y,y) \le \kappa_t$ for all $y$, their Theorem 7 gives, with probability at least $1 - 2e^{-\tau}$, $\|T_n - T_\mu\|_{HS} \le 2\sqrt{2}\, \kappa_t \sqrt{\tau}/\sqrt{n}$. Taking $\tau = \log(2/\beta)$ gives \eqref{eqn:operator-concentration}. On this event, for any $f^*, f \in \mathcal{H}^t(\mathcal{M})$,
    \begin{equation*}
        \|g^*_\mathcal{M} - g_\mathcal{M}\|_{\mathcal{H}^t} = \|(T_\mu - T_n)(f^* - f)\|_{\mathcal{H}^t} \le \|T_\mu - T_n\|_{op}\, \|f^* - f\|_{\mathcal{H}^t} \le \|T_\mu - T_n\|_{HS}\, \|f^* - f\|_{\mathcal{H}^t},
    \end{equation*}
    which is the first bound in \eqref{eqn:population-direction-bound}; it holds for every $f$ simultaneously because the operator bound does not involve $f$. For the second, the reproducing property and the Cauchy--Schwarz inequality give $|h(x)| \le \|h\|_{\mathcal{H}^t}\, \mathbb{K}^\mathcal{M}_t(x,x)^{1/2} \le \sqrt{\kappa_t}\, \|h\|_{\mathcal{H}^t}$ for every $h \in \mathcal{H}^t(\mathcal{M})$ and $x \in \mathcal{M}$.
\end{proof}

\begin{corollary}
    Proof of Corollary \ref{cor: population-error-convergence}
\end{corollary}
\begin{proof}
    For fixed $t$, $f^*$ and $f$, the right-hand sides of \eqref{eqn:population-direction-bound} are $C\sqrt{\log(2/\beta)/n}$ with $C$ independent of $n$. Given $\epsilon, \beta > 0$, they are below $\epsilon$ with probability at least $1 - \beta$ once $n$ is large enough.
\end{proof}

\begin{theorem}
    Proof of Theorem \ref{thm:population-softmax-descent}
\end{theorem}
\begin{proof}
    Write $x := \xquery$. Since $f^E_0 \equiv 0$ and $r_0 = 1$, \eqref{eqn:softmax-iteration} gives $f^E_1(x) = \widehat{g}^E_e(x)$ with residuals $e_i = y^{(i)} = f^*(x^{(i)})$, so $\bar{e} \le F$. With $g_\mathcal{M} = T_n f^*$ and $g^*_\mathcal{M} = T_\mu f^*$ as in Definition~\ref{def:population-loss} with $f \equiv 0$ (the integrals in \eqref{eqn:integral-operators} are defined for any continuous $f^*$), we have $\mathrm{vol}(\mathcal{M})\, g^*_\mathcal{M}(x) = (e^{-t\Delta_\mathcal{M}} f^*)(x)$, and we split
    \begin{equation*}
        f^E_1(x) - (e^{-t\Delta_\mathcal{M}} f^*)(x) = \underbrace{\big(\widehat{g}^E_e(x) - \widehat{g}^\mathcal{M}_e(x)\big)}_{(a)} + \underbrace{\big(\widehat{g}^\mathcal{M}_e(x) - \mathrm{vol}(\mathcal{M})\, g_\mathcal{M}(x)\big)}_{(b)} + \underbrace{\mathrm{vol}(\mathcal{M}) \big(g_\mathcal{M}(x) - g^*_\mathcal{M}(x)\big)}_{(c)}.
    \end{equation*}
    We bound each term on an event of probability at least $1 - \beta/3$; a union bound then gives the claim. Since $t \le t_2 \le t_1$, Lemma~\ref{lem:geodesic-heat-kernel} at $y = x$ gives $\kappa_t \le (1 + C_A t)(4\pi t)^{-m/2} \le 2(4\pi t)^{-m/2}$.

    \textit{Term (a).} As in Step 1 of the proof of Theorem~\ref{thm:Manifold-descent-via-softmax}, $q_{t,n}(x) \ge 1/(4\,\mathrm{vol}(\mathcal{M}))$ fails with probability at most $\exp(-3n(4\pi t)^{m/2}/(56\, \mathrm{vol}(\mathcal{M}))) \le \beta/3$. On the complementary event, \eqref{eqn:one-step-normalized} gives $|(a)| \le \varepsilon_t F$.

    \textit{Term (b).} On the event of term (a), $q^\mathcal{M}_{t,n}(x) > 0$ (Step 2 of the same proof), and since $|\widehat{g}^\mathcal{M}_e(x)| \le \bar{e}$,
    \begin{equation*}
        |(b)| = |\widehat{g}^\mathcal{M}_e(x)|\, \big|1 - \mathrm{vol}(\mathcal{M})\, q^\mathcal{M}_{t,n}(x)\big| \le F\, \mathrm{vol}(\mathcal{M})\, \big|q^\mathcal{M}_{t,n}(x) - 1/\mathrm{vol}(\mathcal{M})\big|.
    \end{equation*}
    The variables $Z_i := \mathbb{K}^\mathcal{M}_t(x, x^{(i)})$ are i.i.d.\ with mean $\int_\mathcal{M} \mathbb{K}^\mathcal{M}_t(x,y)\, d\mu(y) = 1/\mathrm{vol}(\mathcal{M})$ by stochastic completeness, satisfy $0 \le Z_i \le \kappa_t$, and have variance at most $\kappa_t/\mathrm{vol}(\mathcal{M})$. The two-sided Bernstein inequality gives $|q^\mathcal{M}_{t,n}(x) - 1/\mathrm{vol}(\mathcal{M})| \le \mathrm{Dev}_{t,n}$ with probability at least $1 - \beta/3$, using that $\mathbb{P}(|\bar{Z} - \mathbb{E}Z| \ge s) \le 2\exp(-ns^2/(2\sigma^2 + 2bs/3))$ is at most $\beta'$ for $s = \sqrt{2\sigma^2\log(2/\beta')/n} + 2b\log(2/\beta')/(3n)$, here with $\beta' = \beta/3$, $\sigma^2 = \kappa_t/\mathrm{vol}(\mathcal{M})$ and $b = \kappa_t$; the resulting $s$ is at most $\mathrm{Dev}_{t,n}$. Hence $|(b)| \le F\, \mathrm{vol}(\mathcal{M})\, \mathrm{Dev}_{t,n}$.

    \textit{Term (c).} The variables $W_i := f^*(x^{(i)})\, \mathbb{K}^\mathcal{M}_t(x, x^{(i)})$ are i.i.d.\ with mean $g^*_\mathcal{M}(x)$, satisfy $|W_i - \mathbb{E}W_i| \le 2F\kappa_t$, and have variance at most $F^2 \kappa_t/\mathrm{vol}(\mathcal{M})$. The same Bernstein bound with $\sigma^2 = F^2\kappa_t/\mathrm{vol}(\mathcal{M})$ and $b = 2F\kappa_t$ gives $|g_\mathcal{M}(x) - g^*_\mathcal{M}(x)| \le F\, \mathrm{Dev}_{t,n}$ with probability at least $1 - \beta/3$, so $|(c)| \le F\, \mathrm{vol}(\mathcal{M})\, \mathrm{Dev}_{t,n}$.

    Summing the three bounds gives \eqref{eqn:tf-population-bound}. For \eqref{eqn:tf-prediction-bound}, the heat semigroup is Markov, so $\|e^{-s\Delta_\mathcal{M}} h\|_\infty \le \|h\|_\infty$, and $\frac{d}{ds} e^{-s\Delta_\mathcal{M}} f^* = -e^{-s\Delta_\mathcal{M}} \Delta_\mathcal{M} f^*$. Integrating over $s \in [0,t]$ gives $\|e^{-t\Delta_\mathcal{M}} f^* - f^*\|_\infty \le t\, \|\Delta_\mathcal{M} f^*\|_\infty$, and the triangle inequality completes the proof.
\end{proof}

\newpage
\section{Auxiliary Lemmas}

The following lemma bounds the euclidean distance for points in a small geodesic ball :
\begin{lemma} \label{lem:geo-to-euc}
    For $r < \min\{\tau(\mathcal{M}), \inj(\mathcal{M})\}$, 
    if $d_\mathcal{M}(p,x) < r$, then $||p-x|| < r$
\end{lemma}

\begin{proof}
    This follows from lemma 4.3 in \cite{BELKIN20081289}. 
\end{proof}
The next lemma bounds the geodesic distance in a small euclidean ball around a point $p$, 
\begin{lemma} \label{lem:euc-to-geo}
    If $r < 2\min\{\tau(\mathcal{M}), \inj (\mathcal{M})\}$, then, 
    if $||p -x|| < r$, then $d_\mathcal{M}(p,x) \leq \frac{\pi}{2} r$. 
\end{lemma}

\begin{proof}
    Follows from lemma 3 in \cite{Boissonnat2019Reach}, after substituting the trivial bound, $\sin^{-1}(x) \leq \pi/2$. 
\end{proof}
The following sharpens Lemma~\ref{lem:euc-to-geo} at small scales; it is the form of metric distortion used in the proof of Lemma~\ref{lem:geodesic-heat-kernel}.
\begin{lemma} \label{lem:metric-distortion}
    Let $x, y \in \mathcal{M}$ with $r := \|x-y\| \le \tau_\mathcal{M}$. Then
    \begin{equation*}
        r \le d_\mathcal{M}(x,y) \le r + \frac{r^3}{12\tau_\mathcal{M}^2} \le \frac{13}{12}\, r, \qquad 0 \le d_\mathcal{M}(x,y)^2 - r^2 \le \frac{r^4}{5\tau_\mathcal{M}^2}.
    \end{equation*}
\end{lemma}

\begin{proof}
    The lower bound holds because every curve in $\mathcal{M}$ joining $x$ and $y$ has length at least $\|x - y\|$. For the upper bound, Lemma 3 of \cite{Boissonnat2019Reach} gives $d_\mathcal{M}(x,y) \le 2\tau_\mathcal{M}\arcsin\big(r/(2\tau_\mathcal{M})\big)$ whenever $r < 2\tau_\mathcal{M}$. We claim that $\arcsin z \le z + z^3/3$ for $z \in [0, 1/2]$. Indeed, $\phi(z) := z + z^3/3 - \arcsin z$ satisfies $\phi(0) = 0$ and $\phi'(z) = 1 + z^2 - (1-z^2)^{-1/2}$, which is nonnegative if and only if $(1+z^2)^2(1-z^2) \ge 1$, that is, $z^2(1 - z^2 - z^4) \ge 0$; this holds for $z^2 \le 1/4$. With $z = r/(2\tau_\mathcal{M}) \le 1/2$,
    \begin{equation*}
        d_\mathcal{M}(x,y) \le 2\tau_\mathcal{M}\left(\frac{r}{2\tau_\mathcal{M}} + \frac{r^3}{24\tau_\mathcal{M}^3}\right) = r + \frac{r^3}{12\tau_\mathcal{M}^2},
    \end{equation*}
    and $r \le \tau_\mathcal{M}$ gives $r^3/(12\tau_\mathcal{M}^2) \le r/12$. Squaring,
    \begin{equation*}
        d_\mathcal{M}(x,y)^2 - r^2 \le \frac{r^4}{6\tau_\mathcal{M}^2} + \frac{r^6}{144\tau_\mathcal{M}^4} \le \frac{r^4}{6\tau_\mathcal{M}^2}\left(1 + \frac{1}{24}\right) \le \frac{r^4}{5\tau_\mathcal{M}^2}.
    \end{equation*}
\end{proof}
\begin{lemma} \label{lem:euclidean-stability}
    For $3r \leq  \min\{\tau(\mathcal{M}), \inj(\mathcal{M})
    \}$, for all $x \in B_r(p)$ and $x' \notin B_{2r}(p)$,
    \begin{equation}
    ||x - x'|| \geq Cr,
    \end{equation}
    with $C = \frac{4}{\pi} - 1 > 0$. 
\end{lemma}

\begin{proof}
    Since $x \in B_r(p)$, $d_\mathcal{M}(x, p) \leq r$ and by \ref{lem:geo-to-euc}, we must have $||x-p|| < r$. 

    Since $x' \notin B_{2r}(p)$, $d_\mathcal{M}(x',p) \geq 2r = \frac{\pi}{2} (\frac{4r}{\pi})$, by contrapositive of \ref{lem:euc-to-geo}, we must have $||x' -p|| \geq \frac{4}{\pi}r$. 

    By reverse triangle inequality, 
    \begin{equation*}
        ||x - x'|| \geq ||x'-p|| - ||x - p|| \geq Cr
    \end{equation*}
    
\end{proof}

\newpage
\section{Further Experimental Details and Results}
\label{appendix:Experiments}

\subsection{Baselines} \label{subsec:baselines}
All baselines are scored on the same held-out prompts as the transformers: $4096$ prompts drawn with a fixed random seed, with the context points, query and labels sampled as in Appendix~\ref{subsec:template-convergence-details}. Errors are reported as a percentage of the prior variance $\mathbb{K}^\mathcal{M}_{\tGP}(x, x)$. Write $x^{(1)}, \dots, x^{(K)}$ for the context points with labels $y^{(1)}, \dots, y^{(K)}$, and $\xquery$ for the query.

\paragraph{One step of intrinsic heat-kernel gradient descent.} The reference line in Figures~\ref{fig:loss}, \ref{fig:offset-loss} and~\ref{fig:offset-exp} is one step of normalized gradient descent from $f_0 = 0$ with the intrinsic heat kernel,
\begin{equation}
    f_1(\xquery) = \eta\, \frac{\sum_{i=1}^K \mathbb{K}^\mathcal{M}_t(\xquery, x^{(i)})\, y^{(i)}}{\sum_{i=1}^K \mathbb{K}^\mathcal{M}_t(\xquery, x^{(i)})},
\end{equation}
which is the predictor of a single softmax layer with the weights of Theorem~\ref{thm:euclidean-heat-transformer} when the chordal kernel is replaced by the intrinsic one. It is the case $L = 1$ of the $L$-step baseline below: the kernel time $t$ and the step size $\eta$ are chosen by the same grid search on separate prompts and then scored on the held-out prompts, so the two figures use the same one-step predictor.

\paragraph{$L$ steps of intrinsic heat-kernel gradient descent.} The dashed lines in Figures~\ref{fig:error-vs-context} and~\ref{fig:offset-depth} iterate the same step $L$ times. Starting from $f_0 = 0$, both the context points and the query are updated by
\begin{equation}
    f_{\ell+1}(x) = f_\ell(x) + \eta\, \frac{\sum_{i=1}^K \mathbb{K}^\mathcal{M}_t(x, x^{(i)})\, \big(y^{(i)} - f_\ell(x^{(i)})\big)}{\sum_{i=1}^K \mathbb{K}^\mathcal{M}_t(x, x^{(i)})}, \qquad x \in \{x^{(1)}, \dots, x^{(K)}, \xquery\},
\end{equation}
so that, as in the model, every context point attends to all $K$ context points, itself included. One kernel time $t$ and one step size $\eta$ are shared by all $L$ steps. They are chosen for each $L$ by grid search: $t$ over $31$ log-spaced values in $[10^{-2.5}, 10^{0.5}]$ and $\eta \in \{0.05, 0.10, \dots, 1.95\}$, minimizing the error at the training context length $K = 64$ on $4096$ prompts drawn with a different seed from the held-out prompts. The pair is then held fixed for all context lengths $K$, so that, like the transformers, the baseline is adapted to $K = 64$ only.

\paragraph{Infinite-step limit.} The grey line in Figures~\ref{fig:error-vs-context} and~\ref{fig:offset-depth} is the limit of unnormalized gradient descent with the intrinsic heat kernel at the prior time $\tGP$, that is, the Gaussian-process posterior mean,
\begin{equation}
    f_\infty(\xquery) = k_*^\top \big(\mathbb{K}_{cc} + \lambda I\big)^{-1} \mathbf{y}, \qquad (k_*)_i = \mathbb{K}^\mathcal{M}_{\tGP}(\xquery, x^{(i)}), \quad (\mathbb{K}_{cc})_{ij} = \mathbb{K}^\mathcal{M}_{\tGP}(x^{(i)}, x^{(j)}),
\end{equation}
with $\mathbf{y} = (y^{(1)}, \dots, y^{(K)})$. It is the Bayes-optimal predictor under the prior. The kernel time is fixed at $\tGP$ and not tuned, and $\lambda = 10^{-5}$ is a small jitter for numerical stability, the same jitter used to sample the labels.

\subsection{Convergence to the Predicted Weights} \label{subsec:template-convergence-details}
This subsection describes the experiments of Figures~\ref{fig:loss} and~\ref{fig:distance}.

\paragraph{Tasks.} Each prompt has $K = 64$ context points $x^{(1)}, \dots, x^{(K)}$ and a query $\xquery$, drawn i.i.d.\ from the uniform (normalized Riemannian volume) measure on $\mathcal{M}$. The labels at the context points and at the query are a joint sample of the Gaussian process $\mathcal{N}(0, \mathbb{K}(X))$ with $\mathbb{K}_{ij}(X) = \mathbb{K}^\mathcal{M}_{\tGP}(x^{(i)}, x^{(j)})$, without label noise; we add a jitter of $10^{-5}$ to the diagonal of $\mathbb{K}(X)$ for the Cholesky factorization. The prior time is $\tGP = 2$ on the flat torus $\mathbb{T}^2$, $\tGP = 0.5$ on the unit sphere $\mathbb{S}^2$ and $\tGP = 1$ on $\mathrm{SO}(3)$. The embeddings are $\varphi(\theta_1, \theta_2) = (\cos\theta_1, \sin\theta_1, \cos\theta_2, \sin\theta_2) \in \mathbb{R}^4$ for the torus, the inclusion $\mathbb{S}^2 \subset \mathbb{R}^3$ for the sphere, and the rotation matrix $R \in \mathbb{R}^9$ (flattened) for $\mathrm{SO}(3)$. The heat kernels are evaluated by their eigenfunction expansions: the product of two Fourier series on $\mathbb{T}^2$, the Legendre series on $\mathbb{S}^2$, and the character series on $\mathrm{SO}(3)$ for the metric induced by $\mathbb{R}^9$.

\paragraph{Model.} Each token is $z = (1, \varphi(x), \|\varphi(x)\|^2, y) \in \mathbb{R}^{e+3}$, where $e$ is the embedding dimension ($4$, $3$ and $9$); the query token carries $y = 0$. The model is one attention layer, $\Attn_h(Z; \rmW_V, \rmW_Q, \rmW_K)$, with no feed-forward layer and no biases, and the prediction is the last coordinate of the output query token. We write the score of a key token $z$ for a query token $z_q$ as $z_q^\top B^\top C z$ and report $W_Q^\top W_K := B^\top C$. The last row and column of $B$ and $C$ are fixed to zero, so the labels do not enter the scores. The last row and column of $\rmW_V$ are zero except for their shared entry, so the label coordinate of the output is a multiple of the attention-weighted labels. $B$, $C$ and $\rmW_V$ are initialized with Kaiming-normal (fan-in) weights.

\paragraph{Training.} We minimize the squared error at the query with Adam, learning rate $10^{-3}$ and batch size $64$, for $10{,}000$ steps. Every step draws fresh prompts, so no prompt is seen twice. Each of the $20$ runs per manifold and activation uses a different random seed, which sets both the initialization and the sequence of prompts. Weights are saved every $100$ steps, including at step $0$.

\paragraph{Distance to the predicted weights.} In the token coordinates used here, the weights of Theorem~\ref{thm:euclidean-heat-transformer} amount to $W_Q^\top W_K = M_t$, the matrix whose only nonzero entries are $1/(2t)$ on the diagonal of the $\varphi$--$\varphi$ block and $-1/(4t)$ in the entry (row $1$, column $\|\varphi\|^2$). Then
\begin{equation}
    z_q^\top M_t z = \frac{\langle \varphi(\xquery), \varphi(x) \rangle}{2t} - \frac{\|\varphi(x)\|^2}{4t} = -\frac{\|\varphi(\xquery) - \varphi(x)\|^2}{4t} + \frac{\|\varphi(\xquery)\|^2}{4t},
\end{equation}
for the query token $z_q$ and a context token $z$, so the softmax weights are those of the chordal Gaussian at time $t$. Since $M_t = s M_{1/4}$ with $s = 1/(4t)$, we fit the time by least squares in closed form. For a trained matrix $W = B^\top C$, let $W_\square$ and $M_\square$ be the restrictions of $W$ and $M_{1/4}$ to the rows of the coordinates $(1, \varphi)$ and the columns of $(\varphi, \|\varphi\|^2)$. Then
\begin{equation}
    s^* = \frac{\langle M_\square, W_\square \rangle_F}{\|M_\square\|_F^2}, \qquad t^* = \frac{1}{4 s^*}, \qquad d_{\mathrm{ours}}(W) = \frac{\|s^* M_\square - W_\square\|_F}{\|W_\square\|_F}.
\end{equation}
We restrict to this block to leave out entries that cannot change the attention weights. The column of the constant coordinate adds to every score a term that depends only on the query, which the softmax removes. The label row and column are zero, either by the mask or because the query carries $y = 0$. The row of $\|\varphi\|^2$ duplicates the row of the constant coordinate, because $\|\varphi\|$ is constant on all three manifolds, and we leave it out. For the same reason, the column of $\|\varphi\|^2$, which the block keeps, also cannot change the attention. The attention-equivalent distance below removes all such directions. If $s^* \le 0$ (the layer attends away from nearby keys), the best fit with $s \ge 0$ is $s = 0$, and we set $d_{\mathrm{ours}} = 1$.

As a null, we randomly permute the entries of $W_\square$ and compute $d_{\mathrm{ours}}$ of the permuted matrix, with the fit clipped at $s \ge 0$ as above. This keeps the magnitudes of the trained entries and destroys their placement. We report the mean over $200$ permutations at each checkpoint. A small distance under the null would mean that any matrix with these entry magnitudes is close to $M_{t^*}$; a large one, that the template structure itself was learned.
Both the distance and the null lie in $[0, 1]$, are $0$ for an exact match, and do not depend on the overall scale of $W$.

\paragraph{Attention-equivalent matrices.} Different matrices $W_Q^\top W_K$ can give exactly the same attention, and $d_{\mathrm{ours}}$ counts their differences as errors. We therefore also measure the distance up to such matrices. Write $v(x) = (1, \varphi(x), \|\varphi(x)\|^2)$ for the covariate coordinates of a token, and $W$ for the restriction of $W_Q^\top W_K$ to them (the label row and column are zero). The score of a query $\xquery$ on a key $x$ is then $v(\xquery)^\top W v(x)$. On all three manifolds $\|\varphi(x)\|^2 = r^2$ is constant ($r^2 = 2$, $1$ and $3$). Every covariate vector therefore satisfies $\langle n, v(x) \rangle = 0$, with $n = (-r^2, 0, 1)$. Let $e_1$ be the coordinate vector of the constant coordinate. For any vectors $a$, $a'$ and $b$, the matrix
\begin{equation}
    W + a\, e_1^\top + a'\, n^\top + n\, b^\top
\end{equation}
gives the same attention as $W$. The term $a\, e_1^\top$ adds to all scores of a query the constant $\langle a, v(\xquery) \rangle$, which the softmax removes. The terms $a'\, n^\top$ and $n\, b^\top$ add $\langle a', v(\xquery) \rangle \langle n, v(x) \rangle = 0$ and $\langle n, v(\xquery) \rangle \langle b, v(x) \rangle = 0$. We call two matrices attention-equivalent if they differ by a matrix of this form. Let $P_R$ be the orthogonal projector onto $n^\perp$, and $P_C$ the orthogonal projector onto $\mathrm{span}\{e_1, n\}^\perp$. A matrix $X$ is of the above form exactly when $P_R X P_C = 0$, and $X \mapsto P_R X P_C$ is an orthogonal projection for the Frobenius inner product. Hence $\|P_R X P_C\|_F$ is the distance from $X$ to the nearest matrix attention-equivalent to $0$. With $M = M_{1/4}$ restricted to the covariates, we fit
\begin{equation}
    \tilde{s} = \frac{\langle P_R M P_C,\, P_R W P_C \rangle_F}{\|P_R M P_C\|_F^2}, \qquad \tilde{t} = \frac{1}{4\tilde{s}}, \qquad \tilde{d}(W) = \frac{\|P_R(\tilde{s} M - W) P_C\|_F}{\|P_R W P_C\|_F},
\end{equation}
and set $\tilde{d} = 1$ if $\tilde{s} \le 0$. The numerator of $\tilde{d}$ is the distance from $\tilde{s} M$ to the nearest matrix attention-equivalent to $W$. The denominator is the size of the part of $W$ that changes the attention. Like $d_{\mathrm{ours}}$, $\tilde{d}$ lies in $[0, 1]$ and does not depend on the overall scale of $W$. The two distances are normalized differently, however, so they are not directly comparable. As a null for $\tilde{d}$, we randomly permute the entries of $W$ before projecting and fitting, with $\tilde{s} \ge 0$ (mean over $200$ permutations). To display the fit, we also form the predicted matrix moved to the attention-equivalent matrix nearest to $W$,
\begin{equation}
    \widetilde{M} = P_R M_{\tilde{t}} P_C + (W - P_R W P_C),
\end{equation}
which gives the same attention as $M_{\tilde{t}}$ and differs from $W$ only in the part of $W$ that changes the attention.

\paragraph{Results.} At initialization the distance is close to $1$ on every manifold. After $10{,}000$ steps, the mean over the $20$ runs (with the 10--90\% range of the runs) is as follows.

\begin{center}
\begin{tabular}{lcc}
    \toprule
    & $d_{\mathrm{ours}}$ & permutation null \\
    \midrule
    Torus $\mathbb{T}^2$, $\tGP=2$ & $0.32$ ($0.29$--$0.36$) & $0.979$ ($0.977$--$0.981$) \\
    Sphere $\mathbb{S}^2$, $\tGP=0.5$ & $0.31$ ($0.29$--$0.33$) & $0.966$ ($0.964$--$0.967$) \\
    $\mathrm{SO}(3)$, $\tGP=1$ & $0.28$ ($0.26$--$0.32$) & $0.992$ ($0.992$--$0.993$) \\
    \bottomrule
\end{tabular}
\end{center}

We also compare each trained matrix with $20{,}000$ permutations of its own entries. For every run, at most a fraction $1.3 \times 10^{-3}$ of the permutations comes as close to $M_{t^*}$ as the trained matrix: at most $10^{-4}$ on the torus, $1.3 \times 10^{-3}$ on the sphere, and none on $\mathrm{SO}(3)$. On the torus and the sphere the fitted block has only $25$ and $16$ entries, so a permutation occasionally places the largest entries on the diagonal of the $\varphi$--$\varphi$ block by chance. Figures~\ref{fig:wqwk-grid-torus}--\ref{fig:wqwk-grid-so3} show the trained matrices next to $M_{t^*}$.

\begin{figure}[!htbp]
  \centering
  \includegraphics[scale=0.96]{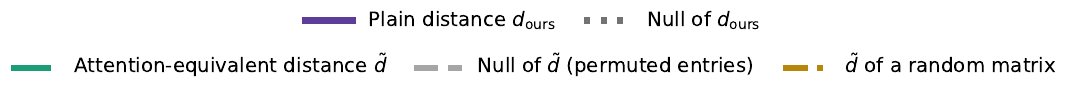}\\[0.4em]
  \begin{subfigure}[t]{0.32\textwidth}
    \centering
    \includegraphics[width=\linewidth]{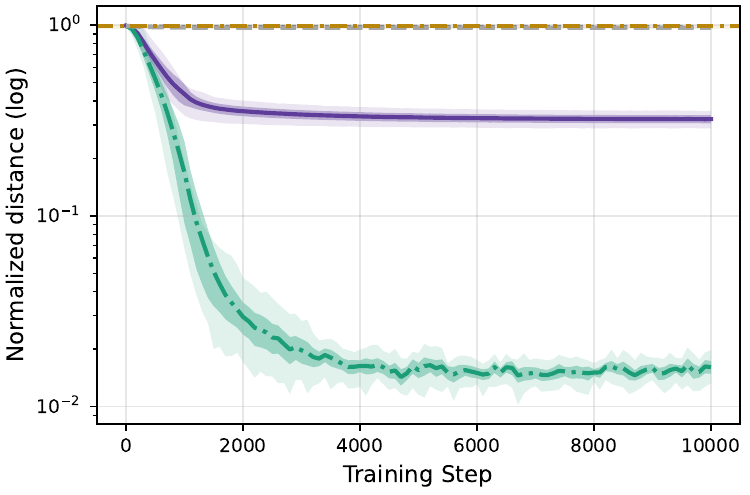}
    \caption{Torus $\mathbb{T}^2$, $\tGP=2$.}
  \end{subfigure}
  \begin{subfigure}[t]{0.32\textwidth}
    \centering
    \includegraphics[width=\linewidth]{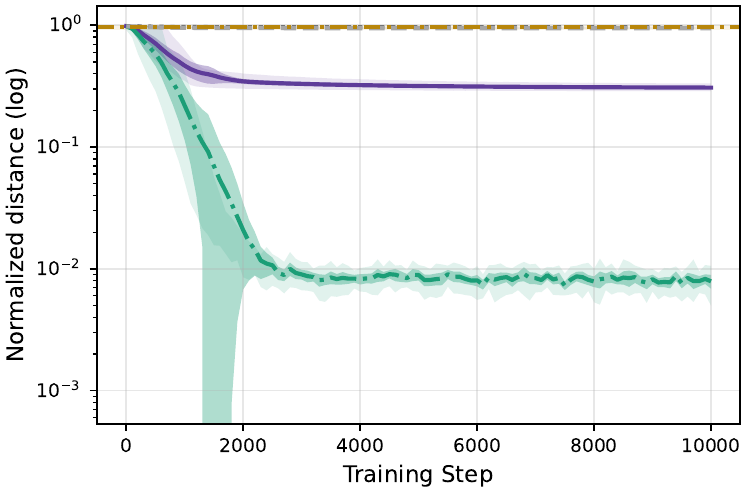}
    \caption{Sphere $\mathbb{S}^2$, $\tGP=0.5$.}
  \end{subfigure}
  \begin{subfigure}[t]{0.32\textwidth}
    \centering
    \includegraphics[width=\linewidth]{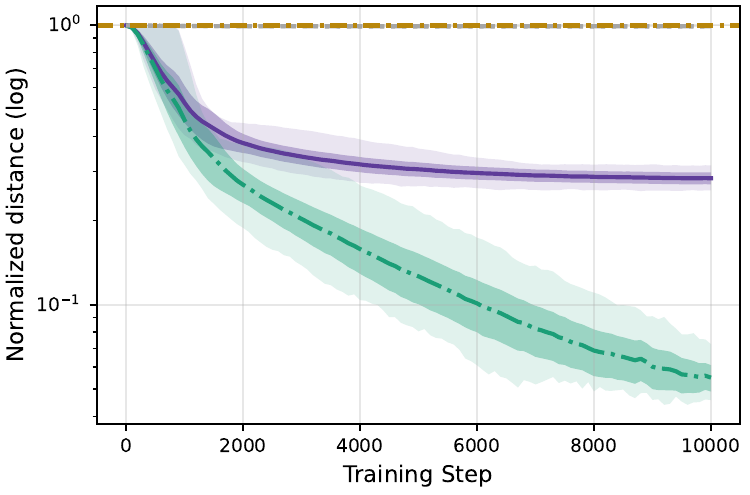}
    \caption{$\mathrm{SO}(3)$, $\tGP=1$.}
  \end{subfigure}
  \caption{Distance of the trained $W_Q^\top W_K$ to our predicted weights over training, for the same $20$ runs per manifold as Figure~\ref{fig:distance}. Solid: the plain distance $d_{\mathrm{ours}}$. Dash-dotted: the distance $\tilde{d}$ up to attention-equivalent matrices (Appendix~\ref{subsec:template-convergence-details}). Dotted and dashed: the permutation nulls of $d_{\mathrm{ours}}$ and $\tilde{d}$. Dash-dot-dotted, with its 10--90\% band: $\tilde{d}$ of a random matrix with i.i.d.\ standard Gaussian entries, that is, the distance from the predicted weights to the nearest matrix attention-equivalent to a random matrix (independent of training). Bands: mean, 95\% confidence interval of the mean (dark) and 10--90\% range of the runs (light).}
  \label{fig:distance-equiv}
\end{figure}

Up to attention-equivalent matrices, the trained weights are much closer to the predicted weights (Figure~\ref{fig:distance-equiv}). After $10{,}000$ steps (mean over the $20$ runs, with the 10--90\% range of the runs; for the random matrix, mean and 10--90\% range over $2000$ draws):

\begin{center}
\begin{tabular}{lcccc}
    \toprule
    & $\tilde{d}$ & null of $\tilde{d}$ & random matrix & $\tilde{t}$ (plain fit $t^*$) \\
    \midrule
    Torus $\mathbb{T}^2$, $\tGP=2$ & $0.016$ ($0.013$--$0.020$) & $0.969$ ($0.966$--$0.972$) & $0.988$ ($0.958$--$1$) & $0.082$ ($0.087$) \\
    Sphere $\mathbb{S}^2$, $\tGP=0.5$ & $0.008$ ($0.005$--$0.011$) & $0.947$ ($0.943$--$0.950$) & $0.976$ ($0.916$--$1$) & $0.033$ ($0.036$) \\
    $\mathrm{SO}(3)$, $\tGP=1$ & $0.055$ ($0.046$--$0.072$) & $0.992$ ($0.991$--$0.992$) & $0.997$ ($0.991$--$1$) & $0.167$ ($0.171$) \\
    \bottomrule
\end{tabular}
\end{center}

Most of the plain distance $d_{\mathrm{ours}} \approx 0.3$ is therefore made up of directions that cannot change the attention. In particular, training leaves the entry $(1, \|\varphi\|^2)$ near zero rather than at $-1/(4t)$, because the column of $\|\varphi\|^2$ cannot change the attention when $\|\varphi\|$ is constant. On the part of the trained matrix that does change the attention, the distance to the predicted weights is $1$--$6\%$. The fitted times change by $2$--$8\%$.

\section{Manifolds and Embeddings} \label{sec:manifolds}
This appendix gives, for each manifold in our experiments, the embedding $\varphi : \mathcal{M} \to \mathbb{R}^e$ that enters the tokens $z = (1, \varphi(x), \|\varphi(x)\|^2, y)$, the Riemannian metric induced by $\varphi$, and the heat kernel and volume of that metric. The heat kernel $\mathbb{K}^\mathcal{M}_t$ is the kernel of $e^{t\Delta_\mathcal{M}}$ with respect to the Riemannian volume, so $\int_\mathcal{M} \mathbb{K}^\mathcal{M}_t(x, y)\, d\mathrm{vol}(y) = 1$. It is used both for the Gaussian-process prior at time $\tGP$ and for the intrinsic baselines. Context points and queries are drawn from the normalized Riemannian volume. On all three manifolds $\|\varphi(x)\|^2 = r^2$ is constant, and the chordal distance $\|\varphi(x) - \varphi(y)\|$ agrees with the geodesic distance $d(x, y)$ to first order. In Appendix~\ref{sec:offset}, we will break the constant norm assumption by translating these three manifolds by a constant vector.

\subsection{Torus} \label{subsec:manifold-torus}
We use the flat torus $\mathbb{T}^2 = \mathbb{S}^1 \times \mathbb{S}^1$ with angles $(\theta_1, \theta_2) \in [0, 2\pi)^2$ and the embedding
\begin{equation}
    \varphi(\theta_1, \theta_2) = (\cos\theta_1, \sin\theta_1, \cos\theta_2, \sin\theta_2) \in \mathbb{R}^4, \qquad \|\varphi\|^2 = 2 .
\end{equation}
The induced metric is the product of two unit circles, which is flat. The geodesic distance is $d = (\delta_1^2 + \delta_2^2)^{1/2}$, where $\delta_i \in [0, \pi]$ is the angular difference on the $i$-th circle, and the chordal distance is $\|\varphi(x) - \varphi(y)\|^2 = 4\sin^2(\delta_1/2) + 4\sin^2(\delta_2/2)$. The volume is $(2\pi)^2$. The heat kernel is the product of the heat kernels of the two circles,
\begin{equation}
    \mathbb{K}^{\mathbb{T}}_t(x, y) = k_t(\delta_1)\, k_t(\delta_2), \qquad k_t(\delta) = \frac{1}{2\pi}\Big(1 + 2\sum_{n \ge 1} e^{-n^2 t} \cos(n\delta)\Big),
\end{equation}
which we truncate at $n = 20$. In terms of the Jacobi theta function
\begin{equation}
    \vartheta_3(z, q) = \sum_{n \in \mathbb{Z}} q^{n^2} e^{2inz} = 1 + 2 \sum_{n \ge 1} q^{n^2} \cos(2nz), \qquad |q| < 1,
\end{equation}
the circle kernel is $k_t(\delta) = \frac{1}{2\pi}\, \vartheta_3\big(\tfrac{\delta}{2}, e^{-t}\big)$, so $\mathbb{K}^{\mathbb{T}}_t(x, y) = \frac{1}{4\pi^2}\, \vartheta_3\big(\tfrac{\delta_1}{2}, e^{-t}\big)\, \vartheta_3\big(\tfrac{\delta_2}{2}, e^{-t}\big)$. By the Jacobi imaginary transformation of $\vartheta_3$ (equivalently, Poisson summation), the same kernel is a sum of Gaussians over the lifts of $\delta$ to $\mathbb{R}$,
\begin{equation}
    k_t(\delta) = \frac{1}{\sqrt{4\pi t}} \sum_{m \in \mathbb{Z}} e^{-(\delta + 2\pi m)^2 / 4t},
\end{equation}
which shows that for small $t$ the kernel is close to the Euclidean Gaussian $e^{-\delta^2/4t}/\sqrt{4\pi t}$ in the geodesic distance. The Fourier series converges fast for large $t$ and the Gaussian sum for small $t$. Points are sampled with independent uniform angles. In the figures the flat torus is drawn on a ring torus in $\mathbb{R}^3$. This is for visualization only: the task, the attention and the kernel are those of the flat torus.

\subsection{Sphere} \label{subsec:manifold-sphere}
The unit sphere $\mathbb{S}^2 \subset \mathbb{R}^3$ is embedded by the inclusion, $\varphi(x) = x$, so $\|\varphi\|^2 = 1$. The induced metric is the round metric. The geodesic distance is $d(x, y) = \arccos\langle x, y \rangle$, the chordal distance is $\|x - y\|^2 = 2(1 - \cos d)$, and the volume is $4\pi$. The eigenvalues of $-\Delta$ are $l(l+1)$ with multiplicity $2l + 1$, and the heat kernel is
\begin{equation}
    \mathbb{K}^{\mathbb{S}^2}_t(x, y) = \frac{1}{4\pi} \sum_{l \ge 0} (2l + 1)\, e^{-l(l+1)t}\, P_l(\langle x, y \rangle),
\end{equation}
with $P_l$ the Legendre polynomials, which we evaluate by their three-term recurrence and truncate at $l = 50$. Points are sampled as normalized standard Gaussian vectors in $\mathbb{R}^3$.

\subsection{Rotation Group \texorpdfstring{$\mathrm{SO}(3)$}{SO(3)}} \label{subsec:manifold-so3}
We embed $\mathrm{SO}(3) = \{R \in \mathbb{R}^{3 \times 3} : R^\top R = I,\ \det R = 1\}$ by its nine matrix entries, $\varphi(R) = \mathrm{vec}(R) \in \mathbb{R}^9$ (row-major), with the Frobenius inner product, so that
\begin{equation}
    \langle \varphi(R_1), \varphi(R_2) \rangle = \mathrm{tr}(R_1^\top R_2) = 1 + 2\cos\theta, \qquad \|\varphi(R)\|^2 = 3,
\end{equation}
where $\theta \in [0, \pi]$ is the rotation angle of the relative rotation $R_1^\top R_2$, that is,
\[
  \cos\theta = \frac{\mathrm{tr}(R_1^\top R_2) - 1}{2}.
\]
The chordal distance is $\|\varphi(R_1) - \varphi(R_2)\|^2 = 4(1 - \cos\theta) = 8\sin^2(\theta/2)$. The metric induced by $\varphi$ is twice the bi-invariant metric in which the geodesic distance is the rotation angle. Its geodesic distance is therefore $d(R_1, R_2) = \sqrt{2}\,\theta$, which agrees with the chordal distance $2\sqrt{2}\sin(\theta/2)$ to first order, and its volume is $16\sqrt{2}\pi^2$. In the rotation-angle metric, the eigenvalues of $-\Delta$ are $l(l+1)$ with multiplicity $(2l+1)^2$, and the heat kernel with respect to the Haar probability measure is
\[
  \boxed{\;
    K_t(R_1, R_2)
    \;=\;
    \sum_{l=0}^{\infty}\,(2l+1)\;
    e^{-l(l+1)\,t}\;
    \frac{\sin\!\bigl((l+\tfrac{1}{2})\,\theta\bigr)}
         {\sin(\theta/2)} .
  \;}
\]
Scaling the metric by $2$ halves the eigenvalues, so the heat kernel of the induced metric, with respect to its Riemannian volume, is
\begin{equation}
    \mathbb{K}^{\mathrm{SO}(3)}_t(R_1, R_2) = \frac{1}{16\sqrt{2}\pi^2}\, K_{t/2}(R_1, R_2) .
\end{equation}
We evaluate it with the recurrence of the Chebyshev polynomials of the second kind, since $\sin((2l+1)u)/\sin u = U_{2l}(\cos u)$ with $u = \theta/2$. This avoids the division $0/0$ at $\theta = 0$. We truncate the series at $l = 60$. Rotations are sampled from the Haar measure as normalized standard Gaussian quaternions, which are uniform on $\mathbb{S}^3$, mapped to rotation matrices. In the attention maps, $\mathrm{SO}(3)$ is drawn as three planar slices of the ball of rotation vectors $\theta u$, $\|u\| = 1$, whose centre is the identity and whose boundary is the rotation angle $\pi$.

\section{Offset Manifolds} \label{sec:offset}
The weights of Theorem~\ref{thm:euclidean-heat-transformer} depend on the data only through the ambient distances $\|\varphi(\xquery) - \varphi(x)\|$. They should therefore give the same attention when the embedding is translated. To test this, we repeat the experiments of the main text on offset versions of the three manifolds. The embedding is translated by the all-ones vector, $\varphi_c(x) = c + \varphi(x)$ with $c = (1, \dots, 1) \in \mathbb{R}^e$, where $\varphi$ is the embedding of Appendix~\ref{sec:manifolds}. The points, the intrinsic heat kernel, the Gaussian-process prior and the training setup are unchanged; only the tokens $(1, \varphi_c(x), \|\varphi_c(x)\|^2, y)$ change. The offset is large compared with the embedded manifold: $\|c\| = 2$, $\sqrt{3}$ and $3$, against $\|\varphi(x)\| = \sqrt{2}$, $1$ and $\sqrt{3}$.

\paragraph{Gauge invariance.} On the offset manifolds, $\|\varphi_c(x)\|^2 = 2\langle c, \varphi_c(x) \rangle - \|c\|^2 + r^2$ is an affine function of $\varphi_c(x)$, where $r^2 = \|\varphi(x)\|^2$. Every covariate vector thus satisfies $\langle n, v(x) \rangle = 0$, with $n = (\|c\|^2 - r^2, -2c, 1)$. The construction of Appendix~\ref{subsec:template-convergence-details} applies with this $n$ in place of $(-r^2, 0, 1)$: matrices that differ by $a\, e_1^\top + a'\, n^\top + n\, b^\top$ give the same attention. Here this freedom is no longer confined to the columns of the constant coordinates, so the plain distance $d_{\mathrm{ours}}$ is uninformative, and we report the distance $\tilde{d}$ up to attention-equivalent matrices and the time $\tilde{t}$ fitted in the same way. All runs use $K = 64$ and, unless stated otherwise, $10{,}000$ steps, as in the main text.

\begin{figure}[!htbp]
  \centering
  \includegraphics[scale=0.96]{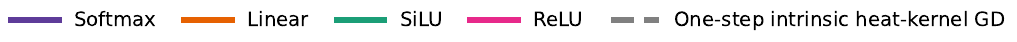}\\[0.4em]
  \begin{subfigure}[t]{0.32\textwidth}
    \centering
    \includegraphics[width=\linewidth]{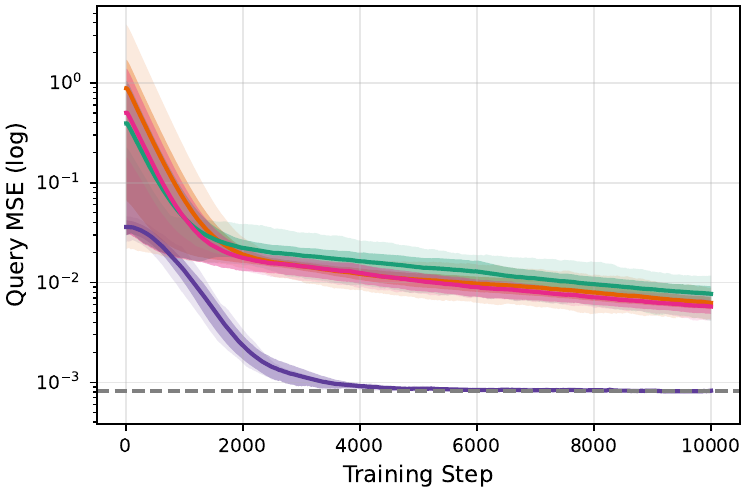}
    \caption{Offset torus, $\tGP=2$. Dead runs: 1 SiLU, 6 ReLU.}
  \end{subfigure}
  \begin{subfigure}[t]{0.32\textwidth}
    \centering
    \includegraphics[width=\linewidth]{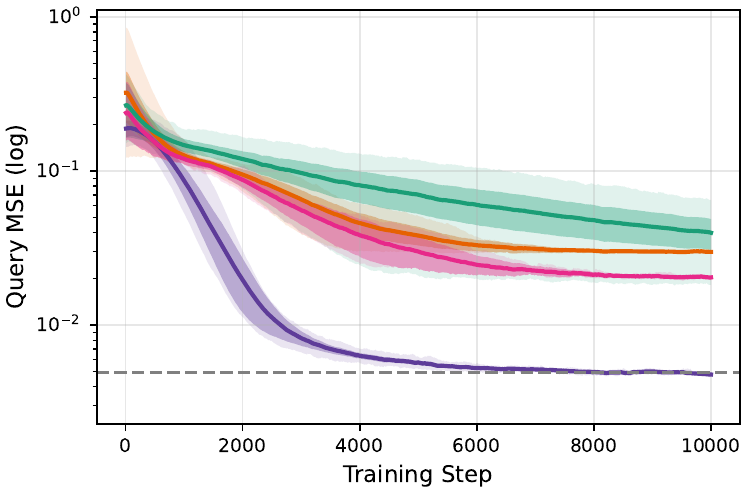}
    \caption{Offset sphere, $\tGP=0.5$. Dead runs: 9 ReLU.}
  \end{subfigure}
  \begin{subfigure}[t]{0.32\textwidth}
    \centering
    \includegraphics[width=\linewidth]{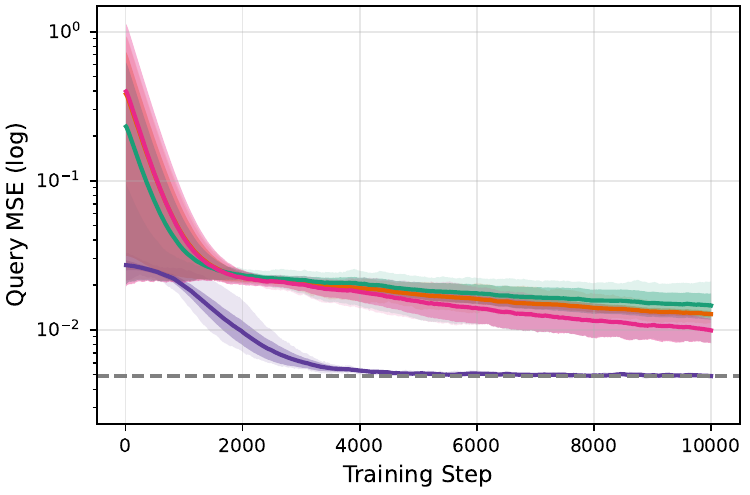}
    \caption{Offset $\mathrm{SO}(3)$, $\tGP=1$. Dead runs: 5 SiLU, 12 ReLU.}
  \end{subfigure}
  \caption{Training loss of single-layer transformers with softmax, linear, SiLU and ReLU attention on the offset manifolds ($K=64$, $20$ runs per attention type), as in Figure~\ref{fig:loss}: mean, 95\% confidence interval of the mean (dark band) and 10--90\% range of the runs (light band), with runs that did not train left out. Dashed: one step of normalized intrinsic heat-kernel gradient descent from $f_0 = 0$.}
  \label{fig:offset-loss}
\end{figure}

\paragraph{Training loss.} Figure~\ref{fig:offset-loss} shows the training loss of the four attention types over $20$ runs each. Softmax attention is unaffected by the offset: its final loss is $2.0\%$ (torus), $2.5\%$ (sphere) and $19.3\%$ ($\mathrm{SO}(3)$) of the prior variance, the same as without the offset ($2.0\%$, $2.5\%$, $18.9\%$), and it again reaches the error of one step of intrinsic heat-kernel gradient descent. The pointwise activations, whose scores are not normalized over the keys, do worse with the offset on the torus and $\mathrm{SO}(3)$: linear $15.3\%$ and $50.1\%$ (without offset $10.2\%$ and $36.2\%$), SiLU $18.8\%$ and $57.3\%$ ($12.4\%$, $47.2\%$), ReLU $14.1\%$ and $39.0\%$ ($9.4\%$, $29.1\%$). On the sphere, linear and ReLU attention are about as good as without the offset ($15.9\%$ vs $15.8\%$ and $10.8\%$ vs $10.6\%$), and SiLU is worse ($21.1\%$ vs $15.6\%$). More ReLU runs do not train: $6$, $9$ and $12$ of $20$, against $4$, $6$ and $10$ without the offset.

\begin{figure}[!htbp]
  \centering
  \includegraphics[scale=0.96]{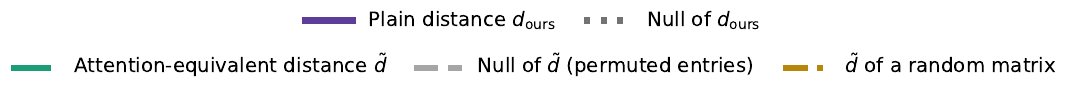}\\[0.4em]
  \begin{subfigure}[t]{0.32\textwidth}
    \centering
    \includegraphics[width=\linewidth]{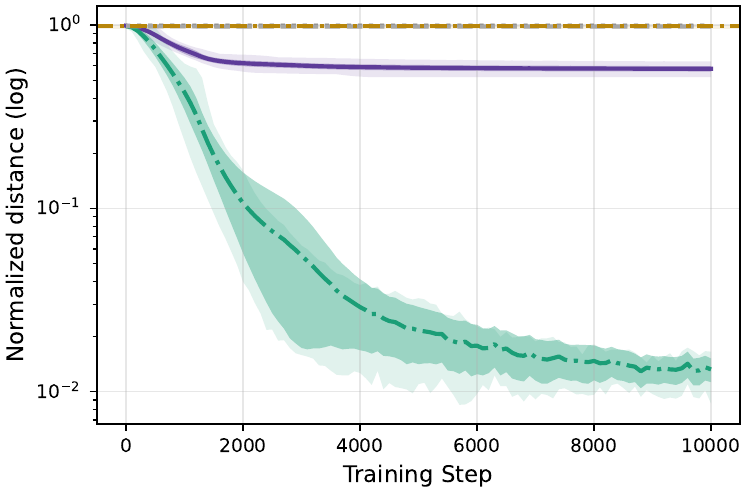}
    \caption{Offset torus, $\tGP=2$.}
  \end{subfigure}
  \begin{subfigure}[t]{0.32\textwidth}
    \centering
    \includegraphics[width=\linewidth]{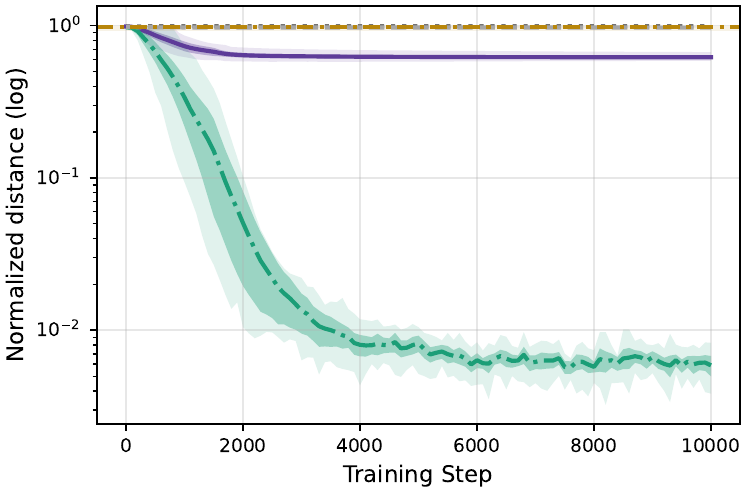}
    \caption{Offset sphere, $\tGP=0.5$.}
  \end{subfigure}
  \begin{subfigure}[t]{0.32\textwidth}
    \centering
    \includegraphics[width=\linewidth]{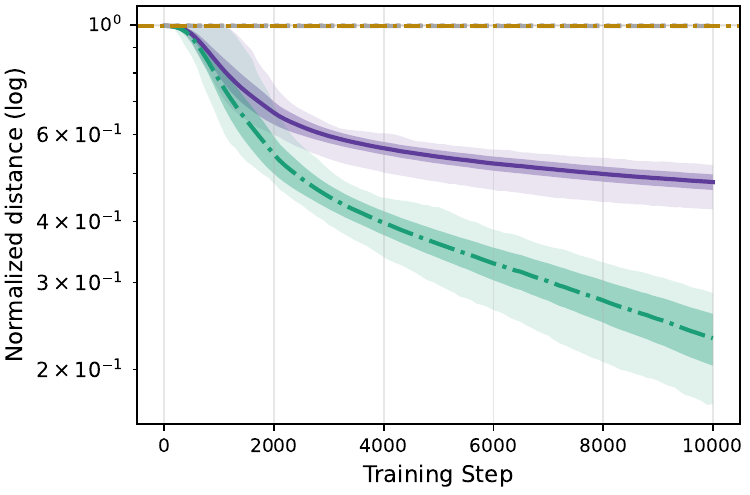}
    \caption{Offset $\mathrm{SO}(3)$, $\tGP=1$.}
  \end{subfigure}
  \caption{Distance of the trained $W_Q^\top W_K$ to our predicted weights over training on the offset manifolds ($20$ runs per manifold), as in Figure~\ref{fig:distance-equiv}. Solid: the plain distance $d_{\mathrm{ours}}$. Dash-dotted: the distance $\tilde{d}$ up to attention-equivalent matrices. Dotted and dashed: the permutation nulls of $d_{\mathrm{ours}}$ and $\tilde{d}$. Dash-dot-dotted, with its 10--90\% band: $\tilde{d}$ of a random matrix with i.i.d.\ standard Gaussian entries, that is, the distance from the predicted weights to the nearest matrix attention-equivalent to a random matrix (independent of training).}
  \label{fig:offset-distance}
\end{figure}

\begin{figure}[p]
  \centering
  \includegraphics[width=\linewidth,height=0.88\textheight,keepaspectratio]{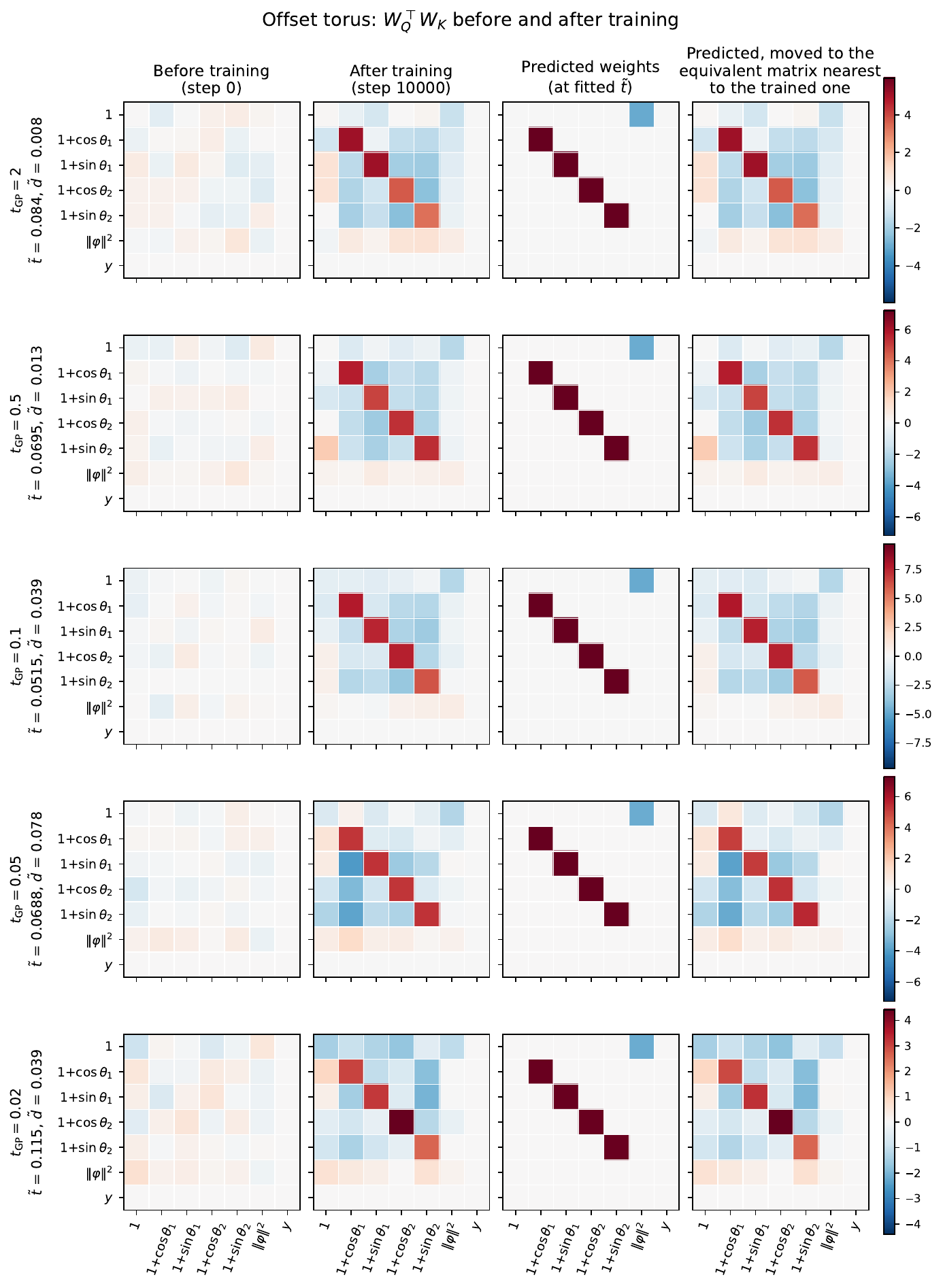}
  \caption{$W_Q^\top W_K$ of single-layer softmax transformers on the offset torus, as in Figure~\ref{fig:wqwk-grid-torus}: before training, after $10\mathrm{k}$ steps, the predicted weights $M_{\tilde{t}}$, and $\widetilde{M}$, the prediction moved to the attention-equivalent matrix nearest to the trained one, for $\tGP \in \{2, 0.5, 0.1, 0.05, 0.02\}$ ($K=64$). Rows and columns are indexed by $(1, \varphi_c(x), \|\varphi_c(x)\|^2, y)$; the row label gives $\tilde{t}$ and $\tilde{d}$.}
  \label{fig:offset-wqwk-torus}
\end{figure}

\begin{figure}[p]
  \centering
  \includegraphics[width=\linewidth,height=0.88\textheight,keepaspectratio]{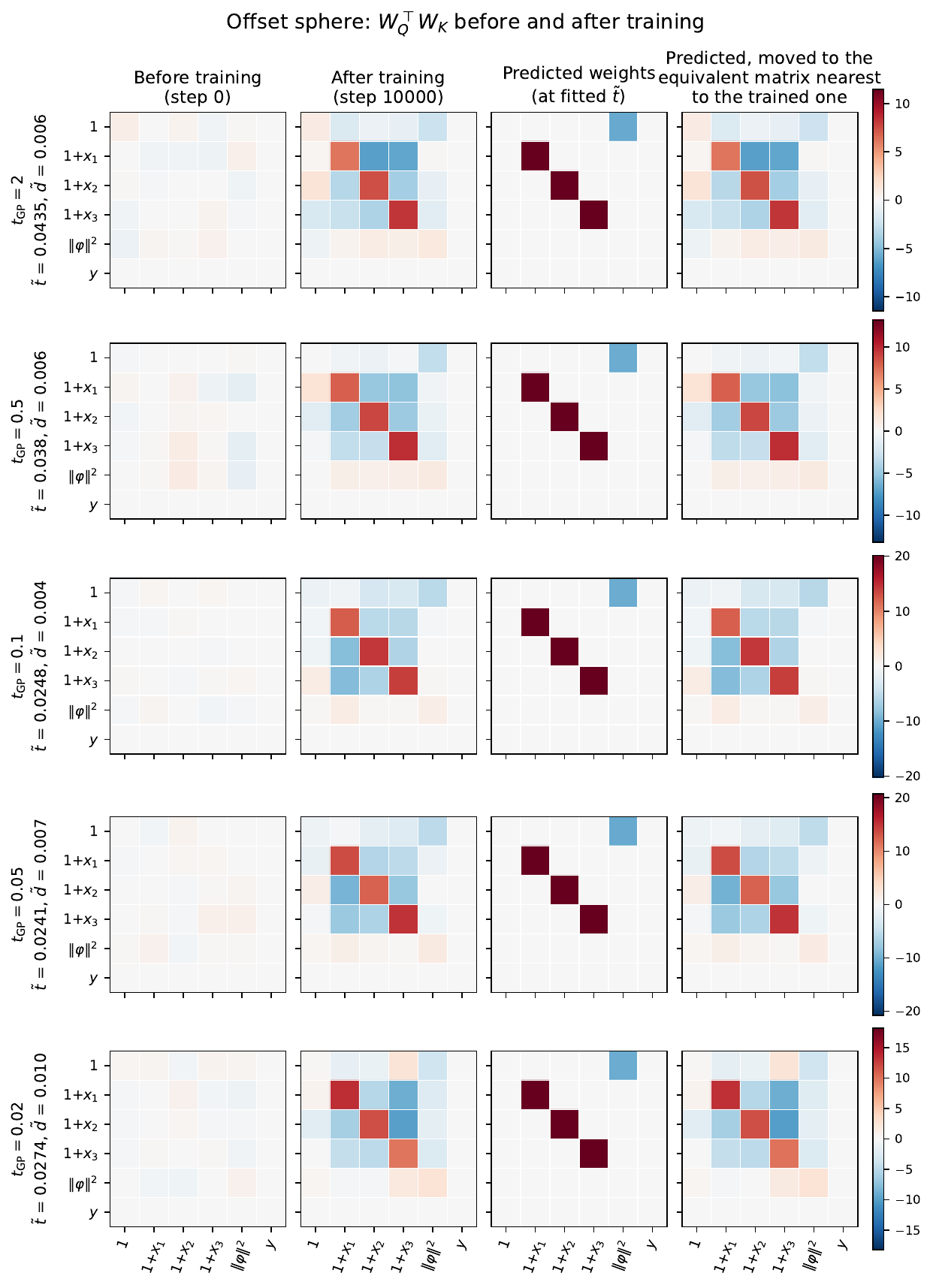}
  \caption{$W_Q^\top W_K$ of single-layer softmax transformers on the offset sphere, as in Figure~\ref{fig:offset-wqwk-torus}, for $\tGP \in \{2, 0.5, 0.1, 0.05, 0.02\}$.}
  \label{fig:offset-wqwk-sphere}
\end{figure}

\begin{figure}[p]
  \centering
  \includegraphics[width=\linewidth,height=0.88\textheight,keepaspectratio]{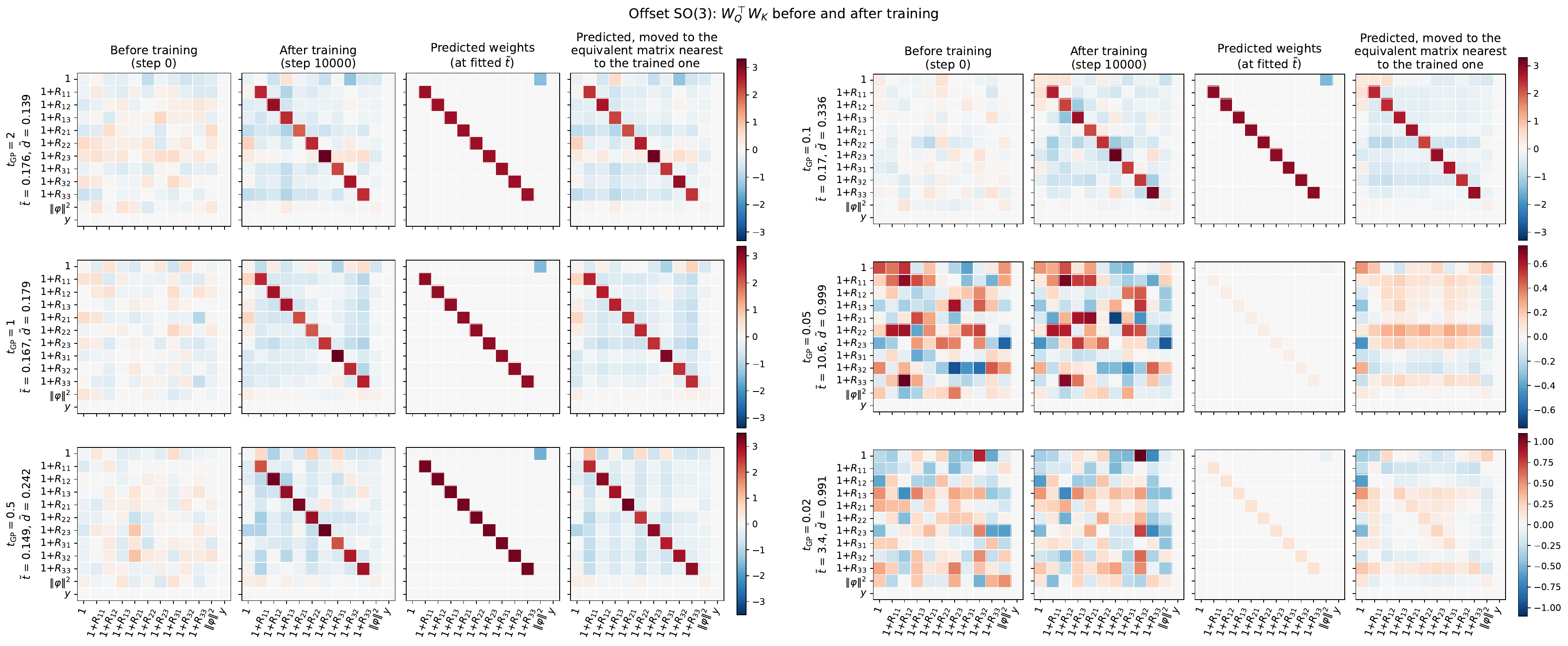}
  \caption{$W_Q^\top W_K$ of single-layer softmax transformers on the offset $\mathrm{SO}(3)$, as in Figure~\ref{fig:offset-wqwk-torus}, for $\tGP \in \{2, 1, 0.5\}$ (left block) and $\tGP \in \{0.1, 0.05, 0.02\}$ (right block).}
  \label{fig:offset-wqwk-so3}
\end{figure}

\paragraph{Convergence to the predicted weights.} Figure~\ref{fig:offset-distance} shows the distances of the trained $W_Q^\top W_K$ to the predicted weights over training. The plain distance stops at $0.58$ (torus), $0.62$ (sphere) and $0.48$ ($\mathrm{SO}(3)$). Up to attention-equivalent matrices, the trained weights match the predicted weights on the torus and the sphere: after $10{,}000$ steps $\tilde{d} = 0.013$ ($0.009$--$0.017$) and $0.006$ ($0.004$--$0.008$), against $0.98$ and $0.97$ under the permutation null and $0.99$ and $0.98$ for a random matrix. On $\mathrm{SO}(3)$, $\tilde{d} = 0.23$ ($0.17$--$0.29$; permutation null and random matrix $0.997$) is still decreasing at $10{,}000$ steps. Training is slower there: the single-layer model trained for $50{,}000$ steps reaches $\tilde{d} = 0.041$ at $\tilde{t} = 0.165$, against $0.049$ at $\tilde{t} = 0.167$ without the offset. Figures~\ref{fig:offset-wqwk-torus}--\ref{fig:offset-wqwk-so3} show the trained matrices for every GP time. On the offset torus $\tilde{d} = 0.008$--$0.078$ and on the offset sphere $0.004$--$0.010$ at every $\tGP$. On the offset $\mathrm{SO}(3)$, $\tilde{d} = 0.14$--$0.34$ for $\tGP \ge 0.1$ after $10{,}000$ steps, and at $\tGP \le 0.05$ the trained matrix stays close to its initialization.

\begin{figure}[!htbp]
  \centering
  \includegraphics[width=0.85\linewidth]{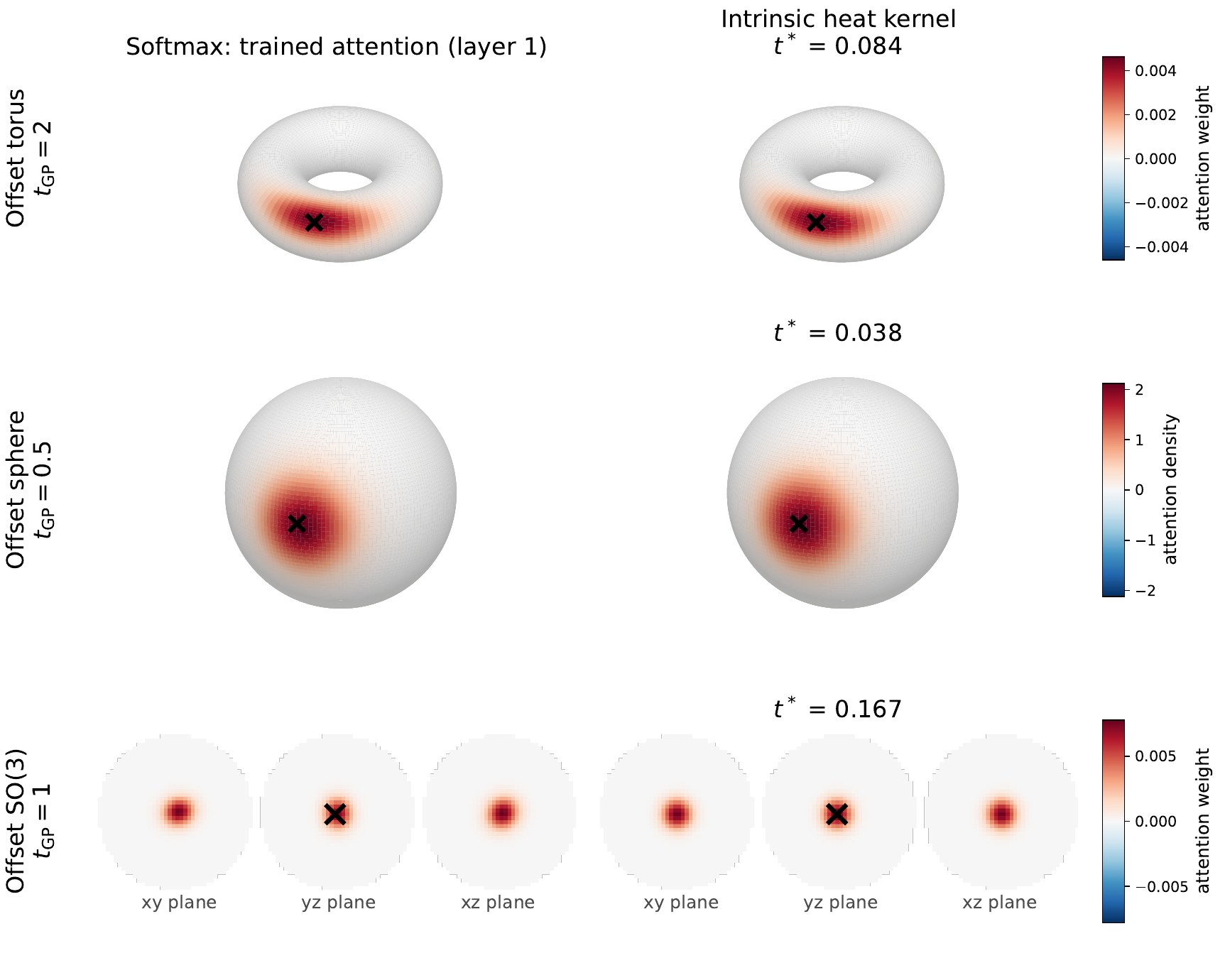}
  \caption{Trained attention of single-layer softmax transformers on the offset manifolds versus the intrinsic heat kernel at the time $\tilde{t}$ fitted to the trained $W_Q^\top W_K$ up to attention-equivalent matrices, as in Figure~\ref{fig:attention-maps} (top: offset torus, $\tGP=2$; middle: offset sphere, $\tGP=0.5$; bottom: offset $\mathrm{SO}(3)$, $\tGP=1$; $K=64$).}
  \label{fig:offset-attention}
\end{figure}

\begin{figure}[p]
  \centering
  \includegraphics[width=0.85\linewidth]{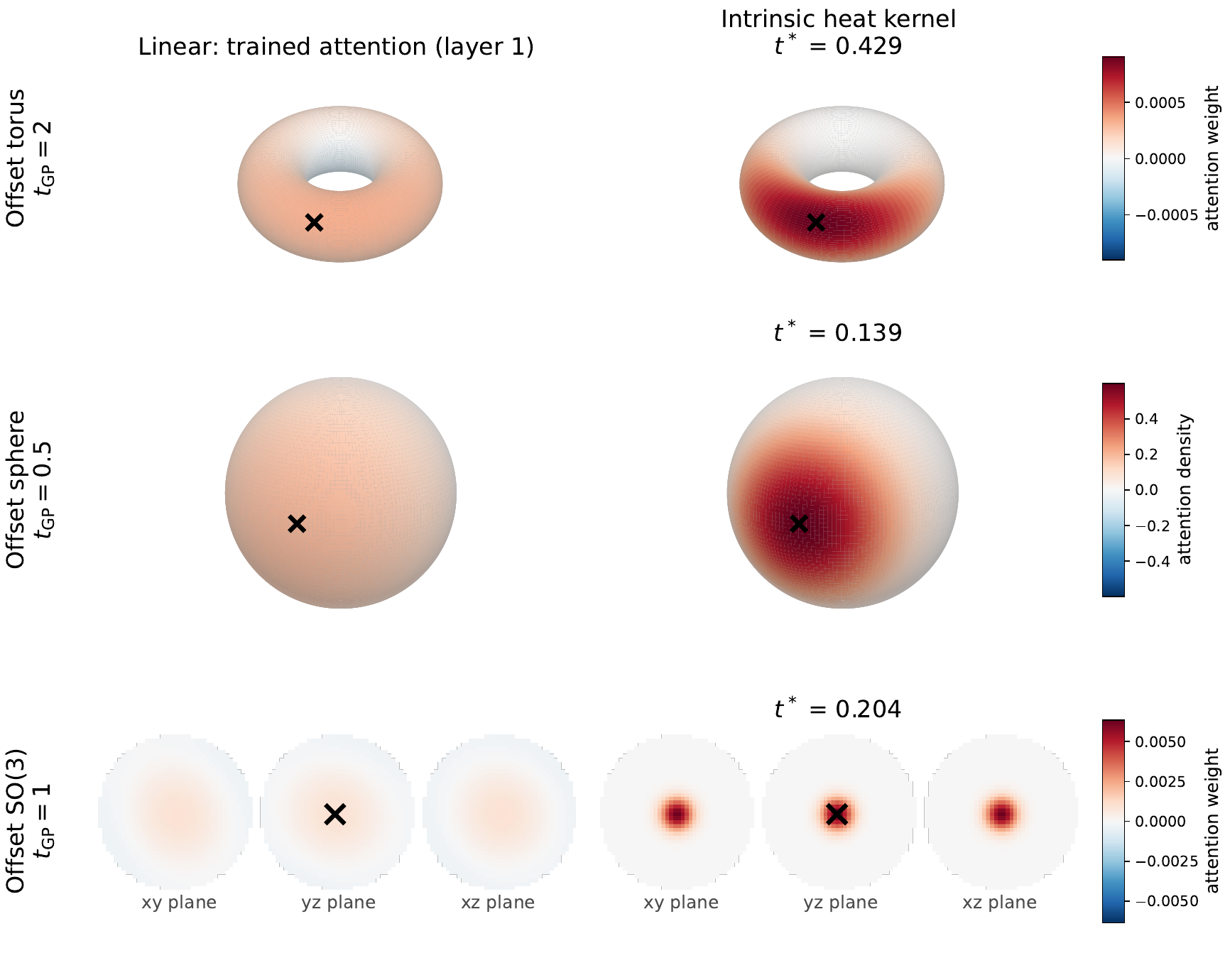}
  \caption{Trained attention versus the intrinsic heat kernel on the offset manifolds for linear attention, in the setting of Figure~\ref{fig:offset-attention}.}
  \label{fig:offset-attention-linear}
\end{figure}

\begin{figure}[p]
  \centering
  \includegraphics[width=0.85\linewidth]{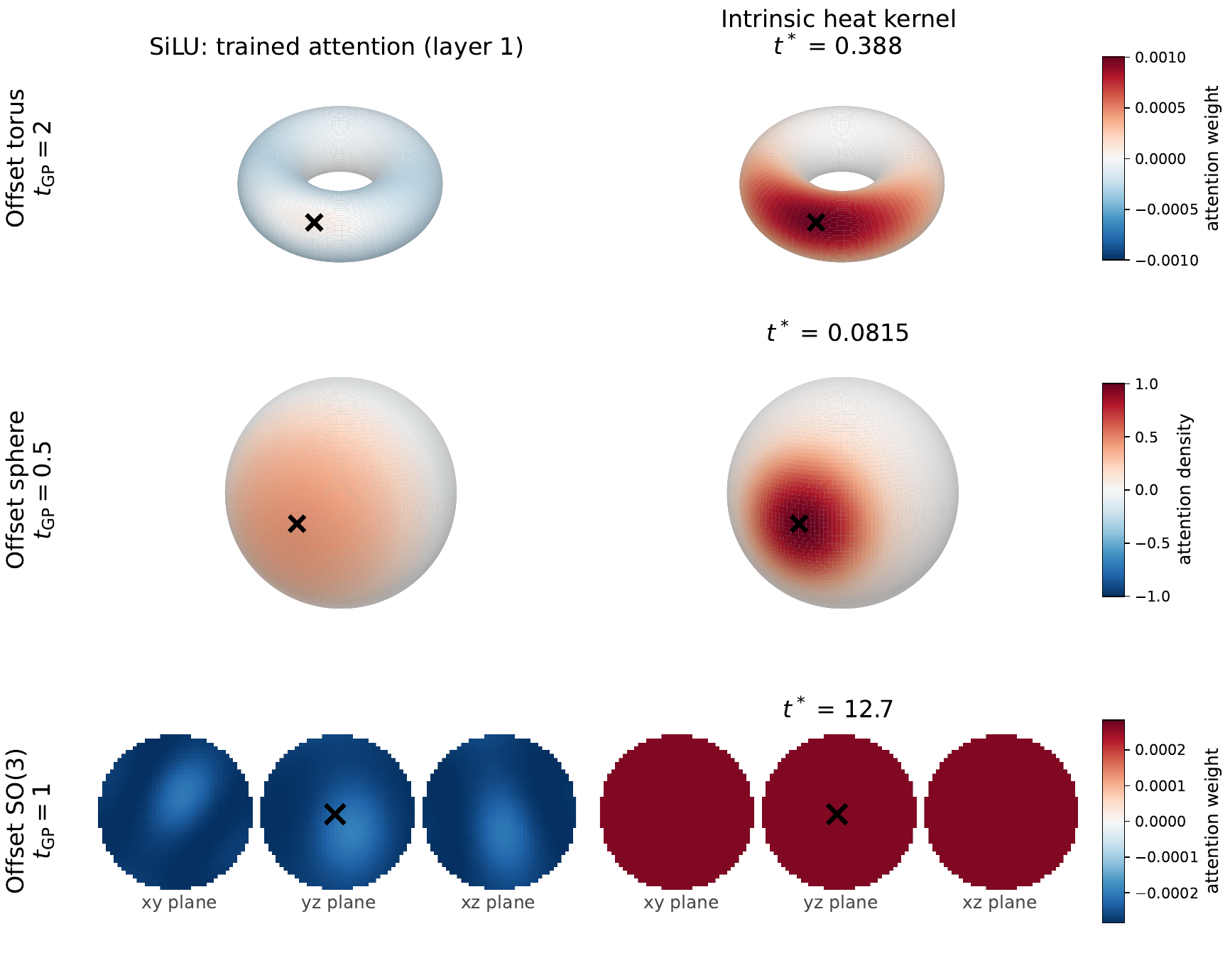}
  \caption{As Figure~\ref{fig:offset-attention-linear}, for SiLU attention.}
  \label{fig:offset-attention-silu}
\end{figure}

\begin{figure}[p]
  \centering
  \includegraphics[width=0.85\linewidth]{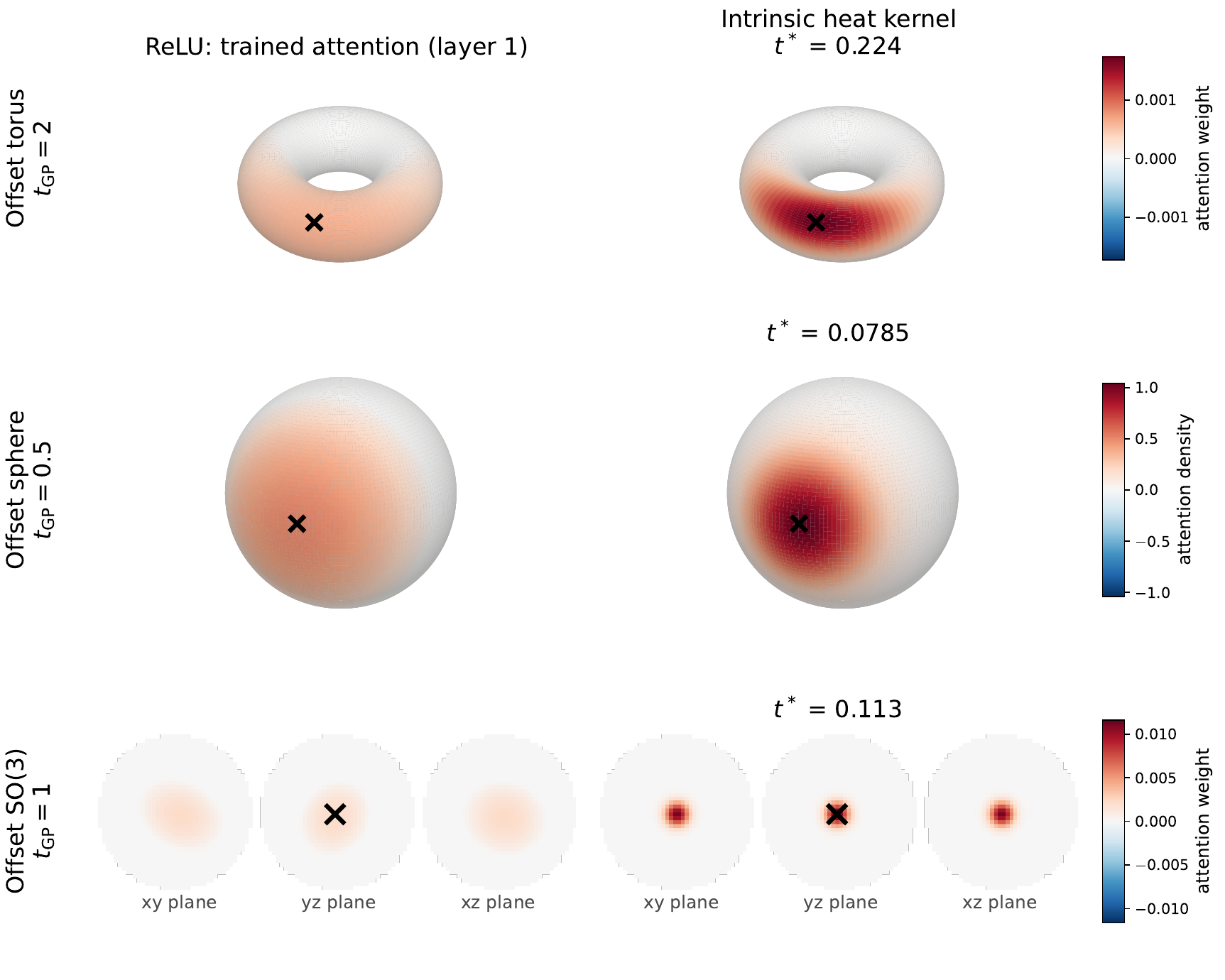}
  \caption{As Figure~\ref{fig:offset-attention-linear}, for ReLU attention. Many ReLU runs do not train (all scores negative, so the attention is zero); each row shows the median, by training loss, of the runs that trained among the $20$ independently initialized runs of Figure~\ref{fig:offset-loss} ($14$, $11$ and $8$ of $20$).}
  \label{fig:offset-attention-relu}
\end{figure}

\paragraph{Attention maps.} Figure~\ref{fig:offset-attention} compares the trained softmax attention with the intrinsic heat kernel at the fitted time $\tilde{t}$. The total-variation distances are $0.032$ (torus), $0.028$ (sphere) and $0.13$ ($\mathrm{SO}(3)$, still converging at $10{,}000$ steps). Figures~\ref{fig:offset-attention-linear}--\ref{fig:offset-attention-relu} show the same maps for the pointwise activations. None of them recovers the heat kernel: the total-variation distances of the ReLU maps, for example, are $0.35$, $0.23$ and $0.53$.

\begin{figure}[!htbp]
  \centering
  \includegraphics[scale=0.96]{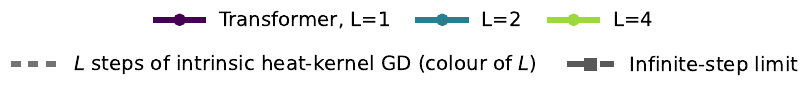}\\[0.4em]
  \begin{subfigure}[t]{0.32\textwidth}
    \centering
    \includegraphics[width=\linewidth]{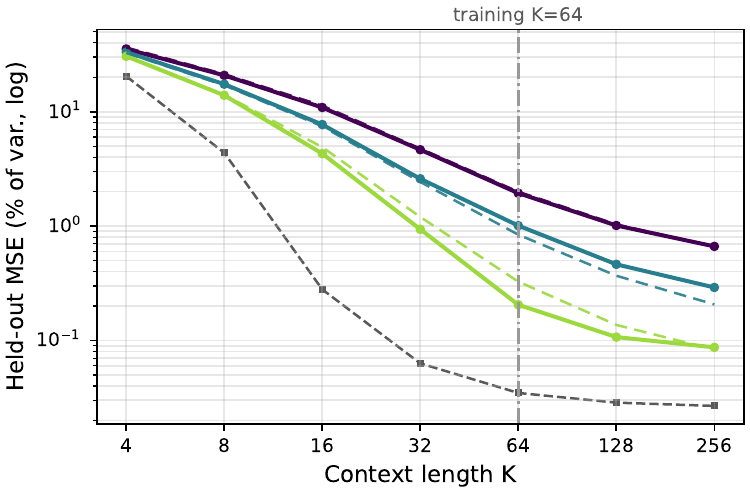}
    \caption{Offset torus, $\tGP=2$.}
  \end{subfigure}
  \begin{subfigure}[t]{0.32\textwidth}
    \centering
    \includegraphics[width=\linewidth]{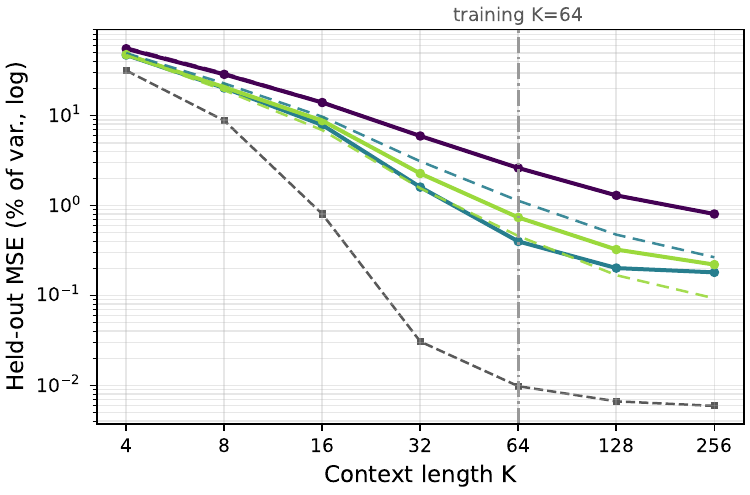}
    \caption{Offset sphere, $\tGP=0.5$.}
  \end{subfigure}
  \begin{subfigure}[t]{0.32\textwidth}
    \centering
    \includegraphics[width=\linewidth]{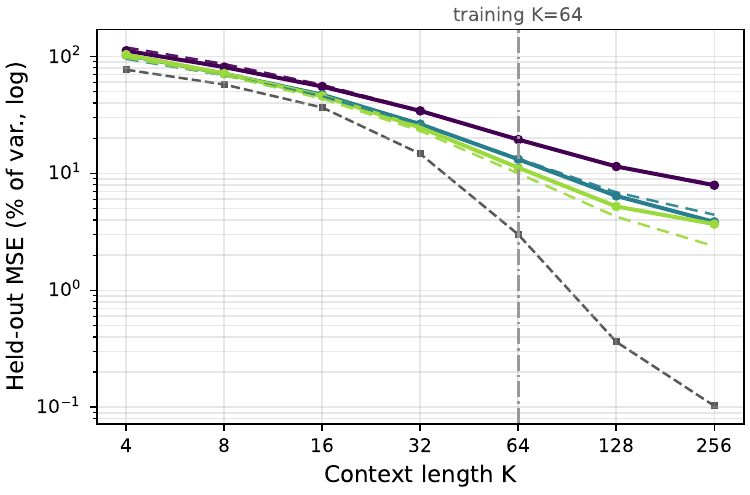}
    \caption{Offset $\mathrm{SO}(3)$, $\tGP=1$.}
  \end{subfigure}
  \caption{Held-out error versus context length on the offset manifolds for softmax transformers with $L \in \{1, 2, 4\}$ layers trained with $K=64$ context points for $50{,}000$ steps, as in Figure~\ref{fig:error-vs-context}. Dashed: $L$ steps of normalized intrinsic heat-kernel gradient descent with one kernel time and step size per $L$, tuned at $K=64$. Grey: the infinite-step limit.}
  \label{fig:offset-depth}
\end{figure}

\paragraph{Depth.} Figure~\ref{fig:offset-depth} shows the held-out error against the context length for $L \in \{1, 2, 4\}$ layers trained for $50{,}000$ steps. On the offset torus at $K = 64$, one layer matches one step of intrinsic heat-kernel gradient descent ($1.94\%$ vs $2.00\%$), and four layers reach $0.21\%$, below four steps of gradient descent ($0.33\%$) and the same as without the offset. The two-layer model shown reaches $1.01\%$, above two steps of gradient descent ($0.84\%$). A second two-layer run reaches $0.30\%$, close to the torus without offset ($0.28\%$ and $0.28\%$ for two runs), so this gap is a difference between runs rather than an effect of the offset. On the offset sphere, one layer matches one step of gradient descent ($2.62\%$ vs $2.61\%$) and two layers reach $0.40\%$, well below two steps ($1.13\%$) and the same as without the offset ($0.40\%$). The four-layer model reaches $0.74\%$, above four steps of gradient descent ($0.46\%$) and above the sphere without offset ($0.44\%$); as for two layers on the offset torus, this is a single run. On the offset $\mathrm{SO}(3)$, one layer again matches one step of gradient descent ($19.4\%$ vs $19.3\%$). Two layers reach $13.2\%$, close to two steps ($13.4\%$) and above $\mathrm{SO}(3)$ without offset ($10.5\%$), and four layers reach $11.2\%$, close to four steps ($10.0\%$) and to $\mathrm{SO}(3)$ without offset ($10.2\%$). Training on the offset $\mathrm{SO}(3)$ is slower (see above), and the deep models there may not have converged after $50{,}000$ steps.

\begin{figure}[!htbp]
  \centering
  \includegraphics[scale=0.96]{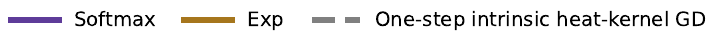}\\[0.4em]
  \begin{subfigure}[t]{0.32\textwidth}
    \centering
    \includegraphics[width=\linewidth]{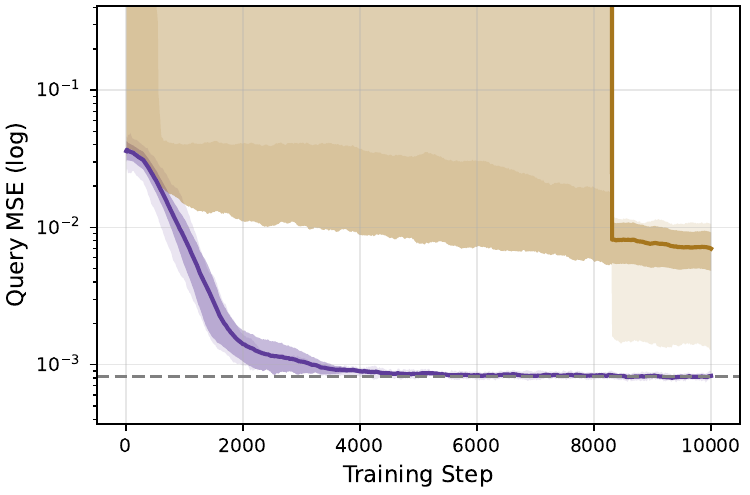}
    \caption{Offset torus, $\tGP=2$. Runs that did not train: 6 exponential.}
  \end{subfigure}
  \begin{subfigure}[t]{0.32\textwidth}
    \centering
    \includegraphics[width=\linewidth]{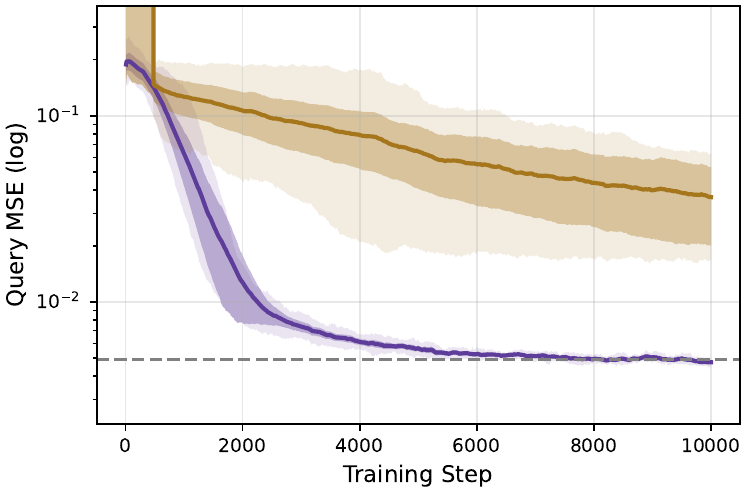}
    \caption{Offset sphere, $\tGP=0.5$. Runs that did not train: 1 exponential.}
  \end{subfigure}
  \begin{subfigure}[t]{0.32\textwidth}
    \centering
    \includegraphics[width=\linewidth]{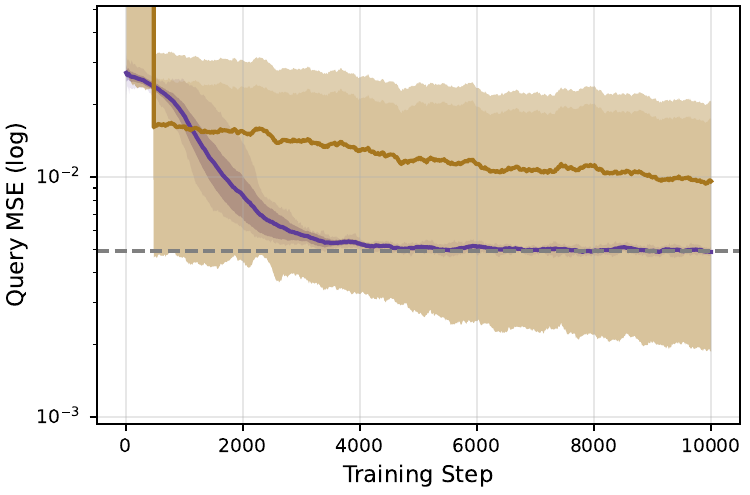}
    \caption{Offset $\mathrm{SO}(3)$, $\tGP=1$. Runs that did not train: 17 exponential.}
  \end{subfigure}
  \caption{Training loss of single-layer transformers with exponential attention on the offset manifolds, against softmax attention, as in Figure~\ref{fig:loss-exp} ($20$ runs each; trailing mean over $300$ steps). Runs that did not train are left out. Several of the rerun exponential runs spike far above the prior variance before they train, and the axis is cut at $10$ times the prior variance; on the offset torus these spikes dominate the mean until about step $8{,}000$.}
  \label{fig:offset-exp}
\end{figure}

\paragraph{Exponential attention.} Without normalization over the keys, the term that the offset adds to the scores is no longer removed. Exponential attention trains less often and less well on the offset manifolds (Figure~\ref{fig:offset-exp}). With failed runs rerun at learning rate $3 \times 10^{-4}$ with gradient clipping (Appendix~\ref{sec:attention-activations}), $6$, $1$ and $17$ of $20$ runs still do not train (without offset $1$, $1$ and $4$). The runs that train reach $17.1\%$, $19.4\%$ and $37.8\%$ of the prior variance (without offset $11.3\%$, $11.3\%$ and $34.4\%$).

\paragraph{Longer training and longer contexts.} On the offset torus, training a single layer for $200{,}000$ instead of $50{,}000$ steps leaves $\tilde{d}$ ($0.009$ and $0.016$ at $\tGP = 2$ and $0.5$) and $\tilde{t}$ ($0.080$ and $0.062$) unchanged. Training with $K = 256$ context points instead of $64$ lowers the fitted time to $\tilde{t} = 0.035$ ($\tGP = 2$) and $0.027$ ($\tGP = 0.5$), a factor of $0.43$ in both cases, with $\tilde{d} \le 0.008$. The bias--variance balance after Theorem~\ref{thm:population-softmax-descent} gives $t \propto n^{-2/(m+4)} = n^{-1/3}$, a factor of $0.63$; with only two context lengths we do not fit a rate.

\section{Additional Figures}

\subsection{Attention Activations} \label{sec:attention-activations}
Besides the softmax activation, we train single-layer transformers with four pointwise activations. Each applies a scalar function $\sigma$ entrywise to the attention scores $A = Z^\top \rmW_Q^\top \rmW_K Z$ and averages over the $n$ context tokens,
\begin{equation} \label{eqn:pointwise-activation}
    h(\rmW_QZ, \rmW_KZ)_{ij} = \begin{cases}
        \frac{1}{n}\, \sigma(A_{ij}) & \text{for } i \neq n+1, \\
        0 & \text{for } i = n+1,
    \end{cases}
\end{equation}
so that, as for the softmax, the query is never a key. We use
\begin{itemize}
    \item \emph{linear}, $\sigma(a) = a$: the linear attention of \citet{vonoswald2023transformerslearnincontextgradient};
    \item \emph{SiLU}, $\sigma(a) = a/(1 + e^{-a})$;
    \item \emph{ReLU}, $\sigma(a) = \max(a, 0)$;
    \item \emph{exponential}, $\sigma(a) = e^{a}$.
\end{itemize}
When the scores are bilinear in the token positions and $\sigma$ of them is a positive-definite kernel, such a layer can implement one step of gradient descent in the corresponding RKHS \citep{cheng2024transformersimplementfunctionalgradient}. A ReLU layer whose scores are all negative has $h \equiv 0$; it then predicts $0$, and since its gradients vanish it cannot recover. The exponential activation is the softmax without its normalization. With the weights of Theorem~\ref{thm:euclidean-heat-transformer}, $A_{ij} = -\|\varphi(x^{(i)}) - \varphi(x^{(j)})\|^2/4t$ up to a term that depends only on the query $x^{(j)}$. Because $\|\varphi\|$ is constant on all three manifolds, this term is a constant, which the value matrix absorbs. The exponential layer then weights the keys by the \emph{unnormalized} Euclidean heat kernel, so comparing it with the softmax isolates the effect of the normalization.

\begin{figure}[htbp]
  \centering
  \includegraphics[scale=0.96]{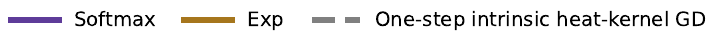}\\[0.4em]
  \begin{subfigure}[t]{0.32\textwidth}
    \centering
    \includegraphics[width=\linewidth]{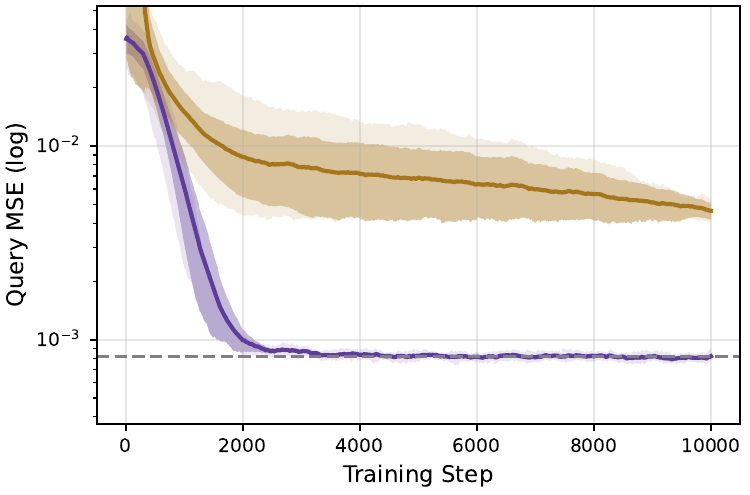}
    \caption{Torus $\mathbb{T}^2$, $\tGP=2$. Runs that did not train: 1 exponential.}
  \end{subfigure}
  \begin{subfigure}[t]{0.32\textwidth}
    \centering
    \includegraphics[width=\linewidth]{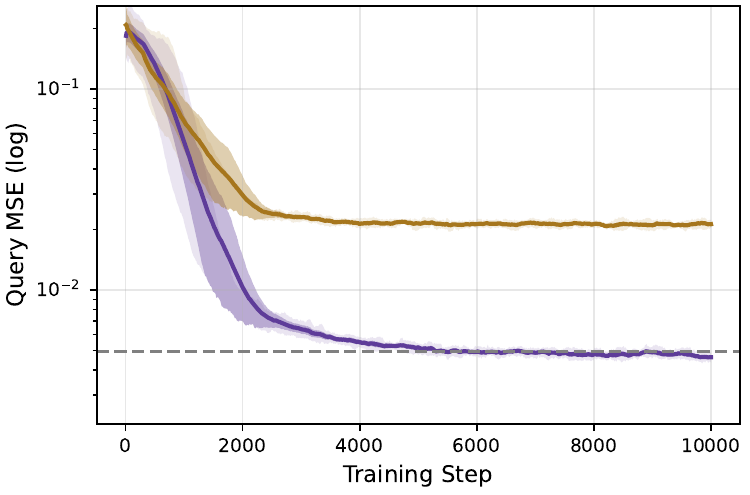}
    \caption{Sphere $\mathbb{S}^2$, $\tGP=0.5$. Runs that did not train: 1 exponential.}
  \end{subfigure}
  \begin{subfigure}[t]{0.32\textwidth}
    \centering
    \includegraphics[width=\linewidth]{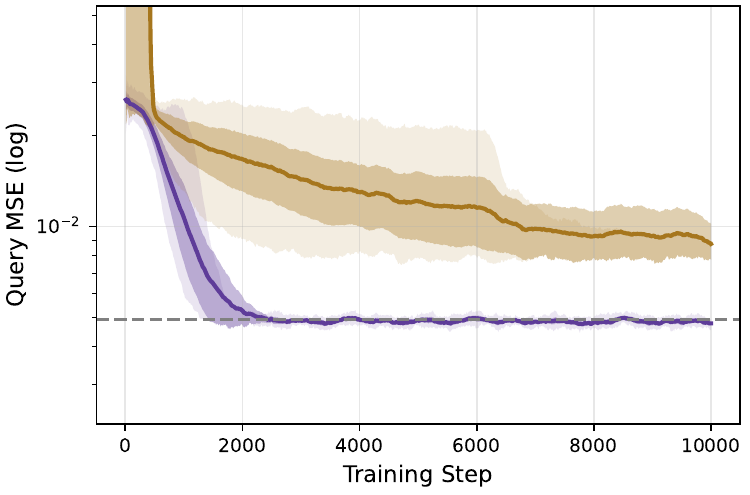}
    \caption{$\mathrm{SO}(3)$, $\tGP=1$. Runs that did not train: 4 exponential.}
  \end{subfigure}
  \caption{Training loss (query MSE) of single-layer transformers with exponential attention ($\sigma(a) = e^a$ in \eqref{eqn:pointwise-activation}, the softmax without its normalization) and with softmax attention ($K=64$), over 20 independently initialized runs per attention type: mean, 95\% confidence interval of the mean (dark band) and 10--90\% range of the runs (light band). Each run is smoothed by a trailing mean over 300 steps. Some exponential runs start with losses of up to $10^{7}$ times the prior variance, which run off the top of the axes during the first few hundred steps. Runs that did not train (final loss above $90\%$ of the prior variance) are left out of the bands; their number is given per panel. All runs use a learning rate of $10^{-3}$, except three exponential runs on $\mathrm{SO}(3)$: these did not train at that rate, and we retrained them with learning rate $3\times10^{-4}$ and gradient-norm clipping at $1$ (the same retraining did not help the other runs that failed). Dashed: one step of normalized intrinsic heat-kernel gradient descent from $f_0 = 0$, as in Figure~\ref{fig:loss}.}
  \label{fig:loss-exp}
\end{figure}

Figure~\ref{fig:loss-exp} compares single-layer transformers with exponential and with softmax attention, trained as in Figure~\ref{fig:loss}. Without the normalization, the final training loss is about five times higher on the torus and the sphere ($11.3\%$ vs.\ $2.0\%$ and $11.3\%$ vs.\ $2.5\%$ of the prior variance) and almost twice as high on $\mathrm{SO}(3)$ ($34\%$ vs.\ $19\%$), the same range as the linear, SiLU and ReLU activations. Some exponential runs do not train: they drive every attention score far below zero, so that all weights $e^{A_{ij}}$ are close to $0$ and the model predicts $0$.

\subsection{Attention Maps for Other Activations}
\begin{figure}[!htbp]
  \centering
  \includegraphics[width=0.85\linewidth]{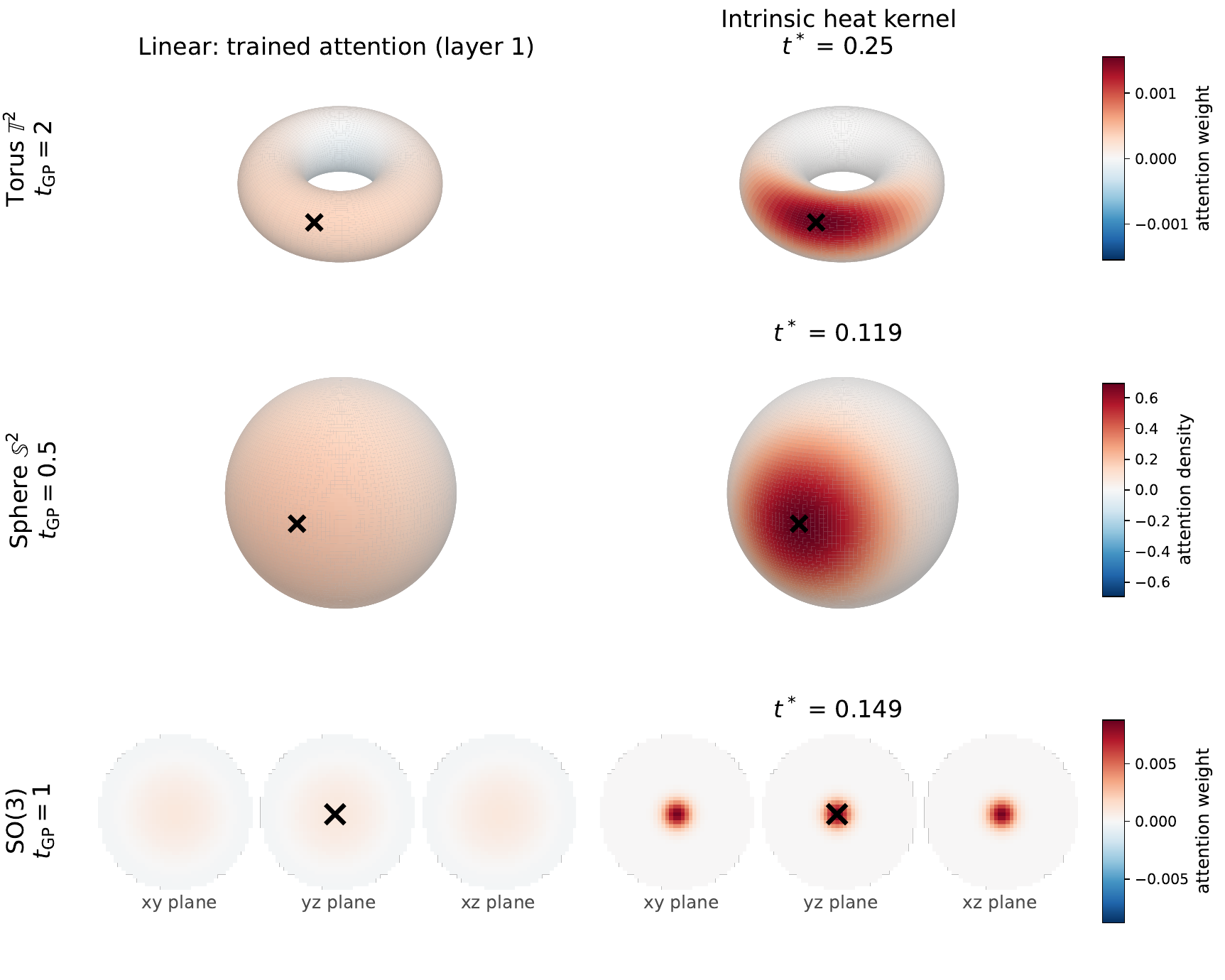}
  \caption{Trained attention versus the intrinsic heat kernel for a single-layer transformer with linear attention, in the same setting as Figure~\ref{fig:attention-maps}, with the torus added (top: torus, $\tGP=2$; middle: sphere, $\tGP=0.5$; bottom: $\mathrm{SO}(3)$, $\tGP=1$; $K=64$). The right column is the normalized intrinsic heat kernel at the time $t^*$ fitted to the trained $W_Q^\top W_K$; both panels of a row share one colour scale. Where the trained $W_Q^\top W_K$ is anti-aligned with the template (the value matrix absorbs the sign), the fit uses $-W_Q^\top W_K$ and the trained map is shown multiplied by $-1$.}
  \label{fig:attention-maps-linear}
\end{figure}

\begin{figure}[!htbp]
  \centering
  \includegraphics[width=0.85\linewidth]{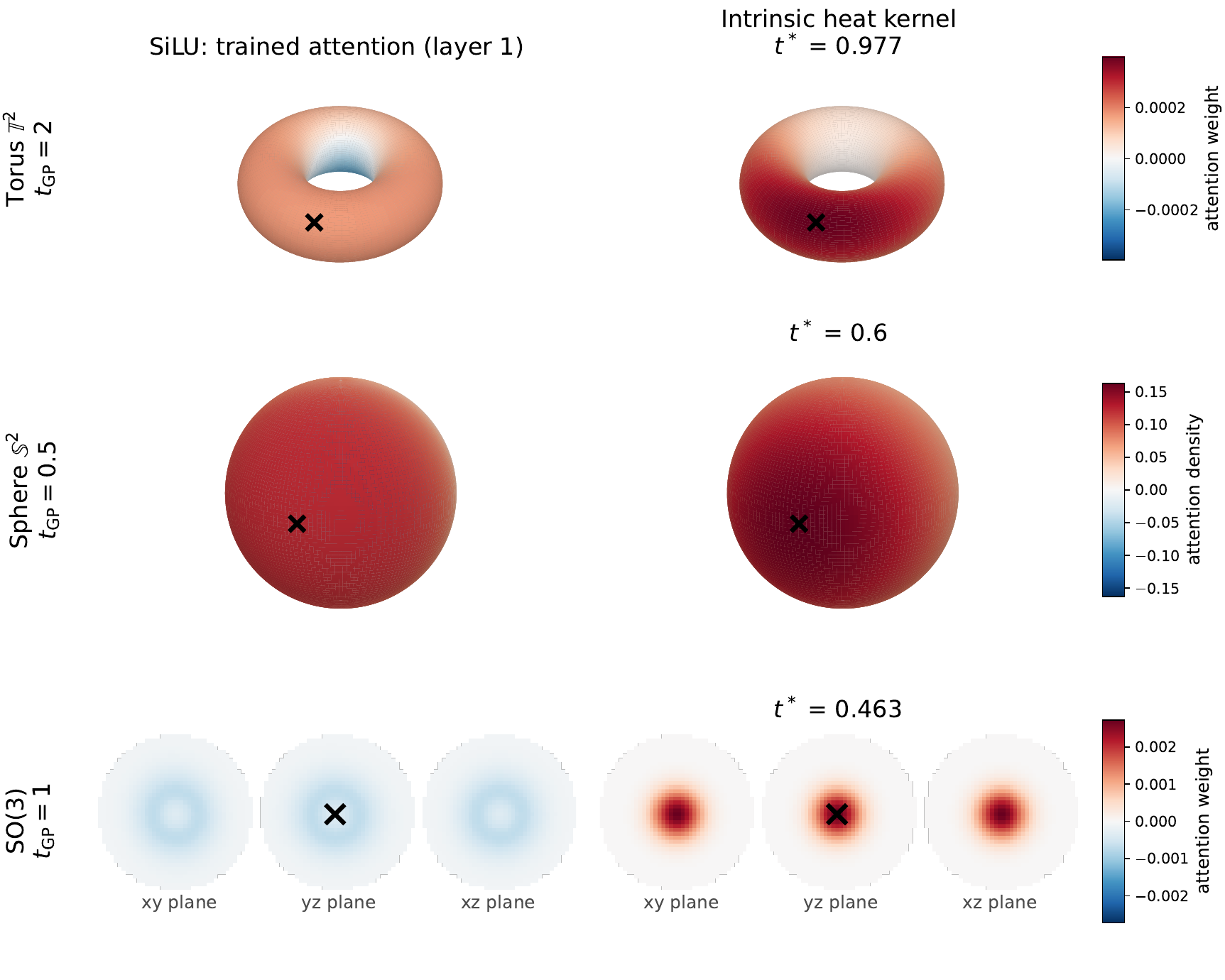}
  \caption{Trained attention versus the intrinsic heat kernel for a single-layer transformer with SiLU attention, in the same setting as Figure~\ref{fig:attention-maps}, with the torus added (top: torus, $\tGP=2$; middle: sphere, $\tGP=0.5$; bottom: $\mathrm{SO}(3)$, $\tGP=1$; $K=64$). The right column is the normalized intrinsic heat kernel at the time $t^*$ fitted to the trained $W_Q^\top W_K$; both panels of a row share one colour scale. Where the trained $W_Q^\top W_K$ is anti-aligned with the template (the value matrix absorbs the sign), the fit uses $-W_Q^\top W_K$ and the trained map is shown multiplied by $-1$.}
  \label{fig:attention-maps-silu}
\end{figure}

\begin{figure}[!htbp]
  \centering
  \includegraphics[width=0.85\linewidth]{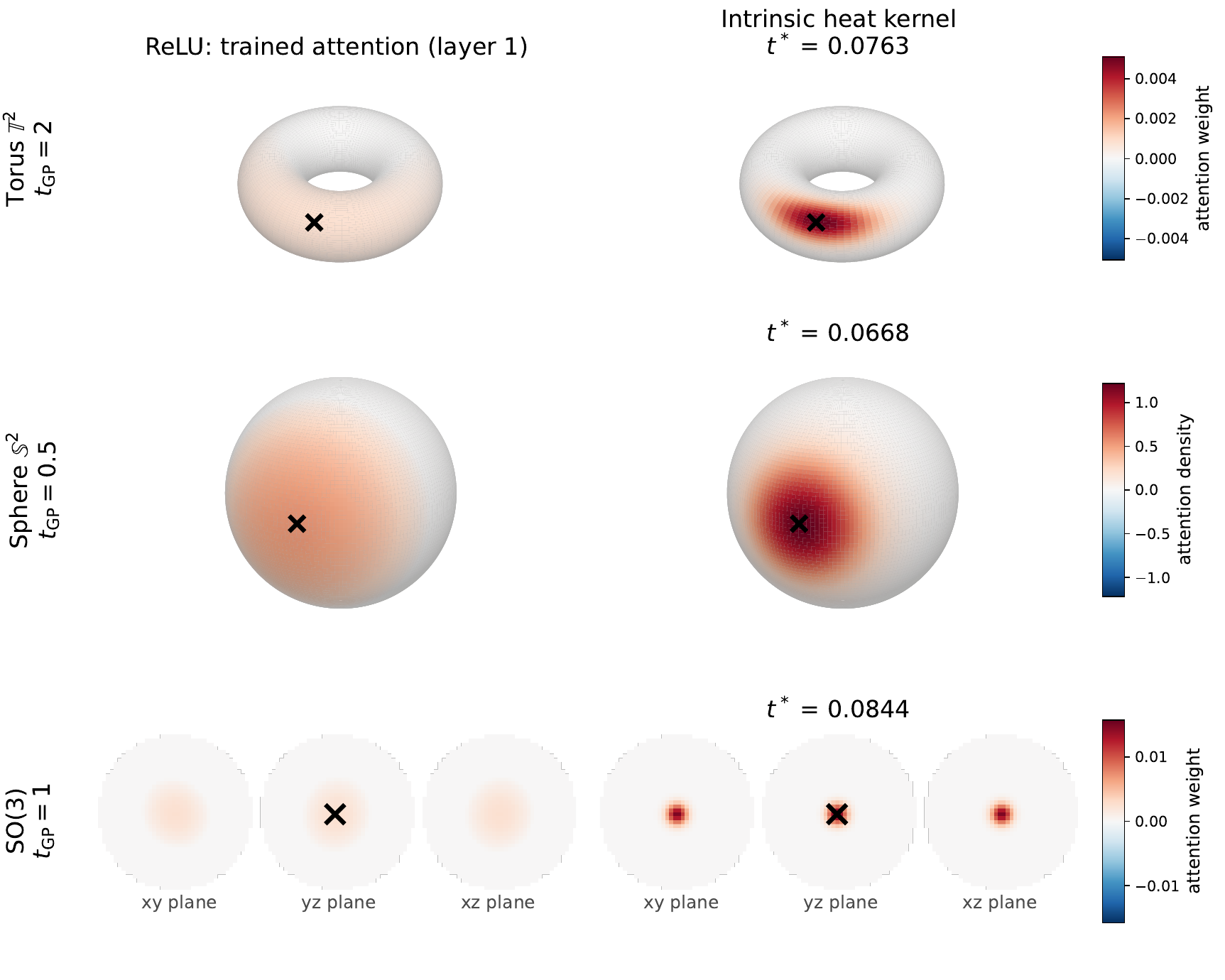}
  \caption{Trained attention versus the intrinsic heat kernel for a single-layer transformer with ReLU attention, in the same setting as Figure~\ref{fig:attention-maps}, with the torus added (top: torus, $\tGP=2$; middle: sphere, $\tGP=0.5$; bottom: $\mathrm{SO}(3)$, $\tGP=1$; $K=64$). The right column is the normalized intrinsic heat kernel at the time $t^*$ fitted to the trained $W_Q^\top W_K$; both panels of a row share one colour scale. For $\mathrm{SO}(3)$ we show the median (by training loss) of the 10 of 20 independently initialized ReLU runs of Figure~\ref{fig:so3-loss} that trained; in the other runs every query--key score is negative, so the attention is identically zero and the model predicts $0$.}
  \label{fig:attention-maps-relu}
\end{figure}

Figures~\ref{fig:attention-maps-linear}--\ref{fig:attention-maps-relu} repeat Figure~\ref{fig:attention-maps} for transformers whose attention uses a linear, SiLU or ReLU activation in place of the softmax. In contrast to the softmax transformer, their attention does not concentrate around the query like the heat kernel does.

\subsection{Weight Matrices Across \texorpdfstring{$\tGP$}{GP Times}}
\begin{figure}[p]
  \centering
  \includegraphics[width=\linewidth,height=0.8\textheight,keepaspectratio]{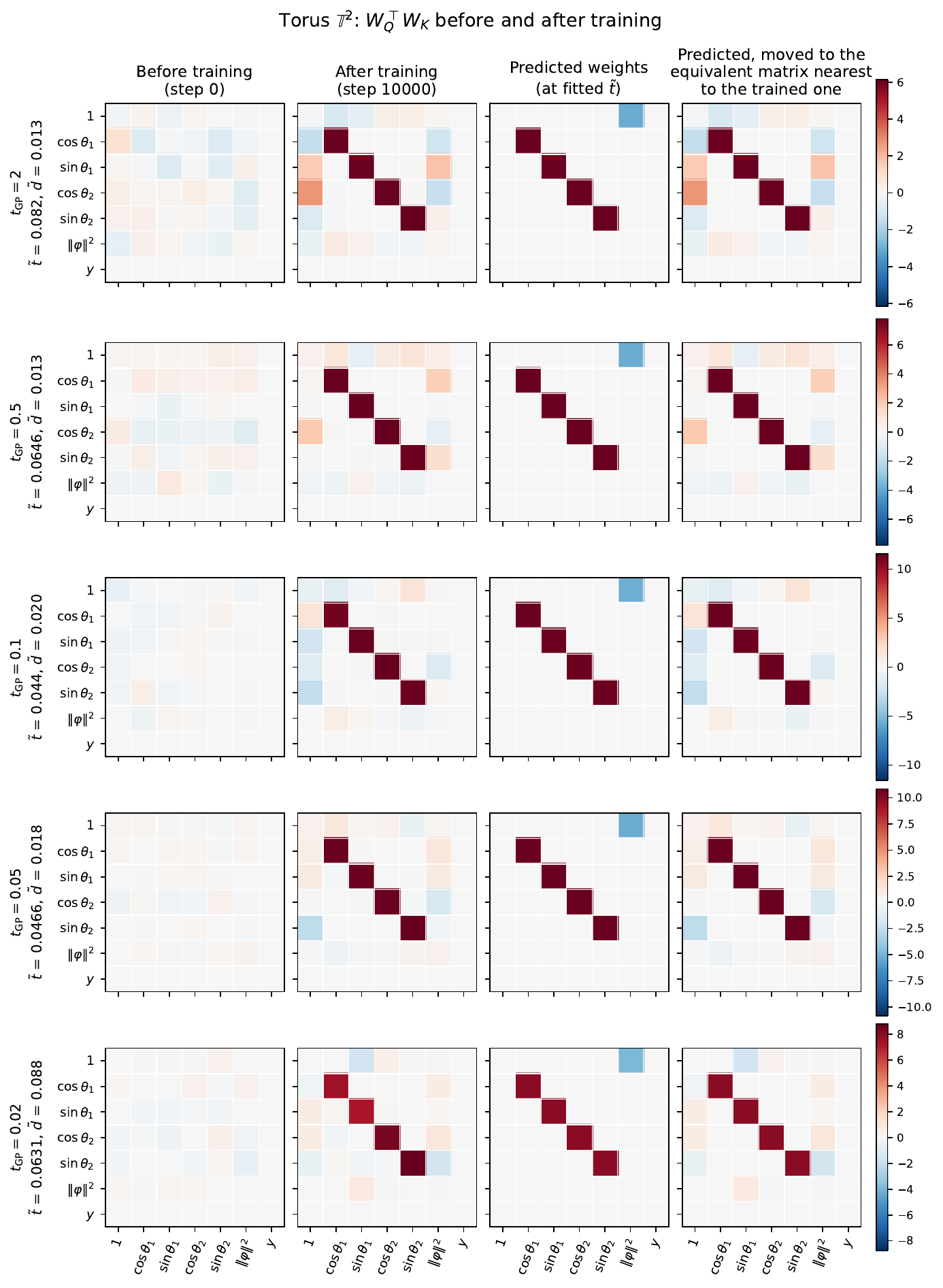}
  \caption{$W_Q^\top W_K$ of single-layer softmax transformers on the torus $\mathbb{T}^2$ before training, after $10\mathrm{k}$ steps, the predicted weights $M_{\tilde{t}}$ of Theorem~\ref{thm:euclidean-heat-transformer} at the time $\tilde{t}$ fitted to the trained matrix up to attention-equivalent matrices, and $\widetilde{M}$, the same prediction moved to the attention-equivalent matrix nearest to the trained one (columns, left to right), for $\tGP \in \{2, 0.5, 0.1, 0.05, 0.02\}$ ($K=64$). Rows and columns are indexed by the token coordinates $(1, \varphi(x), \|\varphi(x)\|^2, y)$; each row shares one colour scale, and the row label gives $\tilde{t}$ and the distance $\tilde{d}$ of the trained matrix to the predicted weights up to attention-equivalent matrices.}
  \label{fig:wqwk-grid-torus}
\end{figure}

\begin{figure}[p]
  \centering
  \includegraphics[width=\linewidth,height=0.80\textheight,keepaspectratio]{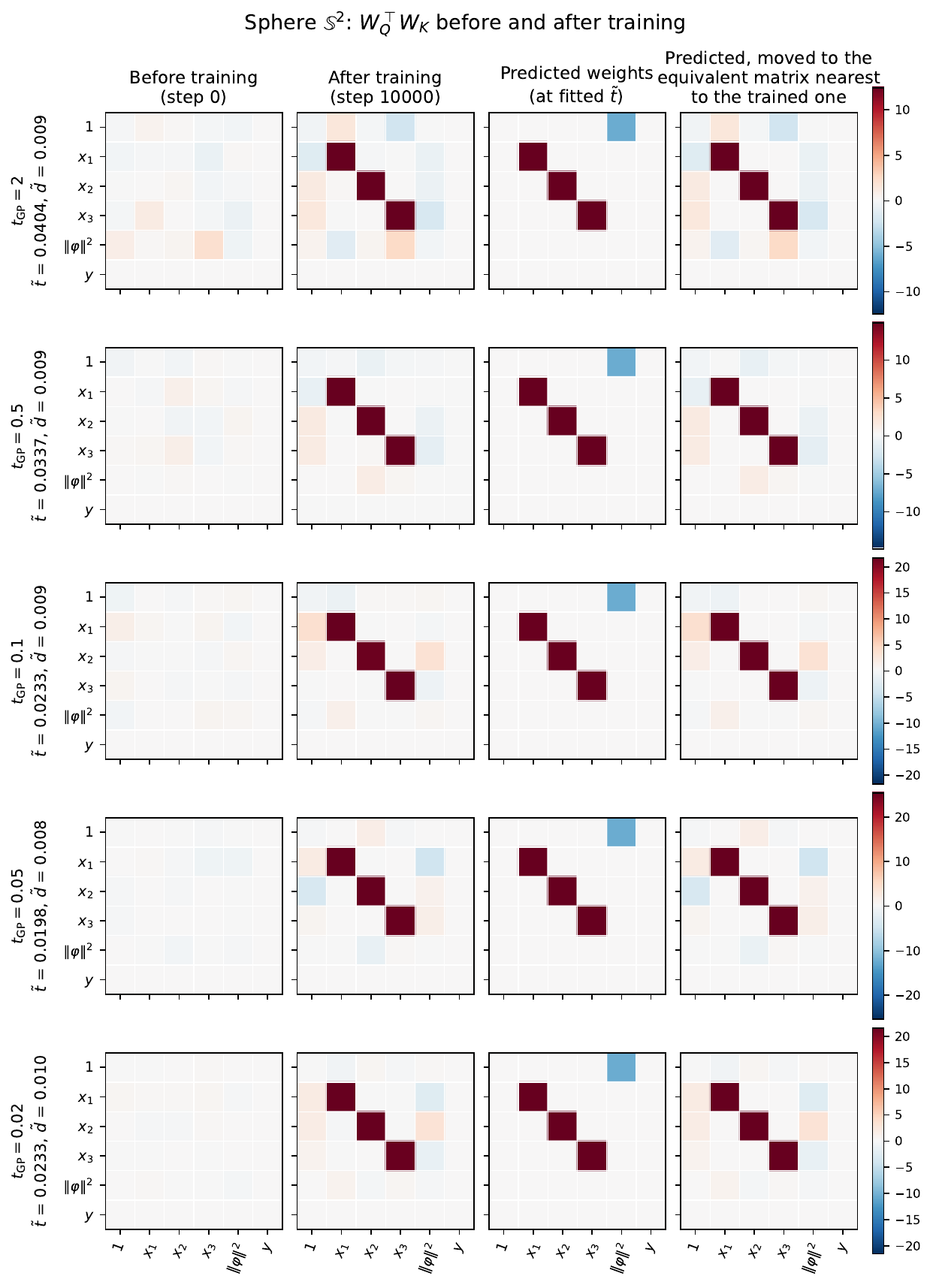}
  \caption{$W_Q^\top W_K$ of single-layer softmax transformers on the sphere $\mathbb{S}^2$ before training, after $10\mathrm{k}$ steps, the predicted weights $M_{\tilde{t}}$ of Theorem~\ref{thm:euclidean-heat-transformer} at the time $\tilde{t}$ fitted to the trained matrix up to attention-equivalent matrices, and $\widetilde{M}$, the same prediction moved to the attention-equivalent matrix nearest to the trained one (columns, left to right), for $\tGP \in \{2, 0.5, 0.1, 0.05, 0.02\}$ ($K=64$). Rows and columns are indexed by the token coordinates $(1, \varphi(x), \|\varphi(x)\|^2, y)$; each row shares one colour scale, and the row label gives $\tilde{t}$ and the distance $\tilde{d}$ of the trained matrix to the predicted weights up to attention-equivalent matrices.}
  \label{fig:wqwk-grid-sphere}
\end{figure}

\begin{figure}[p]
  \centering
  \includegraphics[width=\linewidth,height=0.88\textheight,keepaspectratio]{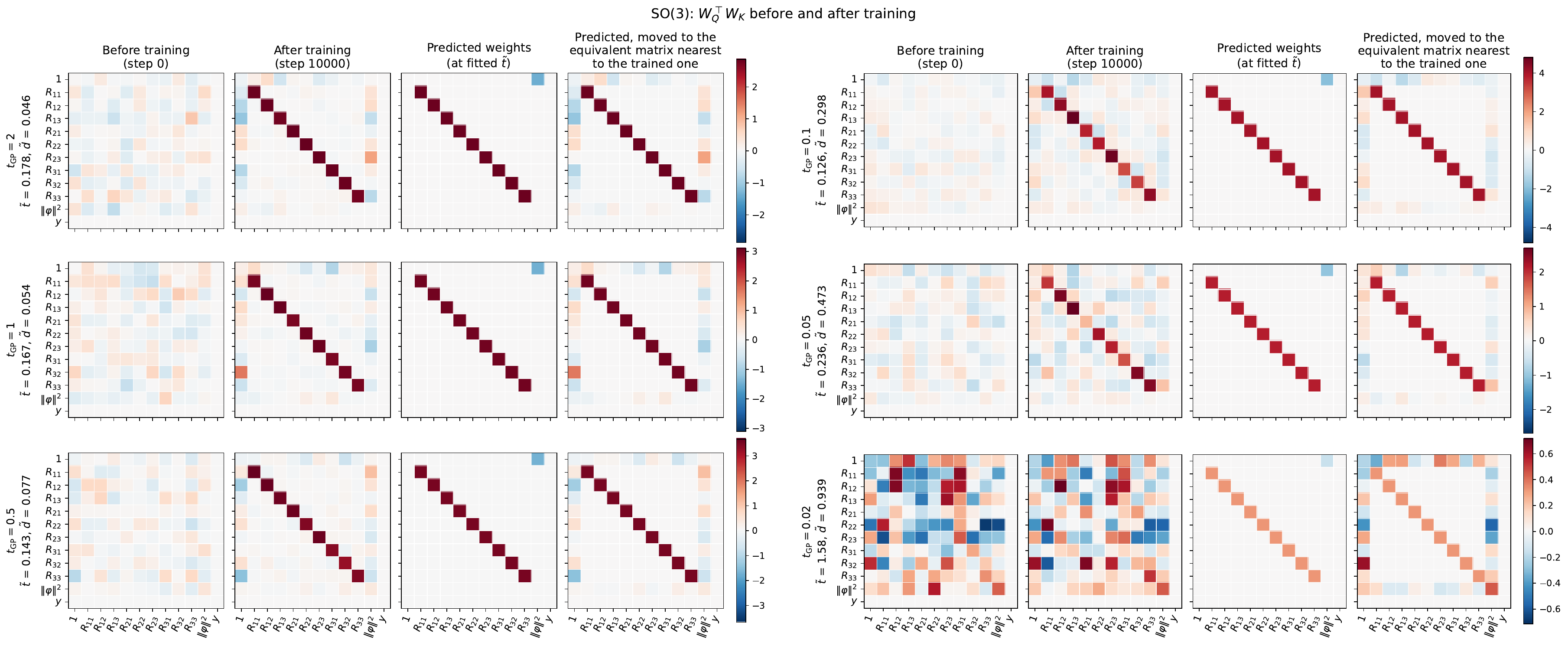}
  \caption{$W_Q^\top W_K$ of single-layer softmax transformers on $\mathrm{SO}(3)$ before training, after $10\mathrm{k}$ steps, the predicted weights $M_{\tilde{t}}$ of Theorem~\ref{thm:euclidean-heat-transformer} at the time $\tilde{t}$ fitted to the trained matrix up to attention-equivalent matrices, and $\widetilde{M}$, the same prediction moved to the attention-equivalent matrix nearest to the trained one (the four columns of each block), for $\tGP \in \{2, 1, 0.5\}$ (left block) and $\tGP \in \{0.1, 0.05, 0.02\}$ (right block) ($K=64$). Rows and columns are indexed by the token coordinates $(1, \varphi(x), \|\varphi(x)\|^2, y)$; each row shares one colour scale, and the row label gives $\tilde{t}$ and the distance $\tilde{d}$ of the trained matrix to the predicted weights up to attention-equivalent matrices.}
  \label{fig:wqwk-grid-so3}
\end{figure}

Figures~\ref{fig:wqwk-grid-torus}--\ref{fig:wqwk-grid-so3} show the trained $W_Q^\top W_K$ of the single-layer softmax transformer for every GP time $\tGP$ we trained on, next to the initialization and the predicted weights $M_{\tilde{t}}$, at the time $\tilde{t}$ fitted up to attention-equivalent matrices. The last column shows $\widetilde{M}$, the predicted weights moved to the attention-equivalent matrix nearest to the trained one (Appendix~\ref{subsec:template-convergence-details}). The trained matrix has a positive diagonal on the embedding coordinates, as predicted. It does not have the negative entry $(1, \|\varphi\|^2)$ of $M_{\tilde{t}}$, which cannot change the attention on these manifolds, and $\widetilde{M}$ shows that the two matrices give nearly the same attention. On the torus the distance up to attention-equivalent matrices is $\tilde{d} = 0.013$--$0.020$ for $\tGP \ge 0.05$ and $0.088$ at $\tGP = 0.02$. On the sphere it is $0.008$--$0.010$ at every $\tGP$. On $\mathrm{SO}(3)$ it is $0.046$--$0.077$ for $\tGP \ge 0.5$. It grows to $0.30$ at $\tGP = 0.1$ and $0.47$ at $\tGP = 0.05$, where the diagonal is still visible but less clean. At $\tGP = 0.02$, where the task is hardest, the trained matrix stays close to its initialization ($\tilde{d} = 0.94$).

\newpage

\end{document}